\documentclass[10pt,twocolumn,letterpaper]{article}

\usepackage{cvpr}      

\newcommand{\todo}[1]{\hl{[TODO]: #1}}

\renewcommand{\paragraph}[1]{\vspace{.3em}\noindent\textbf{#1}}

\usepackage{comment}
\usepackage{multirow}
\usepackage{multicol}
\usepackage[dvipsnames, table]{xcolor}
\usepackage{booktabs}
\usepackage{pifont}
\usepackage{makecell}
\usepackage{soul}

\definecolor{cvprblue}{rgb}{0.21,0.49,0.74}
\usepackage[pagebackref,breaklinks,colorlinks,allcolors=cvprblue]{hyperref}

\def\confName{CVPR}
\def\confYear{2027}

\title{\raisebox{-0.2\height}{\includegraphics[height=2.2em]{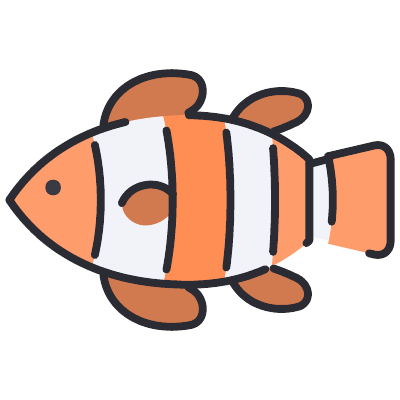}}\hspace{0.3em}%
  Navigating Experts, Merging Online:\\
  LoRA Retrieval and Fusion for Continual  Adaptation in Semantic Segmentation \vspace{-0.5cm}}
\author{Michele Antonazzi$^{1}$, Alejandra C. Hernandez$^{2}$, Waqas Ali$^{1}$, José Araujo$^{2}$, Yixi Cai$^{1}$, \\Olov Andersson$^{1}$, Patric Jensfelt$^{1}$ \\
{\footnotesize $^1$EECS and Digital Futures, KTH Royal Institute of Technology, $^2$Ericsson Research, Ericsson AB, Stockholm, Sweden}\\ {\small\href{https://micheleantonazzi.github.io/research/nemo/}{micheleantonazzi.github.io/research/nemo}\vspace{-0.4cm}}
}

\begin{document}
\maketitle
\newcommand{\best}[1]{\textbf{#1}}
\providecommand{\second}[1]{\underline{#1}}
\newcommand{\increment}[1]{\textcolor{ForestGreen}{#1}}
\newcommand{\decrement}[1]{\textcolor{BrickRed}{#1}}
\providecommand{\reference}[1]{\textcolor{gray!80!black}{#1}}
\newcommand{\cmark}{\ding{51}}
\newcommand{\xmark}{\ding{55}}
\newcommand{\pmark}{$\sim$}
\newcommand{\aleja}[1]{{\leavevmode\color{magenta}#1}}
\newcommand{\michele}[1]{{\leavevmode\color{blue}#1}}
\definecolor{scannetpp_color_wall}{RGB}{222,166,99}
\definecolor{scannetpp_color_ceiling}{RGB}{140,148,188}
\definecolor{scannetpp_color_floor}{RGB}{91,143,176}
\definecolor{scannetpp_color_table}{RGB}{185,98,163}
\definecolor{scannetpp_color_door}{RGB}{217,6,62}
\definecolor{scannetpp_color_ceilinglamp}{RGB}{156,184,56}
\definecolor{scannetpp_color_cabinet}{RGB}{248,149,124}
\definecolor{scannetpp_color_blinds}{RGB}{212,25,126}
\definecolor{scannetpp_color_curtain}{RGB}{1,118,98}
\definecolor{scannetpp_color_chair}{RGB}{163,90,194}
\definecolor{scannetpp_color_storagecabinet}{RGB}{224,57,189}
\definecolor{scannetpp_color_officechair}{RGB}{203,50,138}
\definecolor{scannetpp_color_bookshelf}{RGB}{84,95,232}
\definecolor{scannetpp_color_whiteboard}{RGB}{247,107,37}
\definecolor{scannetpp_color_window}{RGB}{172,53,232}
\definecolor{scannetpp_color_box}{RGB}{187,165,42}
\definecolor{scannetpp_color_windowframe}{RGB}{109,244,103}
\definecolor{scannetpp_color_monitor}{RGB}{26,74,49}
\definecolor{scannetpp_color_shelf}{RGB}{59,52,34}
\definecolor{scannetpp_color_doorframe}{RGB}{82,101,75}
\definecolor{scannetpp_color_pipe}{RGB}{7,123,189}
\definecolor{scannetpp_color_heater}{RGB}{0,45,162}
\definecolor{scannetpp_color_kitchencabinet}{RGB}{129,88,209}
\definecolor{scannetpp_color_sofa}{RGB}{129,62,35}
\definecolor{scannetpp_color_windowsill}{RGB}{132,1,101}
\definecolor{scannetpp_color_bed}{RGB}{255,228,157}
\definecolor{scannetpp_color_showerwall}{RGB}{35,231,213}
\definecolor{scannetpp_color_trashcan}{RGB}{107,233,207}
\definecolor{scannetpp_color_book}{RGB}{202,149,19}
\definecolor{scannetpp_color_plant}{RGB}{188,223,232}
\definecolor{scannetpp_color_blanket}{RGB}{109,235,52}
\definecolor{scannetpp_color_tv}{RGB}{6,212,205}
\definecolor{scannetpp_color_computertower}{RGB}{47,253,74}
\definecolor{scannetpp_color_kitchencounter}{RGB}{179,237,152}
\definecolor{scannetpp_color_refrigerator}{RGB}{161,80,235}
\definecolor{scannetpp_color_jacket}{RGB}{146,63,186}
\definecolor{scannetpp_color_electricalduct}{RGB}{97,171,30}
\definecolor{scannetpp_color_sink}{RGB}{37,250,117}
\definecolor{scannetpp_color_bag}{RGB}{255,119,130}
\definecolor{scannetpp_color_picture}{RGB}{9,154,21}
\definecolor{scannetpp_color_pillow}{RGB}{110,21,46}
\definecolor{scannetpp_color_towel}{RGB}{80,200,145}
\definecolor{scannetpp_color_suitcase}{RGB}{177,66,5}
\definecolor{scannetpp_color_backpack}{RGB}{212,121,22}
\definecolor{scannetpp_color_crate}{RGB}{99,223,180}
\definecolor{scannetpp_color_keyboard}{RGB}{111,76,123}
\definecolor{scannetpp_color_rack}{RGB}{240,48,218}
\definecolor{scannetpp_color_toilet}{RGB}{24,4,199}
\definecolor{scannetpp_color_paper}{RGB}{22,19,91}
\definecolor{scannetpp_color_printer}{RGB}{114,245,31}
\definecolor{scannetpp_color_poster}{RGB}{196,178,1}
\definecolor{scannetpp_color_painting}{RGB}{182,120,226}
\definecolor{scannetpp_color_microwave}{RGB}{197,20,174}
\definecolor{scannetpp_color_board}{RGB}{49,77,115}
\definecolor{scannetpp_color_shoes}{RGB}{177,121,79}
\definecolor{scannetpp_color_socket}{RGB}{202,159,197}
\definecolor{scannetpp_color_bottle}{RGB}{189,142,136}
\definecolor{scannetpp_color_bucket}{RGB}{180,22,168}
\definecolor{scannetpp_color_cushion}{RGB}{208,162,187}
\definecolor{scannetpp_color_basket}{RGB}{239,225,40}
\definecolor{scannetpp_color_shoerack}{RGB}{52,174,63}
\definecolor{scannetpp_color_telephone}{RGB}{45,165,79}
\definecolor{scannetpp_color_filefolder}{RGB}{25,192,73}
\definecolor{scannetpp_color_cloth}{RGB}{0,3,139}
\definecolor{scannetpp_color_blindrail}{RGB}{153,113,127}
\definecolor{scannetpp_color_laptop}{RGB}{153,153,120}
\definecolor{scannetpp_color_plantpot}{RGB}{100,190,6}
\definecolor{scannetpp_color_exhaustfan}{RGB}{62,168,189}
\definecolor{scannetpp_color_cup}{RGB}{252,106,12}
\definecolor{scannetpp_color_coathanger}{RGB}{31,132,186}
\definecolor{scannetpp_color_lightswitch}{RGB}{195,125,133}
\definecolor{scannetpp_color_speaker}{RGB}{227,152,239}
\definecolor{scannetpp_color_tablelamp}{RGB}{196,10,36}
\definecolor{scannetpp_color_airvent}{RGB}{26,4,89}
\definecolor{scannetpp_color_clotheshanger}{RGB}{184,98,50}
\definecolor{scannetpp_color_kettle}{RGB}{84,215,149}
\definecolor{scannetpp_color_smokedetector}{RGB}{96,90,226}
\definecolor{scannetpp_color_container}{RGB}{17,155,18}
\definecolor{scannetpp_color_powerstrip}{RGB}{136,1,52}
\definecolor{scannetpp_color_slippers}{RGB}{51,63,115}
\definecolor{scannetpp_color_paperbag}{RGB}{52,57,123}
\definecolor{scannetpp_color_mouse}{RGB}{209,144,174}
\definecolor{scannetpp_color_cuttingboard}{RGB}{69,68,155}
\definecolor{scannetpp_color_toiletpaper}{RGB}{83,171,174}
\definecolor{scannetpp_color_papertowel}{RGB}{203,193,126}
\definecolor{scannetpp_color_pot}{RGB}{163,147,120}
\definecolor{scannetpp_color_clock}{RGB}{136,106,190}
\definecolor{scannetpp_color_pan}{RGB}{56,55,119}
\definecolor{scannetpp_color_tap}{RGB}{146,113,7}
\definecolor{scannetpp_color_jar}{RGB}{74,142,194}
\definecolor{scannetpp_color_soapdispenser}{RGB}{51,23,20}
\definecolor{scannetpp_color_binder}{RGB}{52,3,115}
\definecolor{scannetpp_color_bowl}{RGB}{184,187,148}
\definecolor{scannetpp_color_tissuebox}{RGB}{211,121,246}
\definecolor{scannetpp_color_whiteboarderaser}{RGB}{4,90,147}
\definecolor{scannetpp_color_toiletbrush}{RGB}{148,26,219}
\definecolor{scannetpp_color_spraybottle}{RGB}{168,46,75}
\definecolor{scannetpp_color_headphones}{RGB}{165,18,116}
\definecolor{scannetpp_color_stapler}{RGB}{88,42,40}
\definecolor{scannetpp_color_marker}{RGB}{220,89,54}
\newcommand{\scannetppclasswall}{\textcolor{scannetpp_color_wall}{\ding{108}}~\texttt{wall}}
\newcommand{\scannetppclassceiling}{\textcolor{scannetpp_color_ceiling}{\ding{108}}~\texttt{ceiling}}
\newcommand{\scannetppclassfloor}{\textcolor{scannetpp_color_floor}{\ding{108}}~\texttt{floor}}
\newcommand{\scannetppclasstable}{\textcolor{scannetpp_color_table}{\ding{108}}~\texttt{table}}
\newcommand{\scannetppclassdoor}{\textcolor{scannetpp_color_door}{\ding{108}}~\texttt{door}}
\newcommand{\scannetppclassceilinglamp}{\textcolor{scannetpp_color_ceilinglamp}{\ding{108}}~\texttt{ceiling lamp}}
\newcommand{\scannetppclasscabinet}{\textcolor{scannetpp_color_cabinet}{\ding{108}}~\texttt{cabinet}}
\newcommand{\scannetppclassblinds}{\textcolor{scannetpp_color_blinds}{\ding{108}}~\texttt{blinds}}
\newcommand{\scannetppclasscurtain}{\textcolor{scannetpp_color_curtain}{\ding{108}}~\texttt{curtain}}
\newcommand{\scannetppclasschair}{\textcolor{scannetpp_color_chair}{\ding{108}}~\texttt{chair}}
\newcommand{\scannetppclassstoragecabinet}{\textcolor{scannetpp_color_storagecabinet}{\ding{108}}~\texttt{storage cabinet}}
\newcommand{\scannetppclassofficechair}{\textcolor{scannetpp_color_officechair}{\ding{108}}~\texttt{office chair}}
\newcommand{\scannetppclassbookshelf}{\textcolor{scannetpp_color_bookshelf}{\ding{108}}~\texttt{bookshelf}}
\newcommand{\scannetppclasswhiteboard}{\textcolor{scannetpp_color_whiteboard}{\ding{108}}~\texttt{whiteboard}}
\newcommand{\scannetppclasswindow}{\textcolor{scannetpp_color_window}{\ding{108}}~\texttt{window}}
\newcommand{\scannetppclassbox}{\textcolor{scannetpp_color_box}{\ding{108}}~\texttt{box}}
\newcommand{\scannetppclasswindowframe}{\textcolor{scannetpp_color_windowframe}{\ding{108}}~\texttt{window frame}}
\newcommand{\scannetppclassmonitor}{\textcolor{scannetpp_color_monitor}{\ding{108}}~\texttt{monitor}}
\newcommand{\scannetppclassshelf}{\textcolor{scannetpp_color_shelf}{\ding{108}}~\texttt{shelf}}
\newcommand{\scannetppclassdoorframe}{\textcolor{scannetpp_color_doorframe}{\ding{108}}~\texttt{doorframe}}
\newcommand{\scannetppclasspipe}{\textcolor{scannetpp_color_pipe}{\ding{108}}~\texttt{pipe}}
\newcommand{\scannetppclassheater}{\textcolor{scannetpp_color_heater}{\ding{108}}~\texttt{heater}}
\newcommand{\scannetppclasskitchencabinet}{\textcolor{scannetpp_color_kitchencabinet}{\ding{108}}~\texttt{kitchen cabinet}}
\newcommand{\scannetppclasssofa}{\textcolor{scannetpp_color_sofa}{\ding{108}}~\texttt{sofa}}
\newcommand{\scannetppclasswindowsill}{\textcolor{scannetpp_color_windowsill}{\ding{108}}~\texttt{windowsill}}
\newcommand{\scannetppclassbed}{\textcolor{scannetpp_color_bed}{\ding{108}}~\texttt{bed}}
\newcommand{\scannetppclassshowerwall}{\textcolor{scannetpp_color_showerwall}{\ding{108}}~\texttt{shower wall}}
\newcommand{\scannetppclasstrashcan}{\textcolor{scannetpp_color_trashcan}{\ding{108}}~\texttt{trash can}}
\newcommand{\scannetppclassbook}{\textcolor{scannetpp_color_book}{\ding{108}}~\texttt{book}}
\newcommand{\scannetppclassplant}{\textcolor{scannetpp_color_plant}{\ding{108}}~\texttt{plant}}
\newcommand{\scannetppclassblanket}{\textcolor{scannetpp_color_blanket}{\ding{108}}~\texttt{blanket}}
\newcommand{\scannetppclasstv}{\textcolor{scannetpp_color_tv}{\ding{108}}~\texttt{tv}}
\newcommand{\scannetppclasscomputertower}{\textcolor{scannetpp_color_computertower}{\ding{108}}~\texttt{computer tower}}
\newcommand{\scannetppclasskitchencounter}{\textcolor{scannetpp_color_kitchencounter}{\ding{108}}~\texttt{kitchen counter}}
\newcommand{\scannetppclassrefrigerator}{\textcolor{scannetpp_color_refrigerator}{\ding{108}}~\texttt{refrigerator}}
\newcommand{\scannetppclassjacket}{\textcolor{scannetpp_color_jacket}{\ding{108}}~\texttt{jacket}}
\newcommand{\scannetppclasselectricalduct}{\textcolor{scannetpp_color_electricalduct}{\ding{108}}~\texttt{electrical duct}}
\newcommand{\scannetppclasssink}{\textcolor{scannetpp_color_sink}{\ding{108}}~\texttt{sink}}
\newcommand{\scannetppclassbag}{\textcolor{scannetpp_color_bag}{\ding{108}}~\texttt{bag}}
\newcommand{\scannetppclasspicture}{\textcolor{scannetpp_color_picture}{\ding{108}}~\texttt{picture}}
\newcommand{\scannetppclasspillow}{\textcolor{scannetpp_color_pillow}{\ding{108}}~\texttt{pillow}}
\newcommand{\scannetppclasstowel}{\textcolor{scannetpp_color_towel}{\ding{108}}~\texttt{towel}}
\newcommand{\scannetppclasssuitcase}{\textcolor{scannetpp_color_suitcase}{\ding{108}}~\texttt{suitcase}}
\newcommand{\scannetppclassbackpack}{\textcolor{scannetpp_color_backpack}{\ding{108}}~\texttt{backpack}}
\newcommand{\scannetppclasscrate}{\textcolor{scannetpp_color_crate}{\ding{108}}~\texttt{crate}}
\newcommand{\scannetppclasskeyboard}{\textcolor{scannetpp_color_keyboard}{\ding{108}}~\texttt{keyboard}}
\newcommand{\scannetppclassrack}{\textcolor{scannetpp_color_rack}{\ding{108}}~\texttt{rack}}
\newcommand{\scannetppclasstoilet}{\textcolor{scannetpp_color_toilet}{\ding{108}}~\texttt{toilet}}
\newcommand{\scannetppclasspaper}{\textcolor{scannetpp_color_paper}{\ding{108}}~\texttt{paper}}
\newcommand{\scannetppclassprinter}{\textcolor{scannetpp_color_printer}{\ding{108}}~\texttt{printer}}
\newcommand{\scannetppclassposter}{\textcolor{scannetpp_color_poster}{\ding{108}}~\texttt{poster}}
\newcommand{\scannetppclasspainting}{\textcolor{scannetpp_color_painting}{\ding{108}}~\texttt{painting}}
\newcommand{\scannetppclassmicrowave}{\textcolor{scannetpp_color_microwave}{\ding{108}}~\texttt{microwave}}
\newcommand{\scannetppclassboard}{\textcolor{scannetpp_color_board}{\ding{108}}~\texttt{board}}
\newcommand{\scannetppclassshoes}{\textcolor{scannetpp_color_shoes}{\ding{108}}~\texttt{shoes}}
\newcommand{\scannetppclasssocket}{\textcolor{scannetpp_color_socket}{\ding{108}}~\texttt{socket}}
\newcommand{\scannetppclassbottle}{\textcolor{scannetpp_color_bottle}{\ding{108}}~\texttt{bottle}}
\newcommand{\scannetppclassbucket}{\textcolor{scannetpp_color_bucket}{\ding{108}}~\texttt{bucket}}
\newcommand{\scannetppclasscushion}{\textcolor{scannetpp_color_cushion}{\ding{108}}~\texttt{cushion}}
\newcommand{\scannetppclassbasket}{\textcolor{scannetpp_color_basket}{\ding{108}}~\texttt{basket}}
\newcommand{\scannetppclassshoerack}{\textcolor{scannetpp_color_shoerack}{\ding{108}}~\texttt{shoe rack}}
\newcommand{\scannetppclasstelephone}{\textcolor{scannetpp_color_telephone}{\ding{108}}~\texttt{telephone}}
\newcommand{\scannetppclassfilefolder}{\textcolor{scannetpp_color_filefolder}{\ding{108}}~\texttt{file folder}}
\newcommand{\scannetppclasscloth}{\textcolor{scannetpp_color_cloth}{\ding{108}}~\texttt{cloth}}
\newcommand{\scannetppclassblindrail}{\textcolor{scannetpp_color_blindrail}{\ding{108}}~\texttt{blind rail}}
\newcommand{\scannetppclasslaptop}{\textcolor{scannetpp_color_laptop}{\ding{108}}~\texttt{laptop}}
\newcommand{\scannetppclassplantpot}{\textcolor{scannetpp_color_plantpot}{\ding{108}}~\texttt{plant pot}}
\newcommand{\scannetppclassexhaustfan}{\textcolor{scannetpp_color_exhaustfan}{\ding{108}}~\texttt{exhaust fan}}
\newcommand{\scannetppclasscup}{\textcolor{scannetpp_color_cup}{\ding{108}}~\texttt{cup}}
\newcommand{\scannetppclasscoathanger}{\textcolor{scannetpp_color_coathanger}{\ding{108}}~\texttt{coat hanger}}
\newcommand{\scannetppclasslightswitch}{\textcolor{scannetpp_color_lightswitch}{\ding{108}}~\texttt{light switch}}
\newcommand{\scannetppclassspeaker}{\textcolor{scannetpp_color_speaker}{\ding{108}}~\texttt{speaker}}
\newcommand{\scannetppclasstablelamp}{\textcolor{scannetpp_color_tablelamp}{\ding{108}}~\texttt{table lamp}}
\newcommand{\scannetppclassairvent}{\textcolor{scannetpp_color_airvent}{\ding{108}}~\texttt{air vent}}
\newcommand{\scannetppclassclotheshanger}{\textcolor{scannetpp_color_clotheshanger}{\ding{108}}~\texttt{clothes hanger}}
\newcommand{\scannetppclasskettle}{\textcolor{scannetpp_color_kettle}{\ding{108}}~\texttt{kettle}}
\newcommand{\scannetppclasssmokedetector}{\textcolor{scannetpp_color_smokedetector}{\ding{108}}~\texttt{smoke detector}}
\newcommand{\scannetppclasscontainer}{\textcolor{scannetpp_color_container}{\ding{108}}~\texttt{container}}
\newcommand{\scannetppclasspowerstrip}{\textcolor{scannetpp_color_powerstrip}{\ding{108}}~\texttt{power strip}}
\newcommand{\scannetppclassslippers}{\textcolor{scannetpp_color_slippers}{\ding{108}}~\texttt{slippers}}
\newcommand{\scannetppclasspaperbag}{\textcolor{scannetpp_color_paperbag}{\ding{108}}~\texttt{paper bag}}
\newcommand{\scannetppclassmouse}{\textcolor{scannetpp_color_mouse}{\ding{108}}~\texttt{mouse}}
\newcommand{\scannetppclasscuttingboard}{\textcolor{scannetpp_color_cuttingboard}{\ding{108}}~\texttt{cutting board}}
\newcommand{\scannetppclasstoiletpaper}{\textcolor{scannetpp_color_toiletpaper}{\ding{108}}~\texttt{toilet paper}}
\newcommand{\scannetppclasspapertowel}{\textcolor{scannetpp_color_papertowel}{\ding{108}}~\texttt{paper towel}}
\newcommand{\scannetppclasspot}{\textcolor{scannetpp_color_pot}{\ding{108}}~\texttt{pot}}
\newcommand{\scannetppclassclock}{\textcolor{scannetpp_color_clock}{\ding{108}}~\texttt{clock}}
\newcommand{\scannetppclasspan}{\textcolor{scannetpp_color_pan}{\ding{108}}~\texttt{pan}}
\newcommand{\scannetppclasstap}{\textcolor{scannetpp_color_tap}{\ding{108}}~\texttt{tap}}
\newcommand{\scannetppclassjar}{\textcolor{scannetpp_color_jar}{\ding{108}}~\texttt{jar}}
\newcommand{\scannetppclasssoapdispenser}{\textcolor{scannetpp_color_soapdispenser}{\ding{108}}~\texttt{soap dispenser}}
\newcommand{\scannetppclassbinder}{\textcolor{scannetpp_color_binder}{\ding{108}}~\texttt{binder}}
\newcommand{\scannetppclassbowl}{\textcolor{scannetpp_color_bowl}{\ding{108}}~\texttt{bowl}}
\newcommand{\scannetppclasstissuebox}{\textcolor{scannetpp_color_tissuebox}{\ding{108}}~\texttt{tissue box}}
\newcommand{\scannetppclasswhiteboarderaser}{\textcolor{scannetpp_color_whiteboarderaser}{\ding{108}}~\texttt{whiteboard eraser}}
\newcommand{\scannetppclasstoiletbrush}{\textcolor{scannetpp_color_toiletbrush}{\ding{108}}~\texttt{toilet brush}}
\newcommand{\scannetppclassspraybottle}{\textcolor{scannetpp_color_spraybottle}{\ding{108}}~\texttt{spray bottle}}
\newcommand{\scannetppclassheadphones}{\textcolor{scannetpp_color_headphones}{\ding{108}}~\texttt{headphones}}
\newcommand{\scannetppclassstapler}{\textcolor{scannetpp_color_stapler}{\ding{108}}~\texttt{stapler}}
\newcommand{\scannetppclassmarker}{\textcolor{scannetpp_color_marker}{\ding{108}}~\texttt{marker}}
\definecolor{scannet_color_wall}{RGB}{174,199,232}
\definecolor{scannet_color_chair}{RGB}{188,189,34}
\definecolor{scannet_color_floor}{RGB}{152,223,138}
\definecolor{scannet_color_table}{RGB}{255,152,150}
\definecolor{scannet_color_door}{RGB}{214,39,40}
\definecolor{scannet_color_couch}{RGB}{91,135,229}
\definecolor{scannet_color_cabinet}{RGB}{31,119,180}
\definecolor{scannet_color_shelf}{RGB}{229,91,104}
\definecolor{scannet_color_desk}{RGB}{247,182,210}
\definecolor{scannet_color_officechair}{RGB}{91,229,110}
\definecolor{scannet_color_bed}{RGB}{255,187,120}
\definecolor{scannet_color_pillow}{RGB}{141,91,229}
\definecolor{scannet_color_sink}{RGB}{112,128,144}
\definecolor{scannet_color_picture}{RGB}{196,156,148}
\definecolor{scannet_color_window}{RGB}{197,176,213}
\definecolor{scannet_color_toilet}{RGB}{44,160,44}
\definecolor{scannet_color_bookshelf}{RGB}{148,103,189}
\definecolor{scannet_color_monitor}{RGB}{229,91,223}
\definecolor{scannet_color_curtain}{RGB}{219,219,141}
\definecolor{scannet_color_book}{RGB}{192,229,91}
\definecolor{scannet_color_armchair}{RGB}{88,218,137}
\definecolor{scannet_color_coffeetable}{RGB}{58,98,137}
\definecolor{scannet_color_box}{RGB}{177,82,239}
\definecolor{scannet_color_refrigerator}{RGB}{255,127,14}
\definecolor{scannet_color_lamp}{RGB}{237,204,37}
\definecolor{scannet_color_kitchencabinet}{RGB}{41,206,32}
\definecolor{scannet_color_towel}{RGB}{62,143,148}
\definecolor{scannet_color_clothes}{RGB}{34,14,130}
\definecolor{scannet_color_tv}{RGB}{143,45,115}
\definecolor{scannet_color_nightstand}{RGB}{137,63,14}
\definecolor{scannet_color_counter}{RGB}{23,190,207}
\definecolor{scannet_color_dresser}{RGB}{16,212,139}
\definecolor{scannet_color_stool}{RGB}{90,119,201}
\definecolor{scannet_color_cushion}{RGB}{125,30,141}
\definecolor{scannet_color_plant}{RGB}{150,53,56}
\definecolor{scannet_color_ceiling}{RGB}{186,197,62}
\definecolor{scannet_color_bathtub}{RGB}{227,119,194}
\definecolor{scannet_color_endtable}{RGB}{38,100,128}
\definecolor{scannet_color_diningtable}{RGB}{120,31,243}
\definecolor{scannet_color_keyboard}{RGB}{154,59,103}
\definecolor{scannet_color_bag}{RGB}{169,137,78}
\definecolor{scannet_color_backpack}{RGB}{143,245,111}
\definecolor{scannet_color_toiletpaper}{RGB}{37,230,205}
\definecolor{scannet_color_printer}{RGB}{14,16,155}
\definecolor{scannet_color_tvstand}{RGB}{196,51,182}
\definecolor{scannet_color_whiteboard}{RGB}{237,80,38}
\definecolor{scannet_color_blanket}{RGB}{138,175,62}
\definecolor{scannet_color_showercurtain}{RGB}{158,218,229}
\definecolor{scannet_color_trashcan}{RGB}{38,96,167}
\definecolor{scannet_color_closet}{RGB}{190,77,246}
\definecolor{scannet_color_stairs}{RGB}{208,49,84}
\definecolor{scannet_color_microwave}{RGB}{208,193,72}
\definecolor{scannet_color_stove}{RGB}{55,220,57}
\definecolor{scannet_color_shoe}{RGB}{10,125,140}
\definecolor{scannet_color_computertower}{RGB}{76,38,202}
\definecolor{scannet_color_bottle}{RGB}{191,28,135}
\definecolor{scannet_color_bin}{RGB}{211,120,42}
\definecolor{scannet_color_ottoman}{RGB}{118,174,76}
\definecolor{scannet_color_bench}{RGB}{17,242,171}
\definecolor{scannet_color_board}{RGB}{20,65,247}
\definecolor{scannet_color_washingmachine}{RGB}{208,61,222}
\definecolor{scannet_color_mirror}{RGB}{162,62,60}
\definecolor{scannet_color_copier}{RGB}{210,235,62}
\definecolor{scannet_color_basket}{RGB}{45,152,72}
\definecolor{scannet_color_sofachair}{RGB}{35,107,149}
\definecolor{scannet_color_filecabinet}{RGB}{160,89,237}
\definecolor{scannet_color_fan}{RGB}{227,56,125}
\definecolor{scannet_color_laptop}{RGB}{169,143,81}
\definecolor{scannet_color_shower}{RGB}{42,143,20}
\definecolor{scannet_color_paper}{RGB}{25,160,151}
\definecolor{scannet_color_person}{RGB}{82,75,227}
\definecolor{scannet_color_papertoweldispenser}{RGB}{253,59,222}
\definecolor{scannet_color_oven}{RGB}{240,130,89}
\definecolor{scannet_color_blinds}{RGB}{123,172,47}
\definecolor{scannet_color_rack}{RGB}{71,194,133}
\definecolor{scannet_color_plate}{RGB}{24,94,205}
\definecolor{scannet_color_blackboard}{RGB}{134,16,179}
\definecolor{scannet_color_piano}{RGB}{159,32,52}
\definecolor{scannet_color_suitcase}{RGB}{213,208,88}
\definecolor{scannet_color_rail}{RGB}{64,158,70}
\definecolor{scannet_color_radiator}{RGB}{18,163,194}
\definecolor{scannet_color_recyclingbin}{RGB}{65,29,153}
\definecolor{scannet_color_container}{RGB}{177,10,109}
\definecolor{scannet_color_wardrobe}{RGB}{152,83,7}
\definecolor{scannet_color_soapdispenser}{RGB}{83,175,30}
\definecolor{scannet_color_telephone}{RGB}{18,199,153}
\definecolor{scannet_color_bucket}{RGB}{61,81,208}
\definecolor{scannet_color_clock}{RGB}{213,85,216}
\definecolor{scannet_color_stand}{RGB}{170,53,42}
\definecolor{scannet_color_light}{RGB}{161,192,38}
\definecolor{scannet_color_laundrybasket}{RGB}{23,241,91}
\definecolor{scannet_color_pipe}{RGB}{12,103,170}
\definecolor{scannet_color_clothesdryer}{RGB}{151,41,245}
\definecolor{scannet_color_guitar}{RGB}{133,51,80}
\definecolor{scannet_color_toiletpaperholder}{RGB}{184,162,91}
\definecolor{scannet_color_seat}{RGB}{50,138,38}
\definecolor{scannet_color_speaker}{RGB}{31,237,236}
\definecolor{scannet_color_column}{RGB}{39,19,208}
\definecolor{scannet_color_bicycle}{RGB}{223,27,180}
\definecolor{scannet_color_ladder}{RGB}{254,141,85}
\definecolor{scannet_color_bathroomstall}{RGB}{97,144,39}
\definecolor{scannet_color_showerwall}{RGB}{106,231,176}
\definecolor{scannet_color_cup}{RGB}{12,61,162}
\definecolor{scannet_color_jacket}{RGB}{124,66,140}
\definecolor{scannet_color_storagebin}{RGB}{137,66,73}
\definecolor{scannet_color_coffeemaker}{RGB}{250,253,26}
\definecolor{scannet_color_dishwasher}{RGB}{55,191,73}
\definecolor{scannet_color_papertowelroll}{RGB}{60,126,146}
\definecolor{scannet_color_machine}{RGB}{153,108,234}
\definecolor{scannet_color_mat}{RGB}{184,58,125}
\definecolor{scannet_color_windowsill}{RGB}{135,84,14}
\definecolor{scannet_color_bar}{RGB}{139,248,91}
\definecolor{scannet_color_toaster}{RGB}{53,200,172}
\definecolor{scannet_color_bulletinboard}{RGB}{63,69,134}
\definecolor{scannet_color_ironingboard}{RGB}{190,75,186}
\definecolor{scannet_color_fireplace}{RGB}{127,63,52}
\definecolor{scannet_color_soapdish}{RGB}{141,182,25}
\definecolor{scannet_color_kitchencounter}{RGB}{56,144,89}
\definecolor{scannet_color_doorframe}{RGB}{64,160,250}
\definecolor{scannet_color_toiletpaperdispenser}{RGB}{182,86,245}
\definecolor{scannet_color_minifridge}{RGB}{139,18,53}
\definecolor{scannet_color_fireextinguisher}{RGB}{134,120,54}
\definecolor{scannet_color_ball}{RGB}{49,165,42}
\definecolor{scannet_color_hat}{RGB}{51,128,133}
\definecolor{scannet_color_showercurtainrod}{RGB}{44,21,163}
\definecolor{scannet_color_watercooler}{RGB}{232,93,193}
\definecolor{scannet_color_papercutter}{RGB}{176,102,54}
\definecolor{scannet_color_tray}{RGB}{116,217,17}
\definecolor{scannet_color_showerdoor}{RGB}{54,209,150}
\definecolor{scannet_color_pillar}{RGB}{60,99,204}
\definecolor{scannet_color_ledge}{RGB}{129,43,144}
\definecolor{scannet_color_toasteroven}{RGB}{252,100,106}
\definecolor{scannet_color_mouse}{RGB}{187,196,73}
\definecolor{scannet_color_toiletseatcoverdispenser}{RGB}{13,158,40}
\definecolor{scannet_color_furniture}{RGB}{52,122,152}
\definecolor{scannet_color_cart}{RGB}{128,76,202}
\definecolor{scannet_color_storagecontainer}{RGB}{187,50,115}
\definecolor{scannet_color_scale}{RGB}{180,141,71}
\definecolor{scannet_color_tissuebox}{RGB}{77,208,35}
\definecolor{scannet_color_lightswitch}{RGB}{72,183,168}
\definecolor{scannet_color_crate}{RGB}{97,99,203}
\definecolor{scannet_color_poweroutlet}{RGB}{172,22,158}
\definecolor{scannet_color_decoration}{RGB}{155,64,40}
\definecolor{scannet_color_sign}{RGB}{118,159,30}
\definecolor{scannet_color_projector}{RGB}{69,252,148}
\definecolor{scannet_color_closetdoor}{RGB}{45,103,173}
\definecolor{scannet_color_vacuumcleaner}{RGB}{111,38,149}
\definecolor{scannet_color_candle}{RGB}{184,9,49}
\definecolor{scannet_color_plunger}{RGB}{188,174,67}
\definecolor{scannet_color_stuffedanimal}{RGB}{53,206,53}
\definecolor{scannet_color_headphones}{RGB}{97,235,252}
\definecolor{scannet_color_dishrack}{RGB}{66,32,182}
\definecolor{scannet_color_broom}{RGB}{236,114,195}
\definecolor{scannet_color_guitarcase}{RGB}{241,154,83}
\definecolor{scannet_color_rangehood}{RGB}{133,240,52}
\definecolor{scannet_color_dustpan}{RGB}{16,205,144}
\definecolor{scannet_color_hairdryer}{RGB}{75,101,198}
\definecolor{scannet_color_waterbottle}{RGB}{237,95,251}
\definecolor{scannet_color_handicapbar}{RGB}{191,52,49}
\definecolor{scannet_color_purse}{RGB}{227,254,54}
\definecolor{scannet_color_vent}{RGB}{49,206,87}
\definecolor{scannet_color_showerfloor}{RGB}{48,113,150}
\definecolor{scannet_color_waterpitcher}{RGB}{125,73,182}
\definecolor{scannet_color_mailbox}{RGB}{229,32,114}
\definecolor{scannet_color_bowl}{RGB}{158,119,28}
\definecolor{scannet_color_paperbag}{RGB}{60,205,27}
\definecolor{scannet_color_alarmclock}{RGB}{18,215,201}
\definecolor{scannet_color_musicstand}{RGB}{79,76,153}
\definecolor{scannet_color_projectorscreen}{RGB}{134,13,116}
\definecolor{scannet_color_divider}{RGB}{192,97,63}
\definecolor{scannet_color_laundrydetergent}{RGB}{108,163,18}
\definecolor{scannet_color_bathroomcounter}{RGB}{95,220,156}
\definecolor{scannet_color_object}{RGB}{98,141,208}
\definecolor{scannet_color_bathroomvanity}{RGB}{144,19,193}
\definecolor{scannet_color_closetwall}{RGB}{166,36,57}
\definecolor{scannet_color_laundryhamper}{RGB}{212,202,34}
\definecolor{scannet_color_bathroomstalldoor}{RGB}{23,206,34}
\definecolor{scannet_color_ceilinglight}{RGB}{91,211,236}
\definecolor{scannet_color_trashbin}{RGB}{79,55,137}
\definecolor{scannet_color_dumbbell}{RGB}{182,19,117}
\definecolor{scannet_color_stairrail}{RGB}{134,76,14}
\definecolor{scannet_color_tube}{RGB}{87,185,28}
\definecolor{scannet_color_bathroomcabinet}{RGB}{82,224,187}
\definecolor{scannet_color_cdcase}{RGB}{92,110,214}
\definecolor{scannet_color_closetrod}{RGB}{168,80,171}
\definecolor{scannet_color_coffeekettle}{RGB}{197,63,51}
\definecolor{scannet_color_structure}{RGB}{175,199,77}
\definecolor{scannet_color_showerhead}{RGB}{62,180,98}
\definecolor{scannet_color_keyboardpiano}{RGB}{8,91,150}
\definecolor{scannet_color_caseofwaterbottles}{RGB}{77,15,130}
\definecolor{scannet_color_coatrack}{RGB}{154,65,96}
\definecolor{scannet_color_storageorganizer}{RGB}{197,152,11}
\definecolor{scannet_color_foldedchair}{RGB}{59,155,45}
\definecolor{scannet_color_firealarm}{RGB}{12,147,145}
\definecolor{scannet_color_powerstrip}{RGB}{54,35,219}
\definecolor{scannet_color_calendar}{RGB}{210,73,181}
\definecolor{scannet_color_poster}{RGB}{221,124,77}
\definecolor{scannet_color_pottedplant}{RGB}{149,214,66}
\definecolor{scannet_color_luggage}{RGB}{72,185,134}
\definecolor{scannet_color_mattress}{RGB}{42,94,198}
\newcommand{\scannetclasswall}{\textcolor{scannet_color_wall}{\ding{108}}~\texttt{wall}}
\newcommand{\scannetclasschair}{\textcolor{scannet_color_chair}{\ding{108}}~\texttt{chair}}
\newcommand{\scannetclassfloor}{\textcolor{scannet_color_floor}{\ding{108}}~\texttt{floor}}
\newcommand{\scannetclasstable}{\textcolor{scannet_color_table}{\ding{108}}~\texttt{table}}
\newcommand{\scannetclassdoor}{\textcolor{scannet_color_door}{\ding{108}}~\texttt{door}}
\newcommand{\scannetclasscouch}{\textcolor{scannet_color_couch}{\ding{108}}~\texttt{couch}}
\newcommand{\scannetclasscabinet}{\textcolor{scannet_color_cabinet}{\ding{108}}~\texttt{cabinet}}
\newcommand{\scannetclassshelf}{\textcolor{scannet_color_shelf}{\ding{108}}~\texttt{shelf}}
\newcommand{\scannetclassdesk}{\textcolor{scannet_color_desk}{\ding{108}}~\texttt{desk}}
\newcommand{\scannetclassofficechair}{\textcolor{scannet_color_officechair}{\ding{108}}~\texttt{office chair}}
\newcommand{\scannetclassbed}{\textcolor{scannet_color_bed}{\ding{108}}~\texttt{bed}}
\newcommand{\scannetclasspillow}{\textcolor{scannet_color_pillow}{\ding{108}}~\texttt{pillow}}
\newcommand{\scannetclasssink}{\textcolor{scannet_color_sink}{\ding{108}}~\texttt{sink}}
\newcommand{\scannetclasspicture}{\textcolor{scannet_color_picture}{\ding{108}}~\texttt{picture}}
\newcommand{\scannetclasswindow}{\textcolor{scannet_color_window}{\ding{108}}~\texttt{window}}
\newcommand{\scannetclasstoilet}{\textcolor{scannet_color_toilet}{\ding{108}}~\texttt{toilet}}
\newcommand{\scannetclassbookshelf}{\textcolor{scannet_color_bookshelf}{\ding{108}}~\texttt{bookshelf}}
\newcommand{\scannetclassmonitor}{\textcolor{scannet_color_monitor}{\ding{108}}~\texttt{monitor}}
\newcommand{\scannetclasscurtain}{\textcolor{scannet_color_curtain}{\ding{108}}~\texttt{curtain}}
\newcommand{\scannetclassbook}{\textcolor{scannet_color_book}{\ding{108}}~\texttt{book}}
\newcommand{\scannetclassarmchair}{\textcolor{scannet_color_armchair}{\ding{108}}~\texttt{armchair}}
\newcommand{\scannetclasscoffeetable}{\textcolor{scannet_color_coffeetable}{\ding{108}}~\texttt{coffee table}}
\newcommand{\scannetclassbox}{\textcolor{scannet_color_box}{\ding{108}}~\texttt{box}}
\newcommand{\scannetclassrefrigerator}{\textcolor{scannet_color_refrigerator}{\ding{108}}~\texttt{refrigerator}}
\newcommand{\scannetclasslamp}{\textcolor{scannet_color_lamp}{\ding{108}}~\texttt{lamp}}
\newcommand{\scannetclasskitchencabinet}{\textcolor{scannet_color_kitchencabinet}{\ding{108}}~\texttt{kitchen cabinet}}
\newcommand{\scannetclasstowel}{\textcolor{scannet_color_towel}{\ding{108}}~\texttt{towel}}
\newcommand{\scannetclassclothes}{\textcolor{scannet_color_clothes}{\ding{108}}~\texttt{clothes}}
\newcommand{\scannetclasstv}{\textcolor{scannet_color_tv}{\ding{108}}~\texttt{tv}}
\newcommand{\scannetclassnightstand}{\textcolor{scannet_color_nightstand}{\ding{108}}~\texttt{nightstand}}
\newcommand{\scannetclasscounter}{\textcolor{scannet_color_counter}{\ding{108}}~\texttt{counter}}
\newcommand{\scannetclassdresser}{\textcolor{scannet_color_dresser}{\ding{108}}~\texttt{dresser}}
\newcommand{\scannetclassstool}{\textcolor{scannet_color_stool}{\ding{108}}~\texttt{stool}}
\newcommand{\scannetclasscushion}{\textcolor{scannet_color_cushion}{\ding{108}}~\texttt{cushion}}
\newcommand{\scannetclassplant}{\textcolor{scannet_color_plant}{\ding{108}}~\texttt{plant}}
\newcommand{\scannetclassceiling}{\textcolor{scannet_color_ceiling}{\ding{108}}~\texttt{ceiling}}
\newcommand{\scannetclassbathtub}{\textcolor{scannet_color_bathtub}{\ding{108}}~\texttt{bathtub}}
\newcommand{\scannetclassendtable}{\textcolor{scannet_color_endtable}{\ding{108}}~\texttt{end table}}
\newcommand{\scannetclassdiningtable}{\textcolor{scannet_color_diningtable}{\ding{108}}~\texttt{dining table}}
\newcommand{\scannetclasskeyboard}{\textcolor{scannet_color_keyboard}{\ding{108}}~\texttt{keyboard}}
\newcommand{\scannetclassbag}{\textcolor{scannet_color_bag}{\ding{108}}~\texttt{bag}}
\newcommand{\scannetclassbackpack}{\textcolor{scannet_color_backpack}{\ding{108}}~\texttt{backpack}}
\newcommand{\scannetclasstoiletpaper}{\textcolor{scannet_color_toiletpaper}{\ding{108}}~\texttt{toilet paper}}
\newcommand{\scannetclassprinter}{\textcolor{scannet_color_printer}{\ding{108}}~\texttt{printer}}
\newcommand{\scannetclasstvstand}{\textcolor{scannet_color_tvstand}{\ding{108}}~\texttt{tv stand}}
\newcommand{\scannetclasswhiteboard}{\textcolor{scannet_color_whiteboard}{\ding{108}}~\texttt{whiteboard}}
\newcommand{\scannetclassblanket}{\textcolor{scannet_color_blanket}{\ding{108}}~\texttt{blanket}}
\newcommand{\scannetclassshowercurtain}{\textcolor{scannet_color_showercurtain}{\ding{108}}~\texttt{shower curtain}}
\newcommand{\scannetclasstrashcan}{\textcolor{scannet_color_trashcan}{\ding{108}}~\texttt{trash can}}
\newcommand{\scannetclasscloset}{\textcolor{scannet_color_closet}{\ding{108}}~\texttt{closet}}
\newcommand{\scannetclassstairs}{\textcolor{scannet_color_stairs}{\ding{108}}~\texttt{stairs}}
\newcommand{\scannetclassmicrowave}{\textcolor{scannet_color_microwave}{\ding{108}}~\texttt{microwave}}
\newcommand{\scannetclassstove}{\textcolor{scannet_color_stove}{\ding{108}}~\texttt{stove}}
\newcommand{\scannetclassshoe}{\textcolor{scannet_color_shoe}{\ding{108}}~\texttt{shoe}}
\newcommand{\scannetclasscomputertower}{\textcolor{scannet_color_computertower}{\ding{108}}~\texttt{computer tower}}
\newcommand{\scannetclassbottle}{\textcolor{scannet_color_bottle}{\ding{108}}~\texttt{bottle}}
\newcommand{\scannetclassbin}{\textcolor{scannet_color_bin}{\ding{108}}~\texttt{bin}}
\newcommand{\scannetclassottoman}{\textcolor{scannet_color_ottoman}{\ding{108}}~\texttt{ottoman}}
\newcommand{\scannetclassbench}{\textcolor{scannet_color_bench}{\ding{108}}~\texttt{bench}}
\newcommand{\scannetclassboard}{\textcolor{scannet_color_board}{\ding{108}}~\texttt{board}}
\newcommand{\scannetclasswashingmachine}{\textcolor{scannet_color_washingmachine}{\ding{108}}~\texttt{washing machine}}
\newcommand{\scannetclassmirror}{\textcolor{scannet_color_mirror}{\ding{108}}~\texttt{mirror}}
\newcommand{\scannetclasscopier}{\textcolor{scannet_color_copier}{\ding{108}}~\texttt{copier}}
\newcommand{\scannetclassbasket}{\textcolor{scannet_color_basket}{\ding{108}}~\texttt{basket}}
\newcommand{\scannetclasssofachair}{\textcolor{scannet_color_sofachair}{\ding{108}}~\texttt{sofa chair}}
\newcommand{\scannetclassfilecabinet}{\textcolor{scannet_color_filecabinet}{\ding{108}}~\texttt{file cabinet}}
\newcommand{\scannetclassfan}{\textcolor{scannet_color_fan}{\ding{108}}~\texttt{fan}}
\newcommand{\scannetclasslaptop}{\textcolor{scannet_color_laptop}{\ding{108}}~\texttt{laptop}}
\newcommand{\scannetclassshower}{\textcolor{scannet_color_shower}{\ding{108}}~\texttt{shower}}
\newcommand{\scannetclasspaper}{\textcolor{scannet_color_paper}{\ding{108}}~\texttt{paper}}
\newcommand{\scannetclassperson}{\textcolor{scannet_color_person}{\ding{108}}~\texttt{person}}
\newcommand{\scannetclasspapertoweldispenser}{\textcolor{scannet_color_papertoweldispenser}{\ding{108}}~\texttt{paper towel dispenser}}
\newcommand{\scannetclassoven}{\textcolor{scannet_color_oven}{\ding{108}}~\texttt{oven}}
\newcommand{\scannetclassblinds}{\textcolor{scannet_color_blinds}{\ding{108}}~\texttt{blinds}}
\newcommand{\scannetclassrack}{\textcolor{scannet_color_rack}{\ding{108}}~\texttt{rack}}
\newcommand{\scannetclassplate}{\textcolor{scannet_color_plate}{\ding{108}}~\texttt{plate}}
\newcommand{\scannetclassblackboard}{\textcolor{scannet_color_blackboard}{\ding{108}}~\texttt{blackboard}}
\newcommand{\scannetclasspiano}{\textcolor{scannet_color_piano}{\ding{108}}~\texttt{piano}}
\newcommand{\scannetclasssuitcase}{\textcolor{scannet_color_suitcase}{\ding{108}}~\texttt{suitcase}}
\newcommand{\scannetclassrail}{\textcolor{scannet_color_rail}{\ding{108}}~\texttt{rail}}
\newcommand{\scannetclassradiator}{\textcolor{scannet_color_radiator}{\ding{108}}~\texttt{radiator}}
\newcommand{\scannetclassrecyclingbin}{\textcolor{scannet_color_recyclingbin}{\ding{108}}~\texttt{recycling bin}}
\newcommand{\scannetclasscontainer}{\textcolor{scannet_color_container}{\ding{108}}~\texttt{container}}
\newcommand{\scannetclasswardrobe}{\textcolor{scannet_color_wardrobe}{\ding{108}}~\texttt{wardrobe}}
\newcommand{\scannetclasssoapdispenser}{\textcolor{scannet_color_soapdispenser}{\ding{108}}~\texttt{soap dispenser}}
\newcommand{\scannetclasstelephone}{\textcolor{scannet_color_telephone}{\ding{108}}~\texttt{telephone}}
\newcommand{\scannetclassbucket}{\textcolor{scannet_color_bucket}{\ding{108}}~\texttt{bucket}}
\newcommand{\scannetclassclock}{\textcolor{scannet_color_clock}{\ding{108}}~\texttt{clock}}
\newcommand{\scannetclassstand}{\textcolor{scannet_color_stand}{\ding{108}}~\texttt{stand}}
\newcommand{\scannetclasslight}{\textcolor{scannet_color_light}{\ding{108}}~\texttt{light}}
\newcommand{\scannetclasslaundrybasket}{\textcolor{scannet_color_laundrybasket}{\ding{108}}~\texttt{laundry basket}}
\newcommand{\scannetclasspipe}{\textcolor{scannet_color_pipe}{\ding{108}}~\texttt{pipe}}
\newcommand{\scannetclassclothesdryer}{\textcolor{scannet_color_clothesdryer}{\ding{108}}~\texttt{clothes dryer}}
\newcommand{\scannetclassguitar}{\textcolor{scannet_color_guitar}{\ding{108}}~\texttt{guitar}}
\newcommand{\scannetclasstoiletpaperholder}{\textcolor{scannet_color_toiletpaperholder}{\ding{108}}~\texttt{toilet paper holder}}
\newcommand{\scannetclassseat}{\textcolor{scannet_color_seat}{\ding{108}}~\texttt{seat}}
\newcommand{\scannetclassspeaker}{\textcolor{scannet_color_speaker}{\ding{108}}~\texttt{speaker}}
\newcommand{\scannetclasscolumn}{\textcolor{scannet_color_column}{\ding{108}}~\texttt{column}}
\newcommand{\scannetclassbicycle}{\textcolor{scannet_color_bicycle}{\ding{108}}~\texttt{bicycle}}
\newcommand{\scannetclassladder}{\textcolor{scannet_color_ladder}{\ding{108}}~\texttt{ladder}}
\newcommand{\scannetclassbathroomstall}{\textcolor{scannet_color_bathroomstall}{\ding{108}}~\texttt{bathroom stall}}
\newcommand{\scannetclassshowerwall}{\textcolor{scannet_color_showerwall}{\ding{108}}~\texttt{shower wall}}
\newcommand{\scannetclasscup}{\textcolor{scannet_color_cup}{\ding{108}}~\texttt{cup}}
\newcommand{\scannetclassjacket}{\textcolor{scannet_color_jacket}{\ding{108}}~\texttt{jacket}}
\newcommand{\scannetclassstoragebin}{\textcolor{scannet_color_storagebin}{\ding{108}}~\texttt{storage bin}}
\newcommand{\scannetclasscoffeemaker}{\textcolor{scannet_color_coffeemaker}{\ding{108}}~\texttt{coffee maker}}
\newcommand{\scannetclassdishwasher}{\textcolor{scannet_color_dishwasher}{\ding{108}}~\texttt{dishwasher}}
\newcommand{\scannetclasspapertowelroll}{\textcolor{scannet_color_papertowelroll}{\ding{108}}~\texttt{paper towel roll}}
\newcommand{\scannetclassmachine}{\textcolor{scannet_color_machine}{\ding{108}}~\texttt{machine}}
\newcommand{\scannetclassmat}{\textcolor{scannet_color_mat}{\ding{108}}~\texttt{mat}}
\newcommand{\scannetclasswindowsill}{\textcolor{scannet_color_windowsill}{\ding{108}}~\texttt{windowsill}}
\newcommand{\scannetclassbar}{\textcolor{scannet_color_bar}{\ding{108}}~\texttt{bar}}
\newcommand{\scannetclasstoaster}{\textcolor{scannet_color_toaster}{\ding{108}}~\texttt{toaster}}
\newcommand{\scannetclassbulletinboard}{\textcolor{scannet_color_bulletinboard}{\ding{108}}~\texttt{bulletin board}}
\newcommand{\scannetclassironingboard}{\textcolor{scannet_color_ironingboard}{\ding{108}}~\texttt{ironing board}}
\newcommand{\scannetclassfireplace}{\textcolor{scannet_color_fireplace}{\ding{108}}~\texttt{fireplace}}
\newcommand{\scannetclasssoapdish}{\textcolor{scannet_color_soapdish}{\ding{108}}~\texttt{soap dish}}
\newcommand{\scannetclasskitchencounter}{\textcolor{scannet_color_kitchencounter}{\ding{108}}~\texttt{kitchen counter}}
\newcommand{\scannetclassdoorframe}{\textcolor{scannet_color_doorframe}{\ding{108}}~\texttt{doorframe}}
\newcommand{\scannetclasstoiletpaperdispenser}{\textcolor{scannet_color_toiletpaperdispenser}{\ding{108}}~\texttt{toilet paper dispenser}}
\newcommand{\scannetclassminifridge}{\textcolor{scannet_color_minifridge}{\ding{108}}~\texttt{mini fridge}}
\newcommand{\scannetclassfireextinguisher}{\textcolor{scannet_color_fireextinguisher}{\ding{108}}~\texttt{fire extinguisher}}
\newcommand{\scannetclassball}{\textcolor{scannet_color_ball}{\ding{108}}~\texttt{ball}}
\newcommand{\scannetclasshat}{\textcolor{scannet_color_hat}{\ding{108}}~\texttt{hat}}
\newcommand{\scannetclassshowercurtainrod}{\textcolor{scannet_color_showercurtainrod}{\ding{108}}~\texttt{shower curtain rod}}
\newcommand{\scannetclasswatercooler}{\textcolor{scannet_color_watercooler}{\ding{108}}~\texttt{water cooler}}
\newcommand{\scannetclasspapercutter}{\textcolor{scannet_color_papercutter}{\ding{108}}~\texttt{paper cutter}}
\newcommand{\scannetclasstray}{\textcolor{scannet_color_tray}{\ding{108}}~\texttt{tray}}
\newcommand{\scannetclassshowerdoor}{\textcolor{scannet_color_showerdoor}{\ding{108}}~\texttt{shower door}}
\newcommand{\scannetclasspillar}{\textcolor{scannet_color_pillar}{\ding{108}}~\texttt{pillar}}
\newcommand{\scannetclassledge}{\textcolor{scannet_color_ledge}{\ding{108}}~\texttt{ledge}}
\newcommand{\scannetclasstoasteroven}{\textcolor{scannet_color_toasteroven}{\ding{108}}~\texttt{toaster oven}}
\newcommand{\scannetclassmouse}{\textcolor{scannet_color_mouse}{\ding{108}}~\texttt{mouse}}
\newcommand{\scannetclasstoiletseatcoverdispenser}{\textcolor{scannet_color_toiletseatcoverdispenser}{\ding{108}}~\texttt{toilet seat cover dispenser}}
\newcommand{\scannetclassfurniture}{\textcolor{scannet_color_furniture}{\ding{108}}~\texttt{furniture}}
\newcommand{\scannetclasscart}{\textcolor{scannet_color_cart}{\ding{108}}~\texttt{cart}}
\newcommand{\scannetclassstoragecontainer}{\textcolor{scannet_color_storagecontainer}{\ding{108}}~\texttt{storage container}}
\newcommand{\scannetclassscale}{\textcolor{scannet_color_scale}{\ding{108}}~\texttt{scale}}
\newcommand{\scannetclasstissuebox}{\textcolor{scannet_color_tissuebox}{\ding{108}}~\texttt{tissue box}}
\newcommand{\scannetclasslightswitch}{\textcolor{scannet_color_lightswitch}{\ding{108}}~\texttt{light switch}}
\newcommand{\scannetclasscrate}{\textcolor{scannet_color_crate}{\ding{108}}~\texttt{crate}}
\newcommand{\scannetclasspoweroutlet}{\textcolor{scannet_color_poweroutlet}{\ding{108}}~\texttt{power outlet}}
\newcommand{\scannetclassdecoration}{\textcolor{scannet_color_decoration}{\ding{108}}~\texttt{decoration}}
\newcommand{\scannetclasssign}{\textcolor{scannet_color_sign}{\ding{108}}~\texttt{sign}}
\newcommand{\scannetclassprojector}{\textcolor{scannet_color_projector}{\ding{108}}~\texttt{projector}}
\newcommand{\scannetclassclosetdoor}{\textcolor{scannet_color_closetdoor}{\ding{108}}~\texttt{closet door}}
\newcommand{\scannetclassvacuumcleaner}{\textcolor{scannet_color_vacuumcleaner}{\ding{108}}~\texttt{vacuum cleaner}}
\newcommand{\scannetclasscandle}{\textcolor{scannet_color_candle}{\ding{108}}~\texttt{candle}}
\newcommand{\scannetclassplunger}{\textcolor{scannet_color_plunger}{\ding{108}}~\texttt{plunger}}
\newcommand{\scannetclassstuffedanimal}{\textcolor{scannet_color_stuffedanimal}{\ding{108}}~\texttt{stuffed animal}}
\newcommand{\scannetclassheadphones}{\textcolor{scannet_color_headphones}{\ding{108}}~\texttt{headphones}}
\newcommand{\scannetclassdishrack}{\textcolor{scannet_color_dishrack}{\ding{108}}~\texttt{dish rack}}
\newcommand{\scannetclassbroom}{\textcolor{scannet_color_broom}{\ding{108}}~\texttt{broom}}
\newcommand{\scannetclassguitarcase}{\textcolor{scannet_color_guitarcase}{\ding{108}}~\texttt{guitar case}}
\newcommand{\scannetclassrangehood}{\textcolor{scannet_color_rangehood}{\ding{108}}~\texttt{range hood}}
\newcommand{\scannetclassdustpan}{\textcolor{scannet_color_dustpan}{\ding{108}}~\texttt{dustpan}}
\newcommand{\scannetclasshairdryer}{\textcolor{scannet_color_hairdryer}{\ding{108}}~\texttt{hair dryer}}
\newcommand{\scannetclasswaterbottle}{\textcolor{scannet_color_waterbottle}{\ding{108}}~\texttt{water bottle}}
\newcommand{\scannetclasshandicapbar}{\textcolor{scannet_color_handicapbar}{\ding{108}}~\texttt{handicap bar}}
\newcommand{\scannetclasspurse}{\textcolor{scannet_color_purse}{\ding{108}}~\texttt{purse}}
\newcommand{\scannetclassvent}{\textcolor{scannet_color_vent}{\ding{108}}~\texttt{vent}}
\newcommand{\scannetclassshowerfloor}{\textcolor{scannet_color_showerfloor}{\ding{108}}~\texttt{shower floor}}
\newcommand{\scannetclasswaterpitcher}{\textcolor{scannet_color_waterpitcher}{\ding{108}}~\texttt{water pitcher}}
\newcommand{\scannetclassmailbox}{\textcolor{scannet_color_mailbox}{\ding{108}}~\texttt{mailbox}}
\newcommand{\scannetclassbowl}{\textcolor{scannet_color_bowl}{\ding{108}}~\texttt{bowl}}
\newcommand{\scannetclasspaperbag}{\textcolor{scannet_color_paperbag}{\ding{108}}~\texttt{paper bag}}
\newcommand{\scannetclassalarmclock}{\textcolor{scannet_color_alarmclock}{\ding{108}}~\texttt{alarm clock}}
\newcommand{\scannetclassmusicstand}{\textcolor{scannet_color_musicstand}{\ding{108}}~\texttt{music stand}}
\newcommand{\scannetclassprojectorscreen}{\textcolor{scannet_color_projectorscreen}{\ding{108}}~\texttt{projector screen}}
\newcommand{\scannetclassdivider}{\textcolor{scannet_color_divider}{\ding{108}}~\texttt{divider}}
\newcommand{\scannetclasslaundrydetergent}{\textcolor{scannet_color_laundrydetergent}{\ding{108}}~\texttt{laundry detergent}}
\newcommand{\scannetclassbathroomcounter}{\textcolor{scannet_color_bathroomcounter}{\ding{108}}~\texttt{bathroom counter}}
\newcommand{\scannetclassobject}{\textcolor{scannet_color_object}{\ding{108}}~\texttt{object}}
\newcommand{\scannetclassbathroomvanity}{\textcolor{scannet_color_bathroomvanity}{\ding{108}}~\texttt{bathroom vanity}}
\newcommand{\scannetclassclosetwall}{\textcolor{scannet_color_closetwall}{\ding{108}}~\texttt{closet wall}}
\newcommand{\scannetclasslaundryhamper}{\textcolor{scannet_color_laundryhamper}{\ding{108}}~\texttt{laundry hamper}}
\newcommand{\scannetclassbathroomstalldoor}{\textcolor{scannet_color_bathroomstalldoor}{\ding{108}}~\texttt{bathroom stall door}}
\newcommand{\scannetclassceilinglight}{\textcolor{scannet_color_ceilinglight}{\ding{108}}~\texttt{ceiling light}}
\newcommand{\scannetclasstrashbin}{\textcolor{scannet_color_trashbin}{\ding{108}}~\texttt{trash bin}}
\newcommand{\scannetclassdumbbell}{\textcolor{scannet_color_dumbbell}{\ding{108}}~\texttt{dumbbell}}
\newcommand{\scannetclassstairrail}{\textcolor{scannet_color_stairrail}{\ding{108}}~\texttt{stair rail}}
\newcommand{\scannetclasstube}{\textcolor{scannet_color_tube}{\ding{108}}~\texttt{tube}}
\newcommand{\scannetclassbathroomcabinet}{\textcolor{scannet_color_bathroomcabinet}{\ding{108}}~\texttt{bathroom cabinet}}
\newcommand{\scannetclasscdcase}{\textcolor{scannet_color_cdcase}{\ding{108}}~\texttt{cd case}}
\newcommand{\scannetclassclosetrod}{\textcolor{scannet_color_closetrod}{\ding{108}}~\texttt{closet rod}}
\newcommand{\scannetclasscoffeekettle}{\textcolor{scannet_color_coffeekettle}{\ding{108}}~\texttt{coffee kettle}}
\newcommand{\scannetclassstructure}{\textcolor{scannet_color_structure}{\ding{108}}~\texttt{structure}}
\newcommand{\scannetclassshowerhead}{\textcolor{scannet_color_showerhead}{\ding{108}}~\texttt{shower head}}
\newcommand{\scannetclasskeyboardpiano}{\textcolor{scannet_color_keyboardpiano}{\ding{108}}~\texttt{keyboard piano}}
\newcommand{\scannetclasscaseofwaterbottles}{\textcolor{scannet_color_caseofwaterbottles}{\ding{108}}~\texttt{case of water bottles}}
\newcommand{\scannetclasscoatrack}{\textcolor{scannet_color_coatrack}{\ding{108}}~\texttt{coat rack}}
\newcommand{\scannetclassstorageorganizer}{\textcolor{scannet_color_storageorganizer}{\ding{108}}~\texttt{storage organizer}}
\newcommand{\scannetclassfoldedchair}{\textcolor{scannet_color_foldedchair}{\ding{108}}~\texttt{folded chair}}
\newcommand{\scannetclassfirealarm}{\textcolor{scannet_color_firealarm}{\ding{108}}~\texttt{fire alarm}}
\newcommand{\scannetclasspowerstrip}{\textcolor{scannet_color_powerstrip}{\ding{108}}~\texttt{power strip}}
\newcommand{\scannetclasscalendar}{\textcolor{scannet_color_calendar}{\ding{108}}~\texttt{calendar}}
\newcommand{\scannetclassposter}{\textcolor{scannet_color_poster}{\ding{108}}~\texttt{poster}}
\newcommand{\scannetclasspottedplant}{\textcolor{scannet_color_pottedplant}{\ding{108}}~\texttt{potted plant}}
\newcommand{\scannetclassluggage}{\textcolor{scannet_color_luggage}{\ding{108}}~\texttt{luggage}}
\newcommand{\scannetclassmattress}{\textcolor{scannet_color_mattress}{\ding{108}}~\texttt{mattress}}

\begin{abstract}
Open-Vocabulary Semantic Segmentation (OVSS) is a key perception capability for autonomous mobile robots, yet its accuracy degrades under domain shift, especially indoors, where a robot moves frequently between heterogeneous rooms and scenes. 
Standard continual test-time adaptation methods require costly online fine-tuning and risk overfitting to the current domain. In contrast, model merging methods adapt once before deployment or select experts independently per frame, neglecting the temporal correlation in the robot's data stream. 
To bridge the gap between them, we propose \textbf{NEMO} (\textbf{N}avigating \textbf{E}xperts, \textbf{M}erging \textbf{O}nline), a training-free framework for continual test-time adaptation of OVSS models. 
From a library of domain-specific LoRA experts, NEMO retrieves the most relevant adapters at each frame via multi-descriptor indexing and introduces a continual merging strategy to fuse adapters over time. 
On ScanNet and ScanNet++, and with two OVSS architectures, NEMO consistently outperforms state-of-the-art model merging baselines. We further validate it on a scene graph generated with data from a real robot-mounted RGB-D camera, demonstrating its effectiveness for real-world deployments of autonomous robots.
\vspace{-0.4cm}
\end{abstract}    
\section{Introduction}


Open-Vocabulary Semantic Segmentation (OVSS) enables flexible per-pixel image classification by aligning visual and textual features in a shared latent space~\cite{clip}, whose similarity is then decoded into a dense semantic mask~\cite{catseg, sed}.
This property makes OVSS particularly attractive for enabling open-world perception in autonomous mobile robots. The label space can be defined during deployment using text queries, enabling the model to be deployed as is, without any class-specific training~\cite{fm_fusion, sg_nav}. 


\begin{figure}
    \centering
    \includegraphics[width=1\linewidth]{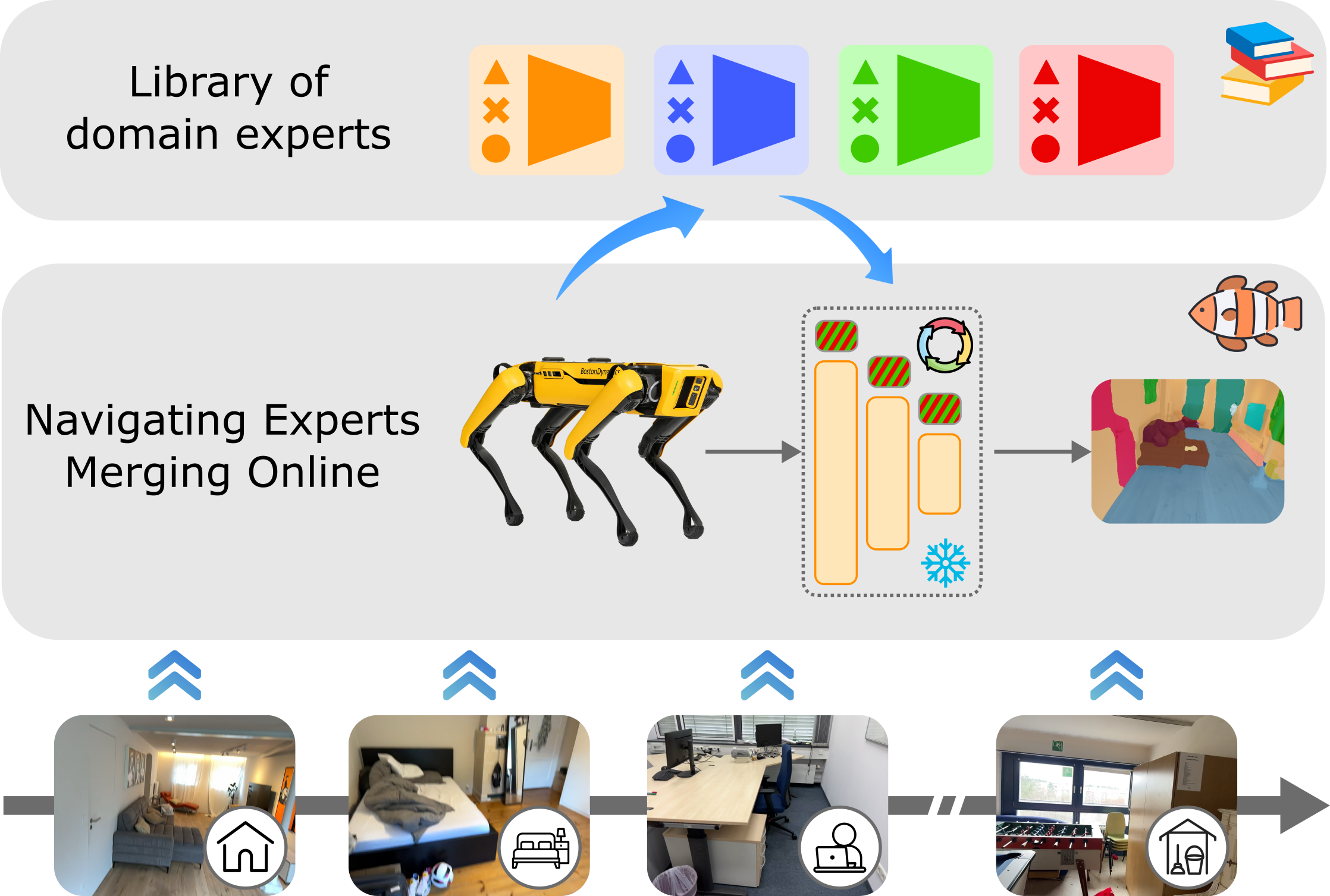}
    \caption{\textbf{Overview.} NEMO is a framework for training-free continual test-time adaptation for autonomous mobile robots. It leverages a large library of adapters (domain experts) that are continuously retrieved and aggregated inside a frozen architecture.}
    \label{fig:nemo_overview}
\vspace{-0.5cm}
\end{figure}

However, OVSS models remain vulnerable to \emph{domain shift}: a distribution change after deployment inevitably degrades accuracy~\cite{semla,test_time_ovvs_adaptation,adapt_3d_models}. This is particularly severe for mobile robots. On the one hand, being trained on large datasets of curated images, OVSS models neglect the challenging conditions under which a robot perceives the world: everything is observed through low-cost or noisy sensors, under varying lighting conditions, and from narrow points of view in which objects are partially visible. On the other hand, a robot faces \emph{multiple target domains} during deployment: it moves across rooms (\eg, offices, kitchens, bedrooms) and environment types (\eg, university facilities or apartments), switching frequently between them~\cite{ucsa_neural_rendering, instance_guided_adaptation, multi_view_consistency}. Therefore, adaptation must take place at \emph{test time} using the stream of images the robot observes during operation.


The literature offers two complementary families of methods for addressing domain adaptation under mutable conditions: Continual Test-Time Adaptation (CTTA) and Model Merging (MM). CTTA fine-tunes the model on the fly, leveraging self-supervised approaches such as the well-established teacher-student framework~\cite{cotta_wang, ecotta,vida}. However, this paradigm presents critical issues for perception in autonomous robots. First, it requires a delicate balance between plasticity and stability: fast adaptation is essential to handle frequent domain transitions, yet sufficient generalization is needed to prevent overfitting and error accumulation over long streams~\cite{hybrid_tta}. Second, practical concerns arise for deployments on real platforms: updating the model online through expensive backpropagation costs latency, memory, and energy on the robot's hardware. 
In contrast, MM builds on the intuition that the knowledge for a domain may already exist in other pre-trained experts (either entire models~\cite{tf_model_merging} or lightweight adapters~\cite{lora}). Following this, adaptation is achieved by combining multiple experts~\cite{lora} relevant to the current domain~\cite{tf_model_merging}. 
While this paradigm provides fast adaptation and avoids overfitting by construction, existing methods either perform merging once before deployment~\cite{adamerging, symerge}, consider only a few experts~\cite{dawin, mingle}, or select experts independently for each sample~\cite{logo, semla}, and none of them exploits the temporal continuity of the data streams a robot observes.

In this paper, we bridge the gap between CTTA and MM by proposing \textbf{NEMO} (\textbf{N}avigating \textbf{E}xperts, \textbf{M}erging \textbf{O}nline), a \emph{training-free} approach for \emph{continual test-time adaptation} (TF-CTTA) of OVSS models (Figure~\ref{fig:nemo_overview}). We build a library of Low-Rank Adapters (LoRAs)~\cite{lora}, each encoding knowledge from a specific domain (\eg, an environment or a room). At test time, the robot relies on a frozen domain navigator (\eg, CLIP~\cite{clip}) to embed the current frame and retrieve the few experts most relevant to it; they are then merged and attached to the model. The recent approach of SemLA~\cite{semla} partially fulfills these characteristics, but with two important limitations. (i) Each domain is indexed by a single descriptor, leading to a coarse domain characterization that becomes unreliable as the library grows to hundreds of experts, and (ii) the adaptation context is reset frame by frame as each image is treated independently as a separate domain. NEMO addresses both. First, a multi-descriptor index provides a finer characterization of each domain, thus improving the retrieval procedure. Second, a continual merging strategy that, by fusing adapters trained in similar domains, enables the model to evolve smoothly with the environment while keeping the model complexity constant. Our contributions are summarized as follows:
\begin{itemize}
    \item \textbf{MM for continual OVSS.} To the best of our knowledge, we are the first to apply model merging for OVSS in a continual setting, with an extensive evaluation on large-scale indoor datasets (ScanNet~\cite{scannet} and ScanNet++~\cite{scannetpp}).
    \item \textbf{Training-free continual test-time adaptation.} We propose NEMO, a framework for domain adaptation designed for perception in autonomous robots. It is efficient (no gradient backpropagation required at test time), extensible (new experts can be easily integrated into the library at any time), and flexible (backbone-agnostic). 
    \item \textbf{Extensive evaluation on real-world data.} We extensively validate NEMO on two off-the-shelf OVSS models~\cite{catseg, sed} against multiple MM baselines. NEMO consistently outperforms all competitors, and its deployment for scene graph generation with a robotic RGB-D camera further confirms its effectiveness for robotic perception.
\end{itemize}

\section{Related Work}
\label{sec:sota}

\paragraph{Semantic segmentation.} This task assigns a class label to each pixel of an image~\cite{segmentation_survey}. While classic architectures~\cite{fcn,deeplabv3plus,segformer,mask2former} predict them over a label set fixed at training time, modern OVSS models based on CLIP~\cite{clip} remove this constraint by embedding images and text in a shared latent space, enabling segmentation from arbitrary textual queries defined at test time. These architectures fall into three main families. The first group performs OVSS using solely a frozen CLIP, but modifies its last attention layer~\cite{maskclip,sclip,proxyclip}. The second group, instead, extends a frozen CLIP with a small module (\eg, a mask proposal network) trained on a few segmentation data~\cite{zegformer,zsseg,odise,san,fcclip}. The third family combines with a dense decoder and fine-tunes the entire model on large-scale segmentation data, achieving the highest accuracy~\cite{lseg, openseg, catseg, sed}. Our NEMO framework is backbone-agnostic and only requires linear layers to attach LoRA adapters~\cite{lora}. To assess this, we perform experiments using CAT-Seg~\cite{catseg} and SED~\cite{sed}, two off-the-shelf models based on Vision Transformer~\cite{vit} and ConvNeXt~\cite{convnext}, respectively.


\paragraph{Continual test-time adaptation.} Domain adaptation addresses the loss of accuracy when the data seen at deployment (the target domain) differs from the source data the model was trained on. Classical methods perform unsupervised domain adaptation (UDA) for semantic segmentation by adversarially aligning features or output distributions between source and target domains~\cite{ganin2015unsupervised, adaptsegnet}. More recent methods, instead, leverage self-training on target pseudo-labels~\cite{dacs,daformer,hoyer2023mic}. While UDA assumes a static target domain, 
Continual Test-Time Adaptation (CTTA) considers more realistic settings where the domain is mutable over time; therefore, the model requires adaptation at test time~\cite{cotta_wang}. In this field, the teacher-student framework is the dominant approach, with variants incorporating regularization, adapters, or parameter selection to mitigate error accumulation and catastrophic forgetting~\cite{ecotta, vida, controllable_ctta}, including methods targeting robotic perception~\cite{dist_aware_ctta, multimodal_ctta}. However, two key challenges remain. On long sequences, pseudo-label errors still accumulate~\cite{rdumb}, and every update needs backpropagation, which on a robot's hardware costs latency, memory, and energy. NEMO shares the goal of CTTA (\ie, a model that continuously adapts) but replaces gradient updates with retrieval and merging of pre-trained experts, avoiding both error accumulation and overfitting.

\paragraph{Model Merging.} MM combines several fine-tuned models, or adapters, into one set of parameters without re-training. Two separate questions are involved: how to combine the weights of a given set of experts (\ie, \emph{merging strategies}), and which/when experts to combine (\ie, \emph{merging frameworks}). Merging strategies range from weight averaging~\cite{modelsoup, tf_model_merging} and task arithmetic~\cite{task_arithmetic} to rules that limit interference between experts, by trimming parameters and resolving sign conflicts~\cite{ties}, by dropping and rescaling deltas~\cite{dare}, or by aligning LoRAs in a shared SVD basis~\cite{knots}. In contrast, merging frameworks operate under assumptions that do not directly translate to our setting. AdaMerging~\cite{adamerging}, SyMerge~\cite{symerge}, and MINGLE~\cite{mingle} assume a small fixed set of experts and learn merging coefficients at test time, so they need backpropagation. Instead, DaWin~\cite{dawin} and qa-FLoRA~\cite{qaflora} are training-free but still assume a closed set of experts. LoGo~\cite{logo} requires a forward pass for each adapter to score their relevance on a single input, a requirement that does not scale to libraries with thousands of experts. Closer to our setting, AdapterSoup~\cite{adapter_soup}, MoLE~\cite{mixture_of_lora_experts}, and~\cite{reusing_loras} select which LoRAs to merge for each input but rely on a learned router: the library is fixed after training, and adding a new expert requires retraining the router. All frameworks above also target language or image classification. Training-free online adaptation exists for 3D vision-language models, but keeps a cache of class prototypes rather than experts~\cite{adapt_3d_models}. The only framework for OVSS that can be directly applied in our setting is SemLA~\cite{semla}, which represents our strongest baseline. It indexes each expert with one CLIP embedding and merges the retrieved experts frame by frame at test time.

\paragraph{Positioning of our work.} NEMO sits between CTTA and MM. Like CTTA, it adapts an OVSS model along a temporally correlated stream. Like MM, gradient backpropagation is avoided at test time. NEMO is a merging framework for continual test-time adaptation that decides which experts to retrieve and how to merge them inside the model. 
With respect to SemLA~\cite{semla}, our closest competitor, NEMO introduces two key advances: (i) a multi-descriptor index that provides a finer characterization of each domain, improving the retrieval reliability compared to using a single embedding; and (ii) a continual merging strategy that fuses new experts with those already active, enabling the model to evolve smoothly with the scene rather than resetting it every frame. To the best of our knowledge, NEMO is the first MM method for adapting OVSS models in continual settings.



\section{Methodology}

\begin{figure*}
    \centering
    \includegraphics[width=1\linewidth]{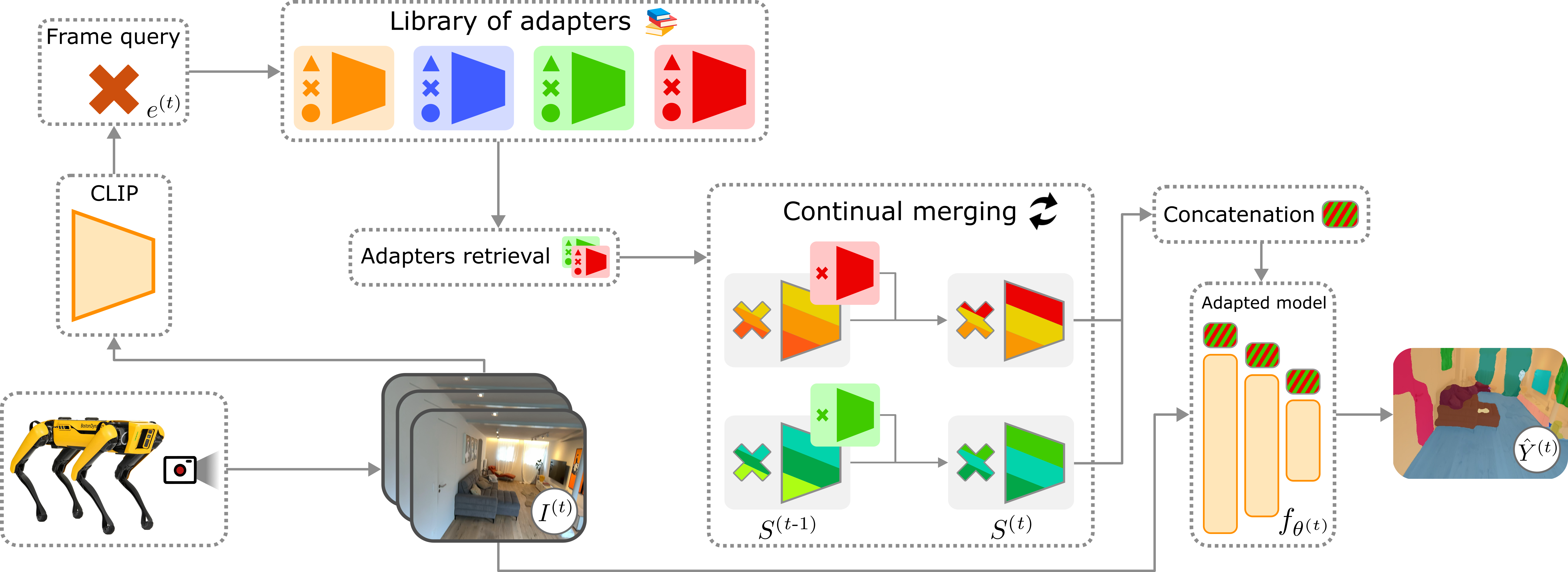}
    \caption{\textbf{Framework overview.} Each image is encoded through CLIP, and the resulting embedding is used as a query for adapter retrieval. The adapters most aligned with the current frame are then integrated into the model using a continual merging strategy.}
    \label{fig:method}
\vspace{-0.5cm}
\end{figure*}

\subsection{Problem Formulation}
\label{sec:method:problem}

This paper addresses the problem of \emph{training-free continual test-time adaptation} (TF-CTTA) for OVSS. Given an input image $I$ and a set of textual object categories $\mathbf{O}$, an OVSS model $f$ parameterized by $\theta_s$ produces a dense semantic prediction $\hat{Y}$ by correlating each image pixel with the textual categories $\hat{Y} = f_{\theta_s}(I, \mathbf{O})$.
We make no assumptions about the architecture, which can be any OVSS model whose parameters $\theta_s$ have been pre-trained on a \emph{source} dataset $\mathcal{S}$.
At test time, the OVSS model is deployed in an unseen \emph{target} domain, where it has to segment a stream of temporally correlated images $\mathcal{T}=[I^{(t)}\mid t=1,\ldots, T]$ as perceived by an autonomous mobile robot.


TF-CTTA aims to continuously adapt the model at each timestep $t$ in the new domain. At test time, the model parameters $\theta^{(t)}$ are updated for each image $I^{(t)}\in \mathcal{T}$, yielding an evolving model $f_{\theta^{(t)}}$ with improved performance in the target perception stream $\mathcal{T}$. This process is constrained by three main challenges: (i) ground-truth labels of the target data are unavailable, (ii) the model evolves online using the stream of images in $\mathcal{T}$, and (iii) the adaptation is training-free, meaning that using backpropagation is not allowed. 

\subsection{Continual Adaptation via Adapter Merging}

To address the problem described above, we propose \textbf{NEMO} (\textbf{N}avigating \textbf{E}xperts, \textbf{M}erging \textbf{O}nline), a framework that provides adaptation to any OVSS model deployed in continual settings. Instead of fine-tuning the model online, NEMO adapts frame-by-frame by \emph{navigating} through CLIP a library of Low-Rank Adapters (LoRAs)~\cite{lora} to retrieve a pool of experts relevant to the current image, that are then \emph{merged online} into the model weights. This idea builds on the recent work of SemLA~\cite{semla}. Each LoRA is paired with a CLIP embedding describing the training domain. At test time, the current frame is encoded by CLIP, which is then used to retrieve a pool of relevant adapters that are attached to the model.  While promising, this framework presents two important limitations when applied in our continual settings. (i) Each domain is described by a single CLIP embedding, which is not enough for encoding the various visual aspects of an environment. (ii) The adapters are replaced frame-by-frame without considering the evolution of the data stream. NEMO overcomes both these issues by proposing a multi-descriptor indexing system to enhance adapters retrieval, and a continual merging strategy allowing the model to evolve over time, thus providing reliable and robust adaptation. 



\subsection{Library of LoRA Adapters}

The first step of our framework 
consists of building a library of experts.
For each domain $E_i \in \mathbf{E}$, we attach to the model a Low-Rank Adapter (LoRA)~\cite{lora} formally defined as $\Delta\theta_i = \{\Delta W^{(l)}\}_{l \in \theta_s}$. It contains all the updates $\Delta W=BA\in \mathbb{R}^{r \times c}$ for the $l$ linear layers of model parameters $\theta_s$, where $A \in \mathbb{R}^{z \times c}$ and $B \in \mathbb{R}^{r \times z}$ are low-rank matrices with $z \ll \min(r, c)$. We optimize $\Delta\theta_i$ offline using a standard segmentation loss on $E_i$, keeping $\theta_s$ frozen.  

\subsubsection{Generate Domain Descriptors}\label{sec:method:domain_descriptors}

After training the expert of a domain $E_i$, we build a set of descriptors $D_i$ to encode its visual aspect. To this end, we embed every image of the domain with the visual encoder of CLIP, formally 
$
\{e_j \:|\: e_j = \text{CLIP}(I_j), \: \forall\, I_j \in E_i\}.
$
All these embeddings are clustered into $C$ groups using k-means, so that images sharing a similar appearance (\eg, close viewpoint, similar furniture, or coming from the same sub-area of the environment) fall into the same cluster. The resulting centroids form the set of descriptors for the domain $E_i$:
\begin{equation}
    D_i = \{d_i^{(1)}, \dots, d_i^{(C)}\}, \qquad d_i^{(c)} = \frac{1}{|\mathcal{P}_c|}\sum_{j \in \mathcal{P}_c} e_j,
\end{equation}
where $\mathcal{P}_c$ denotes the set of images assigned to the $c$-th cluster, while $e_j$ are their CLIP-derived embeddings. Each descriptor thus summarizes one visual aspect of $E_i$, and together they characterize the domain more finely than a single centroid.

\subsubsection{Composition of the Adapters Library}

The library of adapters is the collection of all the experts paired with their descriptors, formally defined as:
\begin{equation}
\mathcal{L} = \bigl\{(D_i, \Delta\theta_i) \;\big|\; i = 1, \ldots, |\mathbf{E}|\bigr\}.
\end{equation}
Note that the library is naturally extensible: whenever a new annotated domain $E_{\text{new}}$ becomes available, coming from a new dataset or from data collected by a robot, the corresponding expert and descriptors can be integrated by
$
\mathcal{L} = \mathcal{L} \cup \bigl\{(D_{\text{new}}, \Delta\theta_{\text{new}})\bigr\}.
$

\subsection{Continual Test-Time Adaptation}

The second step leverages the library of adapters for continual test-time adaptation. Frame-by-frame, NEMO retrieves a pool of relevant experts using CLIP as a domain navigator, and merges them with the previously loaded ones.

\subsubsection{Adapters Retrieval}

Each frame $I^{(t)} \in \mathcal{T}$ is encoded with CLIP, thus obtaining an embedding $e^{(t)}= \text{CLIP}(I^{(t)})$.
This embedding $e^{(t)}$ is then used as a query to retrieve the top-$K$ adapters trained on similar data. This is achieved
by measuring the similarity between $e^{(t)}$ and each domain $E_i$ in the library, which is defined as the minimum distance between the query $ e^ {(t)} $ and any of its descriptors in $D_i$. As in SemLA~\cite{semla}, we adopt Euclidean distance:
\begin{equation}
\text{dist}(e^{(t)}, D_i) = \min_{c} \,\|e^{(t)} - d_i^{(c)}\|_2.
\end{equation}
The top-$K$ adapters with the smallest $\text{dist}(e^{(t)}, D_i)$ are then selected for adaptation.

\subsubsection{Continual Adapters Merging}

The top-$K$ adapters retrieved for the frame $I^{(t)}$ are fused with the adapters already loaded in the model.
To do this, NEMO maintains $K$ adapter slots within the model
\begin{equation}
S^{(t)} = \bigl\{(d_k^{(t)}, \Delta\theta_k^{(t)}) \;\big|\; k = 1, \ldots, K\bigr\},
\end{equation}
each holding the LoRA parameters $\Delta\theta_k^{(t)}$ and a domain descriptor $d_k^{(t)}$, both updated at every timestamp $t$. These slots accumulate domain-specific knowledge over time. At $t=1$, the top-$K$ retrieved adapters are copied directly into the slots for initialization. Afterwards, the top-$K$ retrieved adapters are gradually fused into the existing slots through three steps: assignment, merging, and concatenation.

\paragraph{Assignment.} Since the retrieved adapters change at every frame, 
it is essential to pair each of them
with the slot whose accumulated knowledge comes from a similar domain: blending LoRAs trained on unrelated domains causes weight interference~\cite{ties} and degrades the merged adapter.
To this end, we formulate the pairing between retrieved adapters and slots as an optimal matching over descriptor distances, solved with the Hungarian algorithm:
\begin{equation}
\mathcal{A}^* = \arg\min_{\mathcal{A} \in \Pi} \sum_{(k,j) \in \mathcal{A}} \|d_k^{(t-1)} - d_j^{(t)}\|_2,
\end{equation}
where $\Pi$ is the set of all matches, $d_k^{(t-1)}$ is the descriptor of the $k$-th slot accumulated until the last frame $t-1$, while $d_j^{(t)}$ is the descriptor of the $j$-th adapter retrieved at step $t$.

\paragraph{Merging.} 
Each slot $k$ is then updated by averaging its accumulated descriptor and LoRA parameters with those of the matched retrieved adapter $j$. For each pair $(k,j) \in \mathcal{A}^*$,
\begin{equation}
d_k^{(t)} = \frac{d_k^{(t-1)} + d_j^{(t)}}{2}
\:\: \text{and} \:\:
M_k^{(t)} = \frac{M_k^{(t-1)} + M_j^{(t)}}{2},
\label{eq:merging}
\end{equation}
where $M \in \{A, B\}$ denotes the low-rank matrices of each LoRA
layer $l$. This yields the updated slots
$S^{(t)} = \{(d_k^{(t)}, \Delta\theta_k^{(t)})\}_{k=1}^{K}$
for timestep $t$,
where each $\Delta\theta_k^{(t)}$ collects the layer-wise updates
$\Delta W_k^{(t)} = B_k^{(t)} A_k^{(t)}$ computed from the merged matrices of
Equation~\ref{eq:merging}.
This gradual accumulation brings two important benefits. First, fusing adapters over time yields a more robust adaptation given the temporal correlation of the stream. Second, the merging limits the effect of spurious retrievals: a wrong adapter is never applied alone but averaged within the slot.

\paragraph{Concatenation.} The $K$ updated slots are finally merged into a single adapter that is attached to the model. Similarly to SemLA~\cite{semla}, we use weight concatenation. Each $A$ matrix is rescaled by $\frac{1}{K}$ to equally balance the adapters' contribution. The final adapter $\Delta\theta^{(t)}_{\text{fused}} = \{\Delta W^{(l),(t)}_{\text{fused}}\}_{l \in \theta_s}$ is obtained by concatenating weight matrices along the rank dimension, so the update $\Delta W_{\text{fused}} = B_{\text{fused}} A_{\text{fused}} \in \mathbb{R}^{r \times c}$ is obtained from $A_{\text{fused}} \in \mathbb{R}^{zK \times c}$ and $B_{\text{fused}} \in \mathbb{R}^{r \times zK}$. $\Delta\theta^{(t)}_{\text{fused}}$ is combined with the source weights, obtaining the adapted model $f_{\theta^{(t)}}$, with $\theta^{(t)} = \theta_s + \Delta\theta^{(t)}_{\text{fused}}$, which is used for inference on the current frame $\hat{Y}^{(t)}=f_{\theta^{(t)}}(I^{(t)}, \mathbf{O})$.

\section{Evaluation}

\subsection{Experimental Setting}
\label{sec:evaluation:exp_settings}

\paragraph{Datasets.} Our evaluation benchmark is based on the two large-scale datasets of ScanNet~\cite{scannet} and ScanNet++~\cite{scannetpp}, containing annotated video sequences collected in 707 and 906 different indoor scenes, respectively, spanning a variety of scene types (\eg, apartments, kitchens, and offices).
As commonly done in robotics, each scene is modeled as a distinct domain, with its own object types,  textures,  lighting conditions, and visual aspects~\cite{instance_guided_adaptation, ucsa_neural_rendering, multi_view_consistency}.


\paragraph{Selected Architectures.} We evaluate NEMO on top of two state-of-the-art OVSS models: CAT-Seg~\cite{catseg} and SED~\cite{sed}. 
CAT-Seg employs a Vision Transformer~\cite{vit}, while SED adopts a ConvNeXt~\cite{convnext}, allowing us to assess the effectiveness of NEMO for different visual backbones.

\paragraph{Library Composition.} 
We train a LoRA adapter for each environment in ScanNet and ScanNet++ using iPhone data (\emph{excluding} the validation splits). 
LoRAs are attached to each linear layer of the visual encoder and the decoder, while the text encoder is not considered. We set the rank $z=8$. Adapters are trained until convergence using ground truth annotations in the ScanNet200~\cite{scannet200} label space for ScanNet, and the top-$100$ categories~\cite{scannetpp} for ScanNet++. For each scene, we compute $C=5$ domain descriptors. In total, our library contains $1421$ adapters, $565$ for ScanNet and $856$ for ScanNet++, as validation splits are excluded.

\begin{table*}[t]
    \centering
    \resizebox{\textwidth}{!}{%
    \begin{tabular}{cl|cccccccc|cccccccc|c}
    \toprule[1.05pt]
        & & \multicolumn{8}{c|}{ScanNet~\cite{scannet}} & \multicolumn{8}{c|}{ScanNet++~\cite{scannetpp}} & \\
        & \textbf{Method} & \textbf{Apt.} & \textbf{Bath.} & \textbf{Bed.} & \textbf{Liv.} & \textbf{Off.} & \textbf{Kit.} & \textbf{Class.} & \textbf{Val.} & \textbf{Apt.} & \textbf{Bath.} & \textbf{Bed.} & \textbf{Liv.} & \textbf{Off.} & \textbf{Kit.} & \textbf{Class.} & \textbf{Val.} & \textbf{Mean} \\
    \midrule[0.5pt]
         & \textbf{Zero-shot} & 36.0 & 42.4 & 43.2 & 43.0 & 40.1 & 43.0 & 51.8 & 44.7 & 38.9 & 47.7 & 38.8 & 40.8 & 39.8 & 42.6 & 45.2 & 43.1 & 42.6 \\
    \cmidrule[0.5pt]{2-19}
         & \textbf{Pre-adapt. (oracle)$^\dagger$} & & & & & & & & & & & & & & & & & \\
         & \hspace{1em}Model Soup~\cite{modelsoup} & 36.0 & 42.5 & 43.3 & 43.2 & 40.1 & 43.1 & 52.0 & 44.9 & 38.9 & 47.7 & 38.8 & 40.8 & 39.9 & 42.7 & 45.4 & 43.3 & 42.7 \\
         & \hspace{1em}Uniform~\cite{tf_model_merging} & 39.0 & 44.4 & 45.5 & 51.2 & 43.5 & 48.8 & 58.1 & 49.7 & 43.3 & 49.8 & 43.5 & 42.4 & 44.7 & 44.7 & 49.0 & 45.3 & 46.4 \\
    \cmidrule[0.5pt]{2-19}
         & \textbf{Pre-adapt. (full library)} & & & & & & & & & & & & & & & & & \\
         & \hspace{1em}Model Soup~\cite{modelsoup} & 36.0 & 42.4 & 43.2 & 43.1 & 40.1 & 43.0 & 51.8 & 44.7 & 38.9 & 47.7 & 38.8 & 40.8 & 39.8 & 42.6 & 45.2 & 43.2 & 42.6 \\
         & \hspace{1em}Uniform~\cite{tf_model_merging} & 38.7 & 42.0 & 43.2 & 46.7 & 43.4 & 43.5 & 57.3 & 46.8 & 41.4 & 49.1 & 41.6 & 43.9 & 41.8 & 43.9 & 46.5 & 44.0 & 44.6 \\
    \cmidrule[0.5pt]{2-19}
         & \textbf{Per-frame} & & & & & & & & & & & & & & & & & \\
         & \hspace{1em}SemLA~\cite{semla} & \second{46.7} & \second{50.0} & \second{48.3} & \second{52.0} & \second{46.0} & \second{50.8} & \second{58.9} & \second{51.7} & \second{43.3} & \second{50.4} & \second{44.4} & \second{44.6} & \second{45.5} & \second{45.6} & \second{53.4} & \second{46.4} & \second{48.6} \\
        \rowcolor{cvprblue!15}
        \cellcolor{white} & \hspace{1em}NEMO (ours) & \best{48.2} & \best{51.1} & \best{50.7} & \best{53.5} & \best{47.3} & \best{52.3} & \best{62.3} & \best{53.1} & \best{45.1} & \best{52.6} & \best{45.8} & \best{46.5} & \best{47.6} & \best{47.8} & \best{53.6} & \best{48.3} & \best{50.4} \\
        \rowcolor{cvprblue!15}
        \cellcolor{white}\multirow{-11}{*}{\rotatebox[origin=c]{90}{CAT-Seg~\cite{catseg}}} & \hspace{1em}$\Delta$ & \increment{+1.5} & \increment{+1.1} & \increment{+2.4} & \increment{+1.5} & \increment{+1.3} & \increment{+1.5} & \increment{+3.4} & \increment{+1.4} & \increment{+1.8} & \increment{+2.2} & \increment{+1.4} & \increment{+1.9} & \increment{+2.1} & \increment{+2.2} & \increment{+0.2} & \increment{+1.9} & \increment{+1.8} \\
    \midrule[1.1pt]
         & \textbf{Zero-shot} & 35.9 & 32.4 & 34.3 & 37.6 & 33.6 & 42.3 & 44.5 & 36.9 & 38.5 & 42.6 & 37.9 & 38.7 & 40.2 & 42.2 & 43.2 & 42.4 & 39.0 \\
    \cmidrule[0.5pt]{2-19}
         & \textbf{Pre-adapt. (oracle)$^\dagger$} & & & & & & & & & & & & & & & & & \\
         & \hspace{1em}Model Soup~\cite{modelsoup} & 35.9 & 32.7 & 34.5 & 38.0 & 33.7 & 42.7 & 45.6 & 37.9 & 38.6 & 42.8 & 38.0 & 38.8 & 40.3 & 42.4 & 43.8 & 42.8 & 39.3 \\
         & \hspace{1em}Uniform~\cite{tf_model_merging} & 38.9 & 44.5 & 42.3 & 49.4 & 40.1 & 48.5 & 57.3 & 47.5 & 43.6 & 51.8 & 44.0 & 41.4 & 44.8 & 45.1 & 49.1 & 45.9 & 45.9 \\
    \cmidrule[0.5pt]{2-19}
         & \textbf{Pre-adapt. (full library)} & & & & & & & & & & & & & & & & & \\
         & \hspace{1em}Model Soup~\cite{modelsoup} & 35.9 & 32.4 & 34.4 & 37.7 & 33.6 & 42.3 & 44.5 & 37.0 & 38.5 & 42.7 & 37.9 & 38.7 & 40.2 & 42.2 & 43.3 & 42.4 & 39.0 \\
         & \hspace{1em}Uniform~\cite{tf_model_merging} & 38.1 & 41.0 & 38.7 & 44.9 & 40.5 & 42.2 & 54.0 & 44.2 & 41.6 & 49.4 & 42.3 & 43.1 & 42.1 & 43.8 & 46.9 & 44.4 & 43.6 \\
    \cmidrule[0.5pt]{2-19}
         & \textbf{Per-frame} & & & & & & & & & & & & & & & & & \\
         & \hspace{1em}SemLA~\cite{semla} & \second{45.6} & \second{48.6} & \second{46.0} & \second{50.2} & \second{44.2} & \second{50.8} & \second{57.2} & \second{49.4} & \second{43.2} & \second{51.2} & \second{44.4} & \second{44.0} & \second{45.6} & \second{45.6} & \second{52.6} & \second{46.5} & \second{47.8} \\
        \rowcolor{cvprblue!15}
        \cellcolor{white} & \hspace{1em}NEMO (ours) & \best{48.0} & \best{50.8} & \best{48.5} & \best{52.6} & \best{45.6} & \best{52.4} & \best{60.6} & \best{51.5} & \best{45.5} & \best{53.8} & \best{46.1} & \best{46.0} & \best{48.0} & \best{48.4} & \best{54.1} & \best{49.1} & \best{50.1} \\
        \rowcolor{cvprblue!15}
        \cellcolor{white}\multirow{-11}{*}{\rotatebox[origin=c]{90}{SED~\cite{sed}}} & \hspace{1em}$\Delta$ & \increment{+2.4} & \increment{+2.2} & \increment{+2.5} & \increment{+2.4} & \increment{+1.4} & \increment{+1.6} & \increment{+3.4} & \increment{+2.1} & \increment{+2.3} & \increment{+2.6} & \increment{+1.7} & \increment{+2.0} & \increment{+2.4} & \increment{+2.8} & \increment{+1.5} & \increment{+2.6} & \increment{+2.3} \\
    \bottomrule[1.05pt]
    \end{tabular}
    }
    \caption{\textbf{Main results.} Performance (\best{best}, \second{second best}) comparing NEMO with different baselines. NEMO is evaluated using $C=5$ descriptors per domain. Both NEMO and SemLA use the top-$K=5$ adapters retrieved every frame.}
    \label{tab:main_results}
    \vspace{-0.4cm}
\end{table*}

\paragraph{Comparative Methods.}
We compare NEMO against the following baselines:
\begin{itemize}
    \item \textbf{Zero-shot:} the model without any adaptation or LoRA.
    \item \textbf{Pre-adaptation:} the adapters are merged once
    and attached to the model before inference. We evaluate two selection strategies. \textbf{Oracle} merges adapters trained on the same environment type as the target scene. This information is unavailable at test time, and a robot may cross several environment types in a single deployment. This baseline serves as a reference, and it is not ranked against the other methods. \textbf{Full library}, instead, combines all the adapters in the library.
    For each setting, we consider two strategies to merge the LoRA adapters:

        \begin{itemize}
        \item \textbf{Model Soup:} the parameters of the adapters are simply averaged in a single one, a variant of~\cite{modelsoup} applied to LoRAs rather than to entire models.
        \item \textbf{Uniform:} similar to~\cite{tf_model_merging} but tailored to LoRAs, the adapters are concatenated and each adapter’s weights are rescaled by $\frac{1}{N}$, where $N$ is the number of loaded adapters. Since the rank grows with $N$, the merged adapter is compressed via truncated SVD to match the rank of our method after concatenation.
    \end{itemize}
    \item \textbf{Per-frame:} 
    SemLA~\cite{semla}, where each adapter is paired with a single descriptor, and adapter selection and merging are performed independently for each frame using CLIP as a domain navigator. Adapters are merged by parameter concatenation with softmax coefficients.
\end{itemize}

\paragraph{Evaluation protocol.}
In all experiments, we use the entire library combining adapters from ScanNet and ScanNet++, without distinguishing the origin dataset of adapters at test-time. Results are measured with mean Intersection over Union (mIoU). Further details in supplementary material.


\subsection{Main Results}

Table~\ref{tab:main_results} reports the performance of each method on both datasets and architectures. Along with the validation split, which contains
scenes of any type, we perform an extensive evaluation on the full datasets by
considering the main environment types shared between them: apartments,
bathrooms, bedrooms, living rooms, offices, kitchens, and classrooms. To ensure
a fair evaluation on these scenes, we follow a \emph{leave-one-out}
protocol: when testing on a scene, the adapter trained on it is removed
from the library. This matches the protocol of the validation split, as no adapters have been trained on them.
NEMO outperforms all the baselines in every environment type and on both datasets, reaching an average mIoU of $50.4$ and $50.1$ with CAT-Seg and SED, respectively, confirming its robustness regardless of the underlying model.

Among the pre-adaptation methods, Model Soup~\cite{modelsoup} achieves almost no improvement over Zero-shot, even in the oracle setting. This confirms that a na\"ive average of a large set of LoRAs is ineffective. Averaging the low-rank matrices $A$ and $B$ of hundreds of adapters is not equivalent to averaging their update $\Delta W = BA$: the individual contributions become negligible, and inference is close to Zero-shot. Note that the merging step of NEMO (Equation~\ref{eq:merging}) is only marginally affected, since it averages only two adapters at a time, matched by domain similarity.
In contrast, Uniform~\cite{tf_model_merging} shows consistent improvement over Zero-shot, as the contribution of each adapter is preserved through concatenation rather than averaging. 
As expected, the Uniform oracle outperforms the full-library version, achieving $46.4$ mIoU for CAT-Seg and $45.9$ for SED, confirming that domain selection matters even in the pre-adaptation settings.
\begin{figure*}[t]
    \centering
    \setlength{\tabcolsep}{0.5pt}
    \renewcommand{\arraystretch}{0.5}
    \begin{tabular}{@{}c@{\hspace{2pt}}c@{}}
        & \begin{tabular}{ccccccc}
            \makebox[0.134\textwidth]{\footnotesize RGB} & \makebox[0.134\textwidth]{\footnotesize Zero-shot} & \makebox[0.134\textwidth]{\footnotesize Uniform oracle~\cite{tf_model_merging}} & \makebox[0.134\textwidth]{\footnotesize Uniform full~\cite{tf_model_merging}} & \makebox[0.134\textwidth]{\footnotesize SemLA~\cite{semla}} & \makebox[0.134\textwidth]{\footnotesize \textbf{NEMO (ours)}} & \makebox[0.134\textwidth]{\footnotesize Ground truth} \\
        \end{tabular} \\[2pt]
        \rotatebox[origin=c]{90}{\footnotesize CAT-Seg~\cite{catseg}} & \begin{tabular}{ccccccc}
        \includegraphics[width=0.134\textwidth]{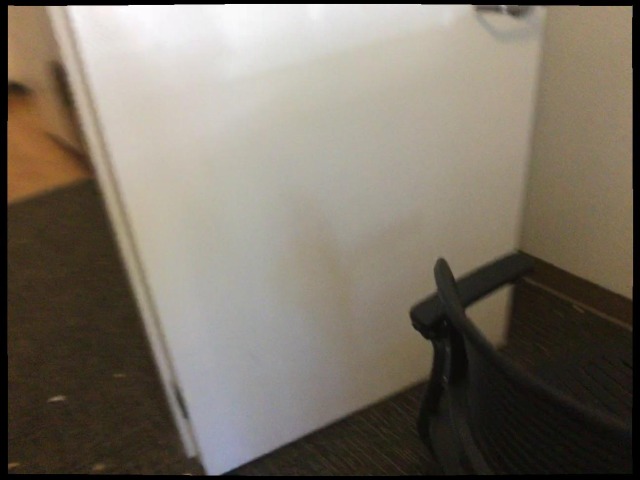} &
        \includegraphics[width=0.134\textwidth]{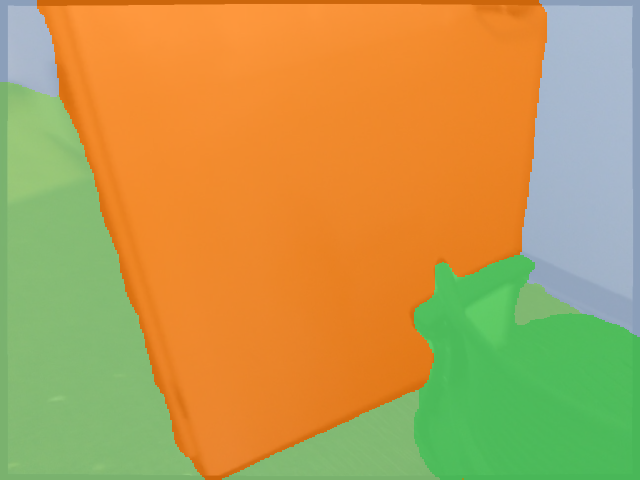} &
        \includegraphics[width=0.134\textwidth]{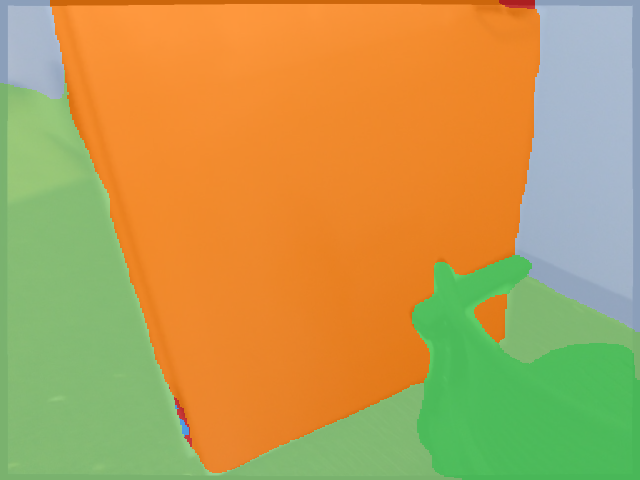} &
        \includegraphics[width=0.134\textwidth]{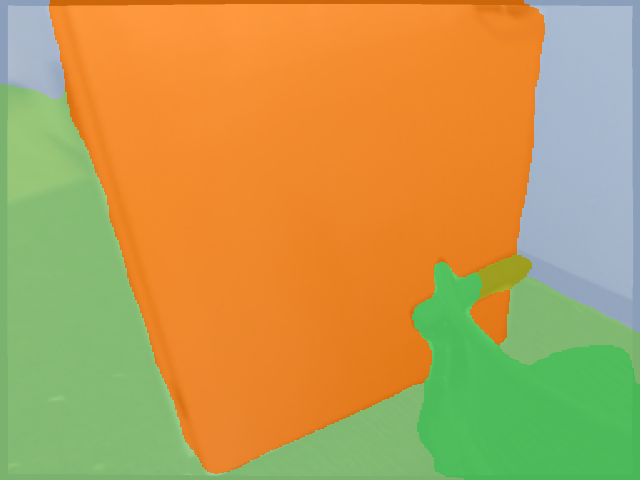} &
        \includegraphics[width=0.134\textwidth]{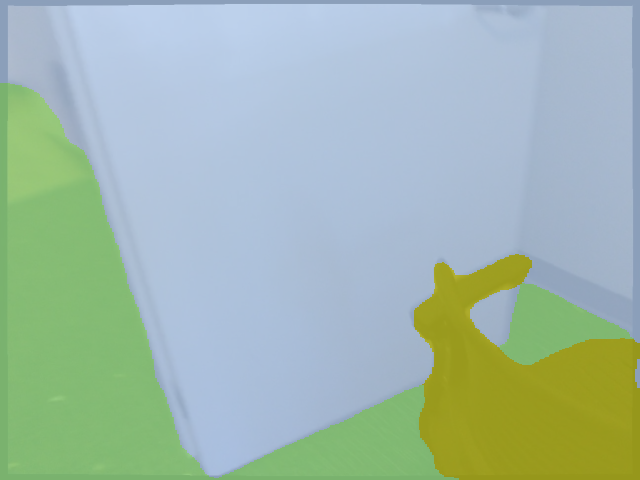} &
        \includegraphics[width=0.134\textwidth]{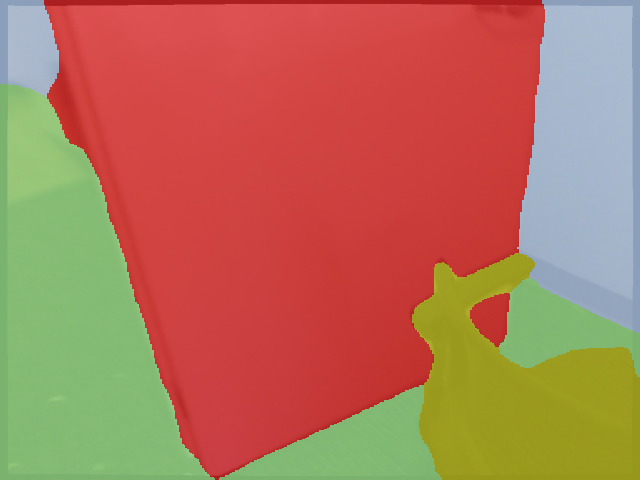} &
        \includegraphics[width=0.134\textwidth]{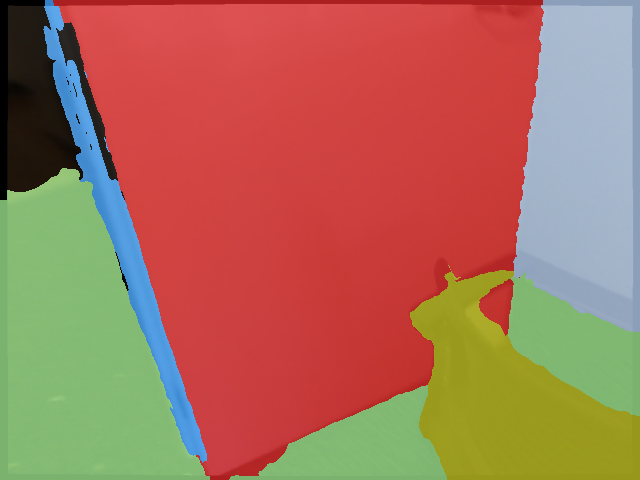} \\
        \includegraphics[width=0.134\textwidth]{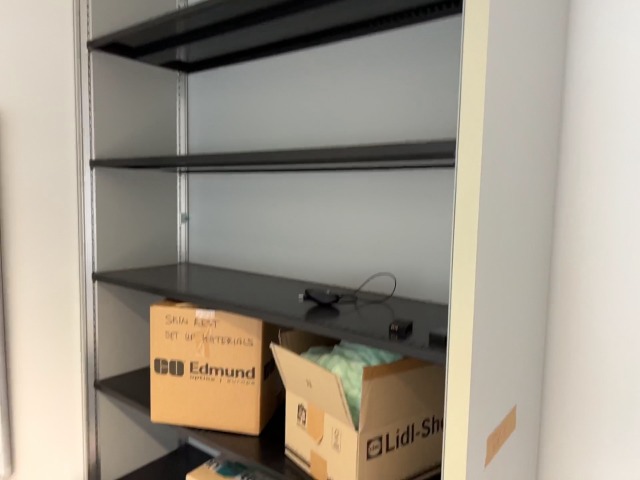} &
        \includegraphics[width=0.134\textwidth]{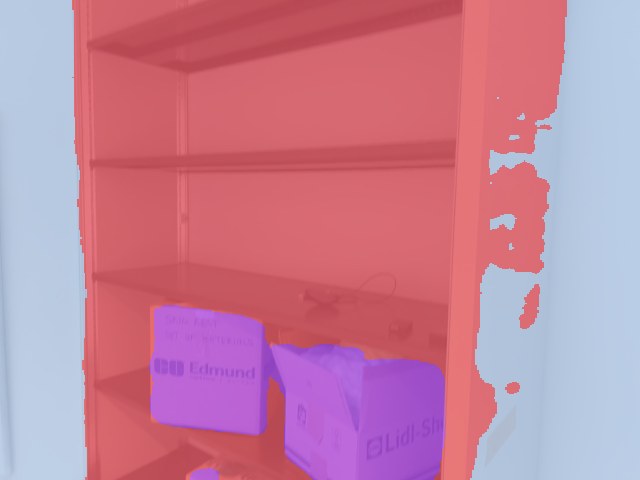} &
        \includegraphics[width=0.134\textwidth]{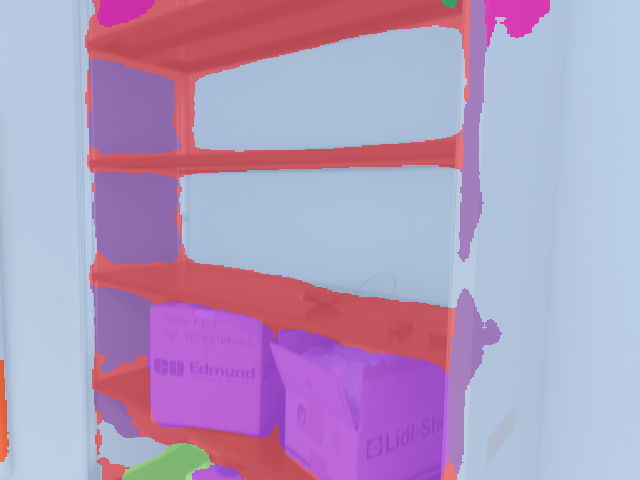} &
        \includegraphics[width=0.134\textwidth]{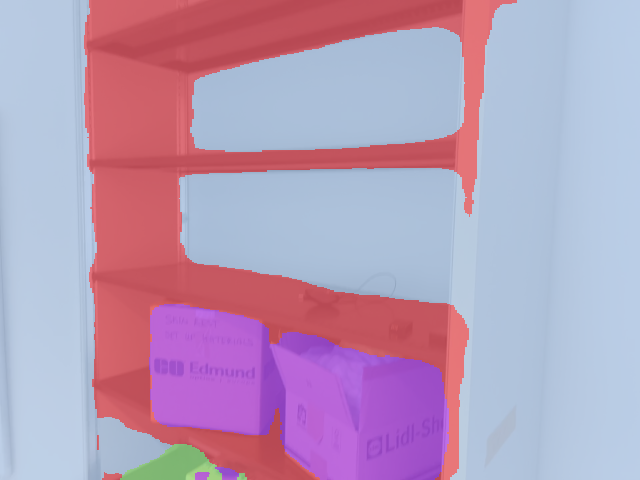} &
        \includegraphics[width=0.134\textwidth]{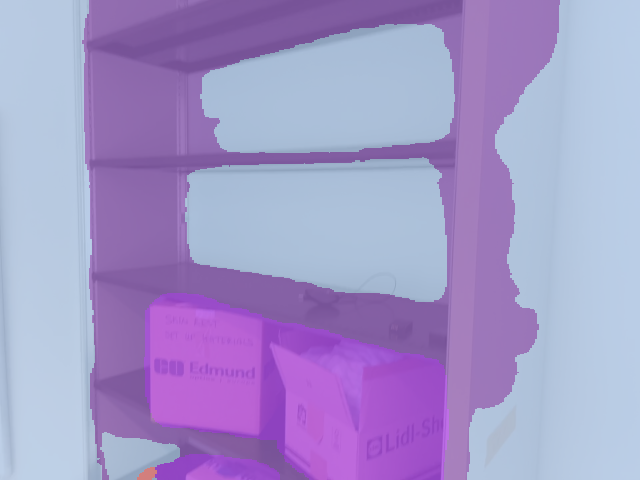} &
        \includegraphics[width=0.134\textwidth]{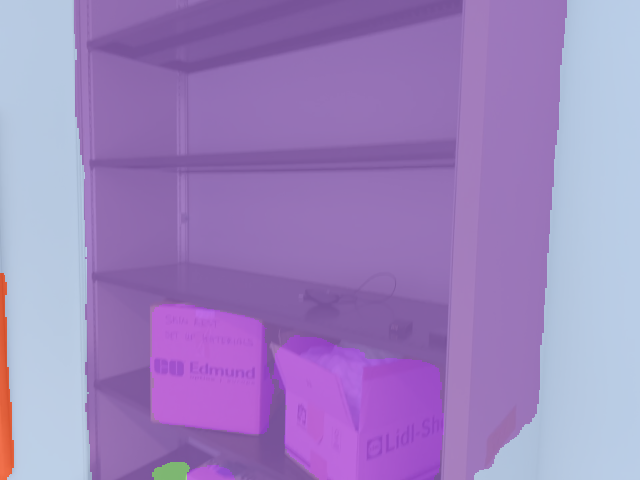} &
        \includegraphics[width=0.134\textwidth]{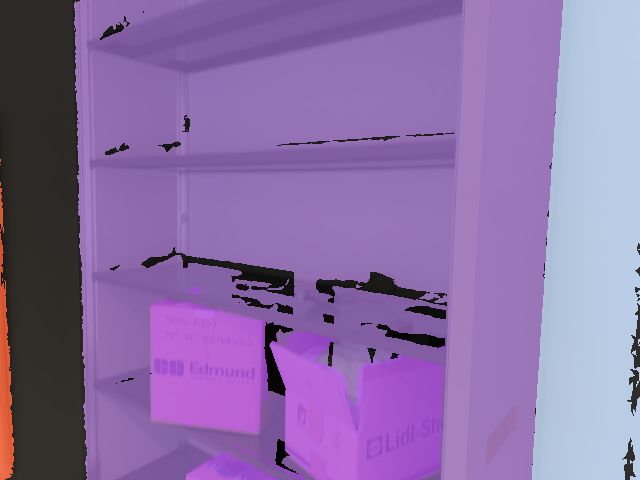} \\
        \end{tabular}\\
        \rotatebox[origin=c]{90}{\footnotesize SED~\cite{sed}} & \begin{tabular}{ccccccc}\includegraphics[width=0.134\textwidth]{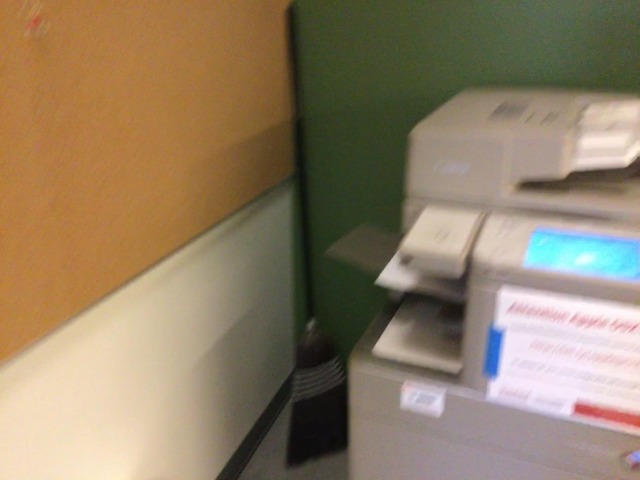} &
        \includegraphics[width=0.134\textwidth]{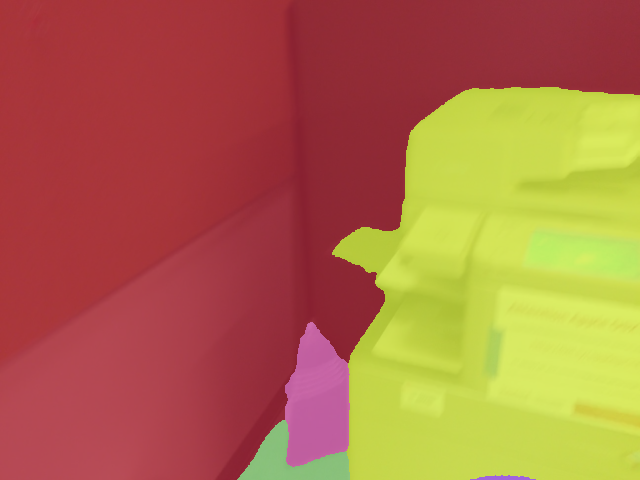} &
        \includegraphics[width=0.134\textwidth]{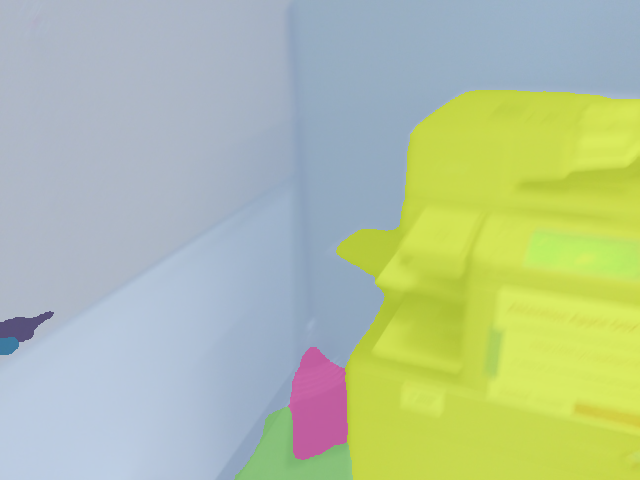} &
        \includegraphics[width=0.134\textwidth]{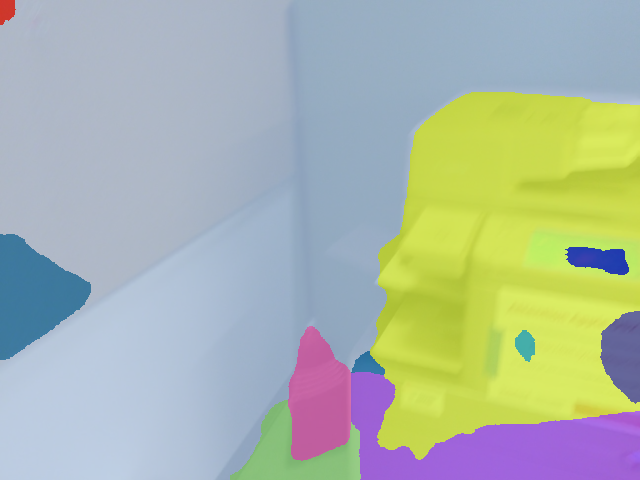} &
        \includegraphics[width=0.134\textwidth]{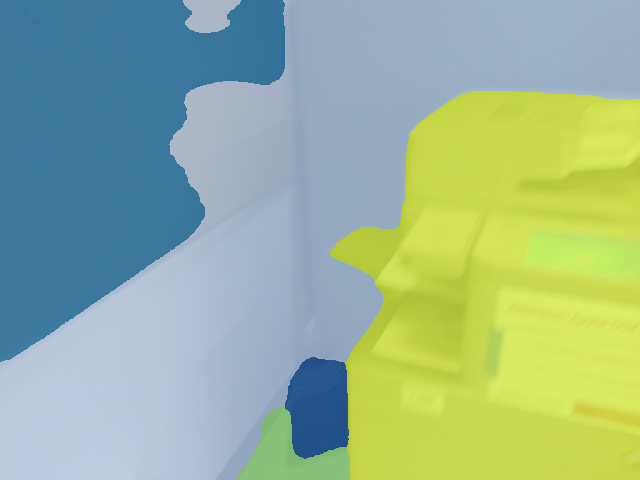} &
        \includegraphics[width=0.134\textwidth]{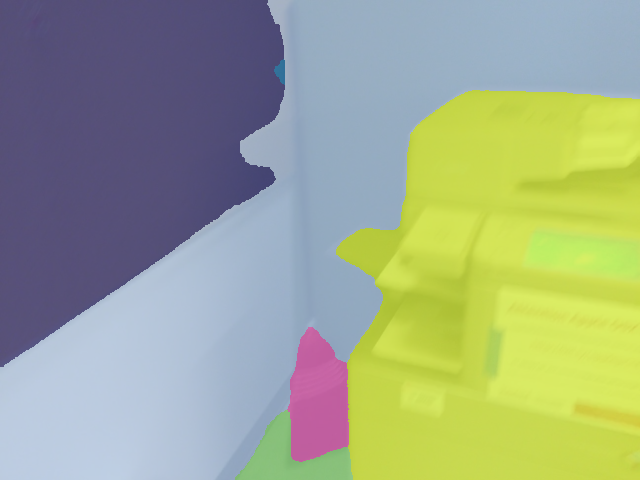} &
        \includegraphics[width=0.134\textwidth]{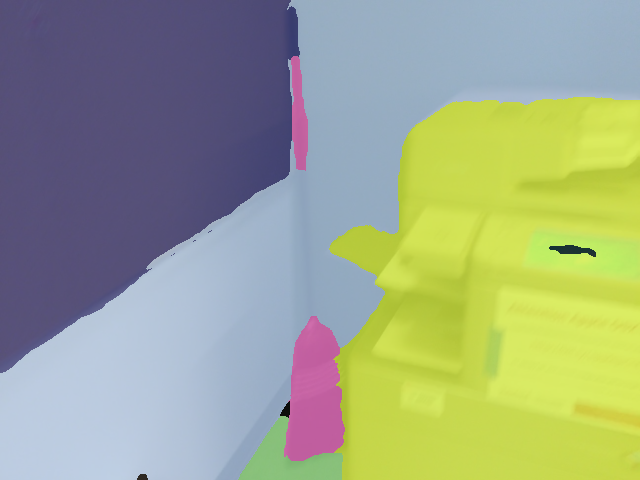} \\
        \includegraphics[width=0.134\textwidth]{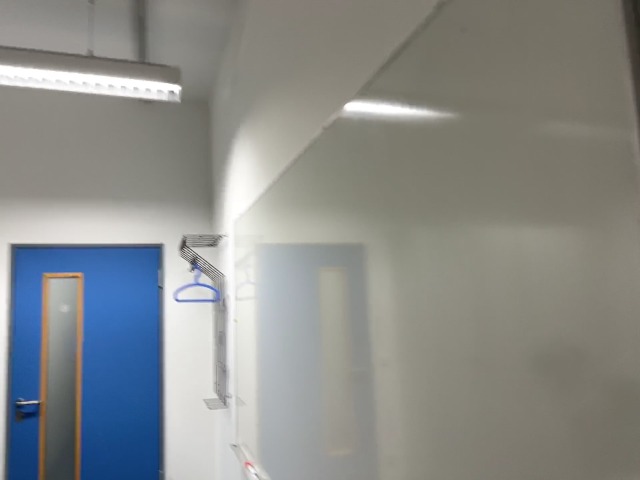} &
        \includegraphics[width=0.134\textwidth]{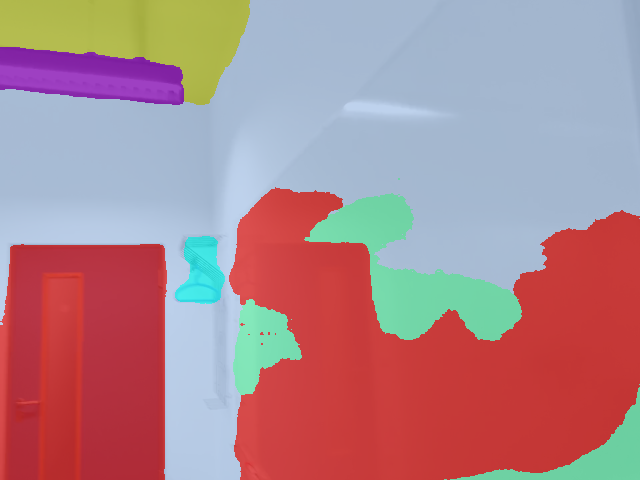} &
        \includegraphics[width=0.134\textwidth]{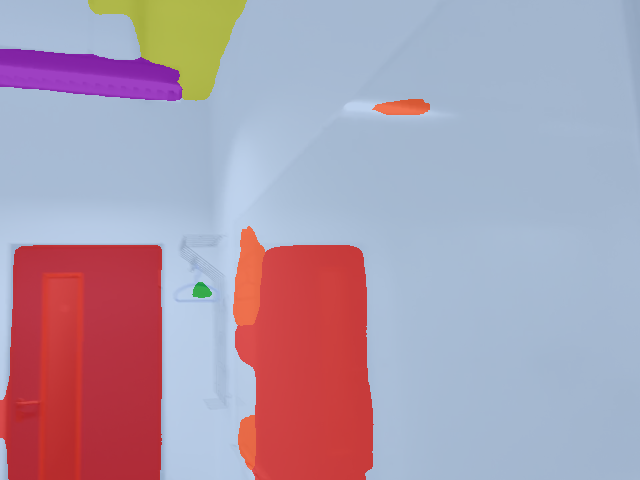} &
        \includegraphics[width=0.134\textwidth]{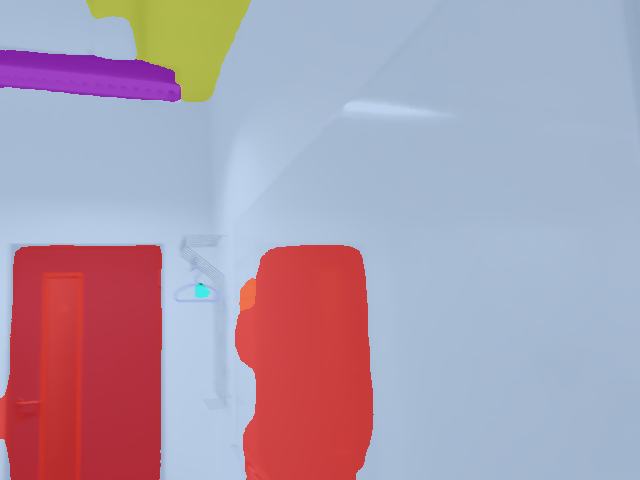} &
        \includegraphics[width=0.134\textwidth]{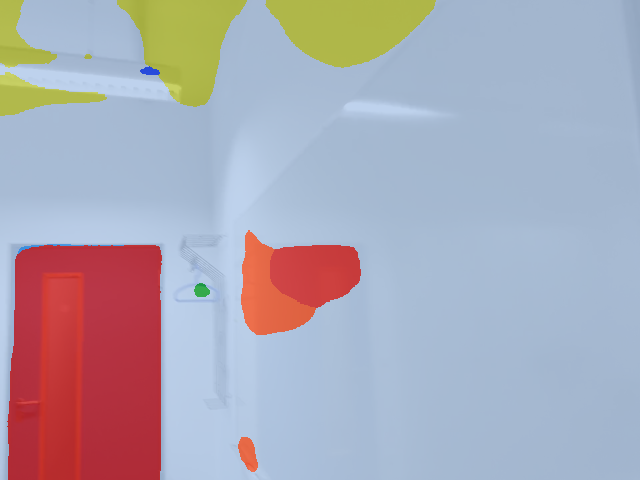} &
        \includegraphics[width=0.134\textwidth]{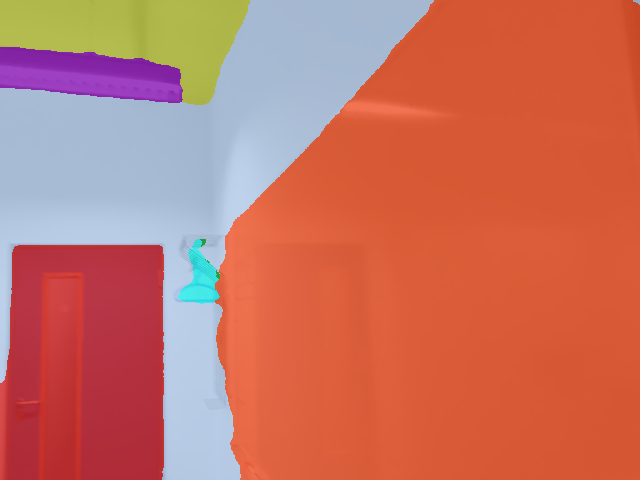} &
        \includegraphics[width=0.134\textwidth]{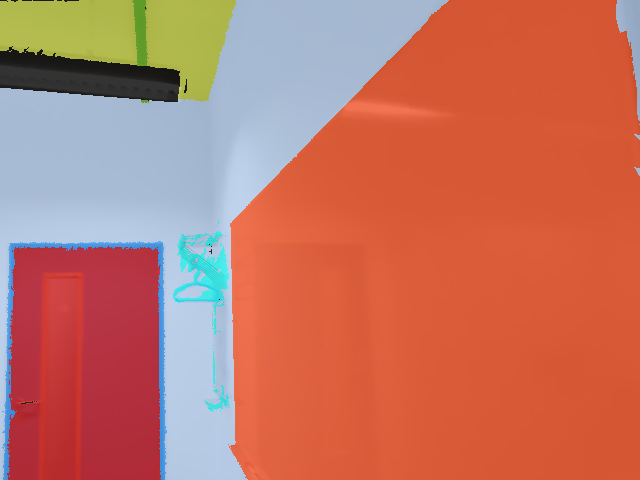} \\
        \end{tabular}
    \end{tabular}
    \\[3pt]
    {\scriptsize
    \textcolor[RGB]{152,223,138}{\ding{108}}~\texttt{floor}\hspace{4pt}
    \textcolor[RGB]{174,199,232}{\ding{108}}~\texttt{wall}\hspace{4pt}
    \textcolor[RGB]{214,39,40}{\ding{108}}~\texttt{door}\hspace{4pt}
    \textcolor[RGB]{210,235,62}{\ding{108}}~\texttt{copier}\hspace{4pt}
    \textcolor[RGB]{255,127,14}{\ding{108}}~\texttt{refrigerator}\hspace{4pt}
    \textcolor[RGB]{148,103,189}{\ding{108}}~\texttt{bookshelf}\hspace{4pt}
    \textcolor[RGB]{237,80,38}{\ding{108}}~\texttt{whiteboard}\hspace{4pt}
    \textcolor[RGB]{229,91,104}{\ding{108}}~\texttt{shelf}\hspace{4pt}
    \textcolor[RGB]{177,82,239}{\ding{108}}~\texttt{box}\hspace{4pt}
    \textcolor[RGB]{186,197,62}{\ding{108}}~\texttt{ceiling}\hspace{4pt}
    \textcolor[RGB]{63,69,134}{\ding{108}}~\texttt{bulletin board}\hspace{4pt}\\
    \textcolor[RGB]{91,229,110}{\ding{108}}~\texttt{office chair}\hspace{4pt}
    \textcolor[RGB]{188,189,34}{\ding{108}}~\texttt{chair}\hspace{4pt}
    \textcolor[RGB]{166,36,57}{\ding{108}}~\texttt{closet wall}\hspace{4pt}
    \textcolor[RGB]{31,119,180}{\ding{108}}~\texttt{cabinet}\hspace{4pt}
    \textcolor[RGB]{236,114,195}{\ding{108}}~\texttt{broom}\hspace{4pt}
    \textcolor[RGB]{134,16,179}{\ding{108}}~\texttt{ceiling lamp}\hspace{4pt}
    \textcolor[RGB]{106,231,176}{\ding{108}}~\texttt{shower wall}\hspace{4pt}
    \textcolor[RGB]{160,89,237}{\ding{108}}~\texttt{file cabinet}\hspace{4pt}
    \textcolor[RGB]{38,96,167}{\ding{108}}~\texttt{trash can}
    }
    \caption{\textbf{Qualitative results.} Predictions of CAT-Seg and SED on ScanNet (first, third rows) and ScanNet++ (second, fourth rows) data.}
    \label{fig:qualitative_main}
    \vspace{-0.4cm}
\end{figure*}
Notably, SemLA~\cite{semla} exceeds the uniform oracle in performance for two main reasons. First, merging too many adapters (even if trained on the same scene type) may also include experts irrelevant to the current scene. Two environments of the same type can be visually different, so a few targeted experts are more effective than merging many. Second, per-frame adaptation enables the model to tackle scene changes that require a different pool of experts rather than relying on a fixed merged adapter for the entire sequence.
NEMO consistently outperforms SemLA~\cite{semla} by $+1.8$ and $+2.3$ mIoU on average for CAT-Seg and SED, respectively, with positive gains in every environment type, dataset, and architecture (from $+0.2$ to $+3.4$ mIoU). 
This shows that our fine-grained adapter retrieval and continual merging strategy improves the robustness and reliability of domain adaptation in online perception scenarios.
This is visible in Figure~\ref{fig:qualitative_main} on a representative frame: pre-adaptation methods barely improve over Zero-shot, SemLA corrects part of the confusions, and NEMO is the closest to the ground truth.

\begin{table}[t]
    \centering
    \resizebox{\columnwidth}{!}{%
    \begin{tabular}{l|cc|cc|c}
    \toprule[1.05pt]
        & \multicolumn{2}{c|}{ScanNet~\cite{scannet}} & \multicolumn{2}{c|}{ScanNet++~\cite{scannetpp}} & \\
        \textbf{Method} & \textbf{CAT-Seg} & \textbf{SED} & \textbf{CAT-Seg} & \textbf{SED} & \textbf{Mean} \\
    \midrule[0.5pt]
        SemLA~\cite{semla} & 51.7 {\scriptsize \decrement{-1.4}} & 49.4 {\scriptsize \decrement{-2.1}} & 46.4 {\scriptsize \decrement{-1.9}} & 46.5 {\scriptsize \decrement{-2.6}} & 48.5 {\scriptsize \decrement{-2.0}} \\
    \midrule[0.5pt]
        NEMO (ours) & & & & & \\
        \hspace{1em}No accumulation  & 52.1 {\scriptsize \decrement{-1.0}} & 50.3 {\scriptsize \decrement{-1.2}} & 47.0 {\scriptsize \decrement{-1.3}} & 47.2 {\scriptsize \decrement{-1.9}} & 49.1 {\scriptsize \decrement{-1.4}} \\
        \hspace{1em}Random match & 52.5 {\scriptsize \decrement{-0.6}} & 51.2 {\scriptsize \decrement{-0.3}} & 47.7 {\scriptsize \decrement{-0.6}} & 48.6 {\scriptsize \decrement{-0.5}} & 50.0 {\scriptsize \decrement{-0.5}} \\
        \hspace{1em}Single descriptor & 52.7 {\scriptsize \decrement{-0.4}} & 50.9 {\scriptsize \decrement{-0.6}} & 48.0 {\scriptsize \decrement{-0.3}} & 48.7 {\scriptsize \decrement{-0.4}} & 50.1 {\scriptsize \decrement{-0.4}} \\
        \rowcolor{cvprblue!15}
        \hspace{1em}Full & \best{53.1} & \best{51.5} & \best{48.3} & \best{49.1} & \best{50.5} \\
    \bottomrule[1.05pt]
    \end{tabular}
    }
     \caption{\textbf{Ablation.} Contribution of the three NEMO components: adapter accumulation, Hungarian matching, and multi-descriptor indexing. Results on the validation splits with $K=C=5$.}
    \label{tab:nemo_components_ablation}
    \vspace{-0.4cm}
\end{table}

We then ablate the three main components of NEMO: (i) the adapter accumulation, by replacing the slots with the newly retrieved experts every frame;
(ii) the matching strategy, by using a random pairing between slots and retrieved adapters rather than the Hungarian assignment; and (iii) the multi-descriptor
retrieval, by using a single descriptor per domain ($C=1$). As shown in Table~\ref{tab:nemo_components_ablation}, all three components
contribute to NEMO's performance. Adapter accumulation is the primary driver of
NEMO's advantage, as continual merging leads to stronger LoRAs and limits the
impact of spurious retrievals on individual frames ($-1.4$ mIoU on average when
removed). The other two components provide complementary gains: random matching
compromises the alignment of the merged adapters, while
a single descriptor degrades the retrieval process ($-0.5$ and $-0.4$ mIoU, respectively).
Still, all three variants outperform SemLA by $+0.6$, $+1.5$, and $+1.6$
mIoU on average, respectively.

\subsection{Sensitivity Analysis}
\begin{table}[t]
    \centering
    \resizebox{\columnwidth}{!}{%
    \begin{tabular}{cl|cccc|cccc}
    \toprule[1.05pt]
        & & \multicolumn{4}{c|}{ScanNet~\cite{scannet}} & \multicolumn{4}{c}{ScanNet++~\cite{scannetpp}} \\
        & \textbf{Method} & \textbf{3} & \textbf{5} & \textbf{7} & \textbf{10} & \textbf{3} & \textbf{5} & \textbf{7} & \textbf{10} \\
    \midrule[0.5pt]
         & SemLA~\cite{semla} & 50.1 & 51.7 & 52.3 & 52.7 & 44.6 & 46.4 & 47.3 & 47.9 \\
        \rowcolor{cvprblue!15}
        \cellcolor{white} & NEMO (ours) & \best{52.6} & \best{53.1} & \best{53.3} & \best{53.3} & \best{47.9} & \best{48.3} & \best{48.6} & \best{48.7} \\
        \rowcolor{cvprblue!15}
        \cellcolor{white}\multirow{-3}{*}{\rotatebox[origin=c]{90}{CAT-Seg}} & $\Delta$ & \increment{+2.5} & \increment{+1.4} & \increment{+1.0} & \increment{+0.6} & \increment{+3.3} & \increment{+1.9} & \increment{+1.3} & \increment{+0.8} \\
    \midrule[1.05pt]
         & SemLA~\cite{semla} & 47.6 & 49.4 & 50.1 & 50.6 & 44.5 & 46.5 & 47.4 & 48.0 \\
        \rowcolor{cvprblue!15}
        \cellcolor{white} & NEMO (ours) & \best{50.8} & \best{51.5} & \best{51.8} & \best{51.9} & \best{48.2} & \best{49.1} & \best{49.4} & \best{49.5} \\
        \rowcolor{cvprblue!15}
        \cellcolor{white}\multirow{-3}{*}{\rotatebox[origin=c]{90}{SED}} & $\Delta$ & \increment{+3.2} & \increment{+2.1} & \increment{+1.7} & \increment{+1.3} & \increment{+3.7} & \increment{+2.6} & \increment{+2.0} & \increment{+1.5} \\
    \bottomrule[1.05pt]
    \end{tabular}
    }
    \caption{\textbf{Sensitivity on retrieved adapters.} Comparison between SemLA and NEMO varying top-$K$ in the validation splits.}
    \label{tab:validation_topk}
    \vspace{-0.4cm}
\end{table}

\begin{figure}[!t]
    \centering
    \includegraphics[width=0.34\linewidth]{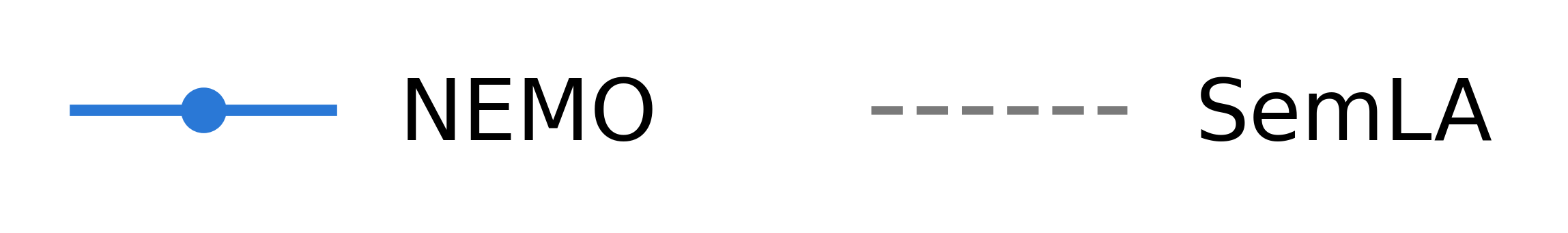}\\[2pt]
    \begin{subfigure}[b]{0.49\linewidth}
        \centering
        \includegraphics[width=\linewidth]{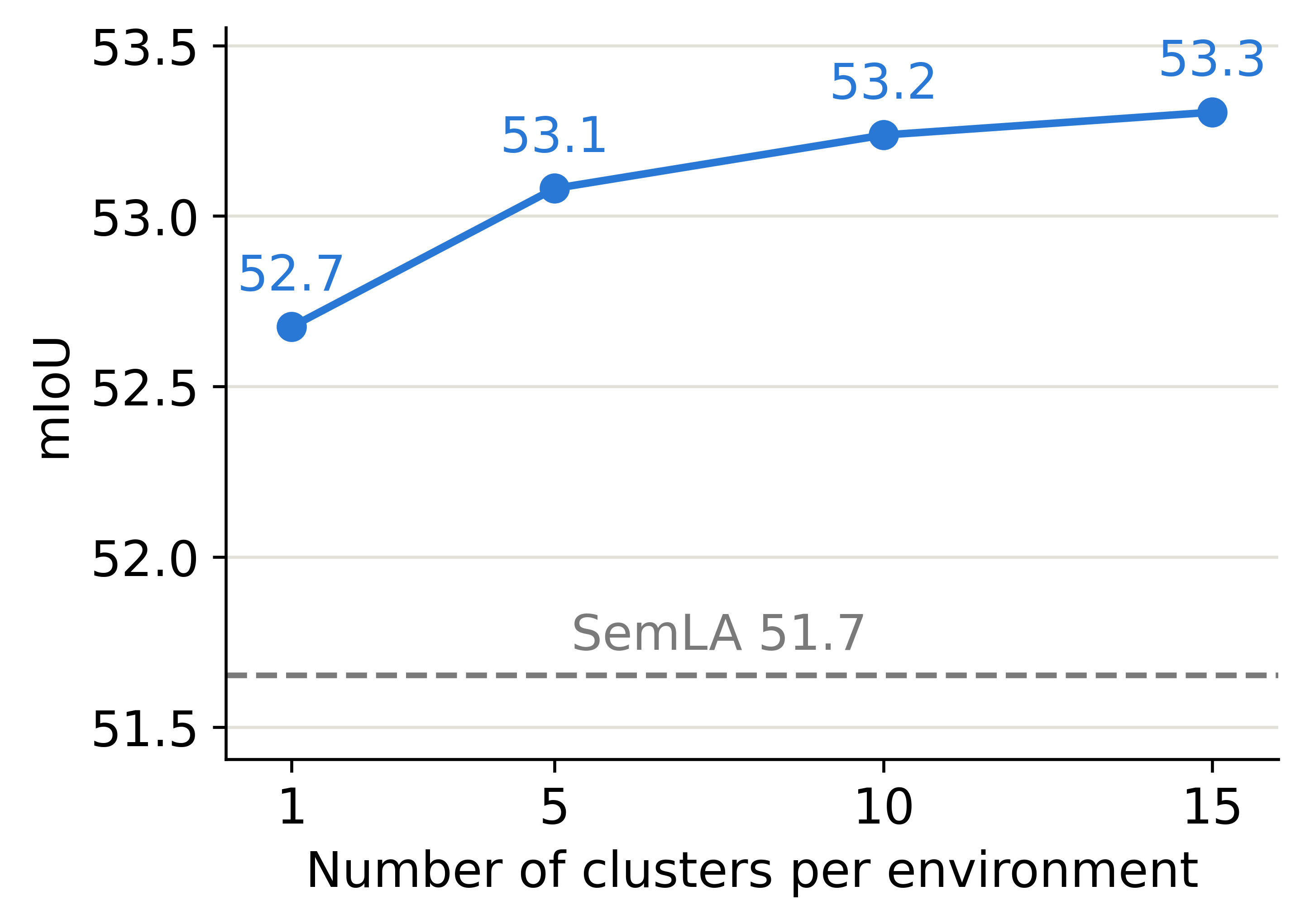}
        \caption{CAT-Seg -- ScanNet}
        \label{fig:clusters_catseg_scannet}
    \end{subfigure}
    \hfill
    \begin{subfigure}[b]{0.49\linewidth}
        \centering
        \includegraphics[width=\linewidth]{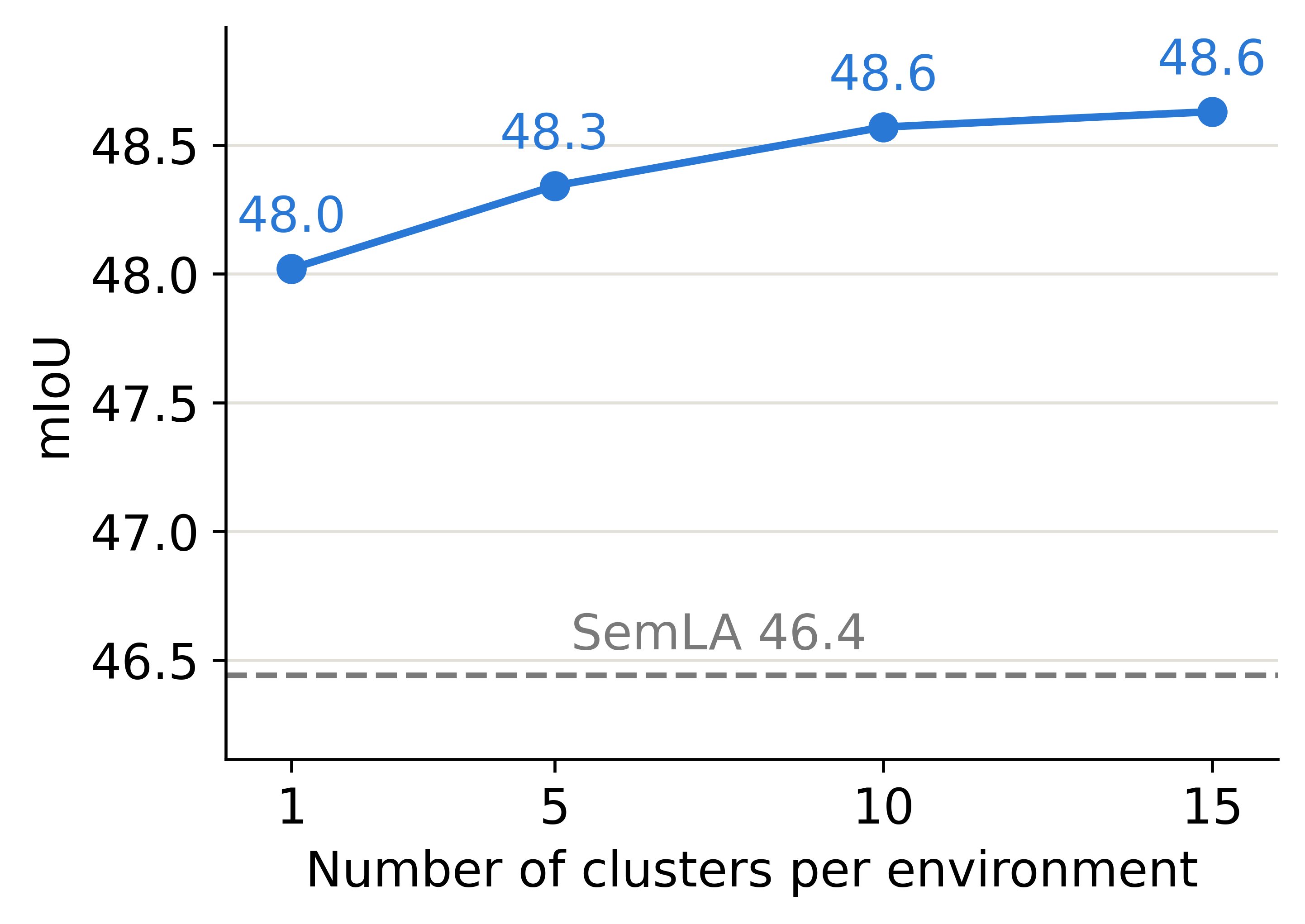}
        \caption{CAT-Seg -- ScanNet++}
        \label{fig:clusters_catseg_scannetpp}
    \end{subfigure}
    \\[4pt]
    \begin{subfigure}[b]{0.49\linewidth}
        \centering
        \includegraphics[width=\linewidth]{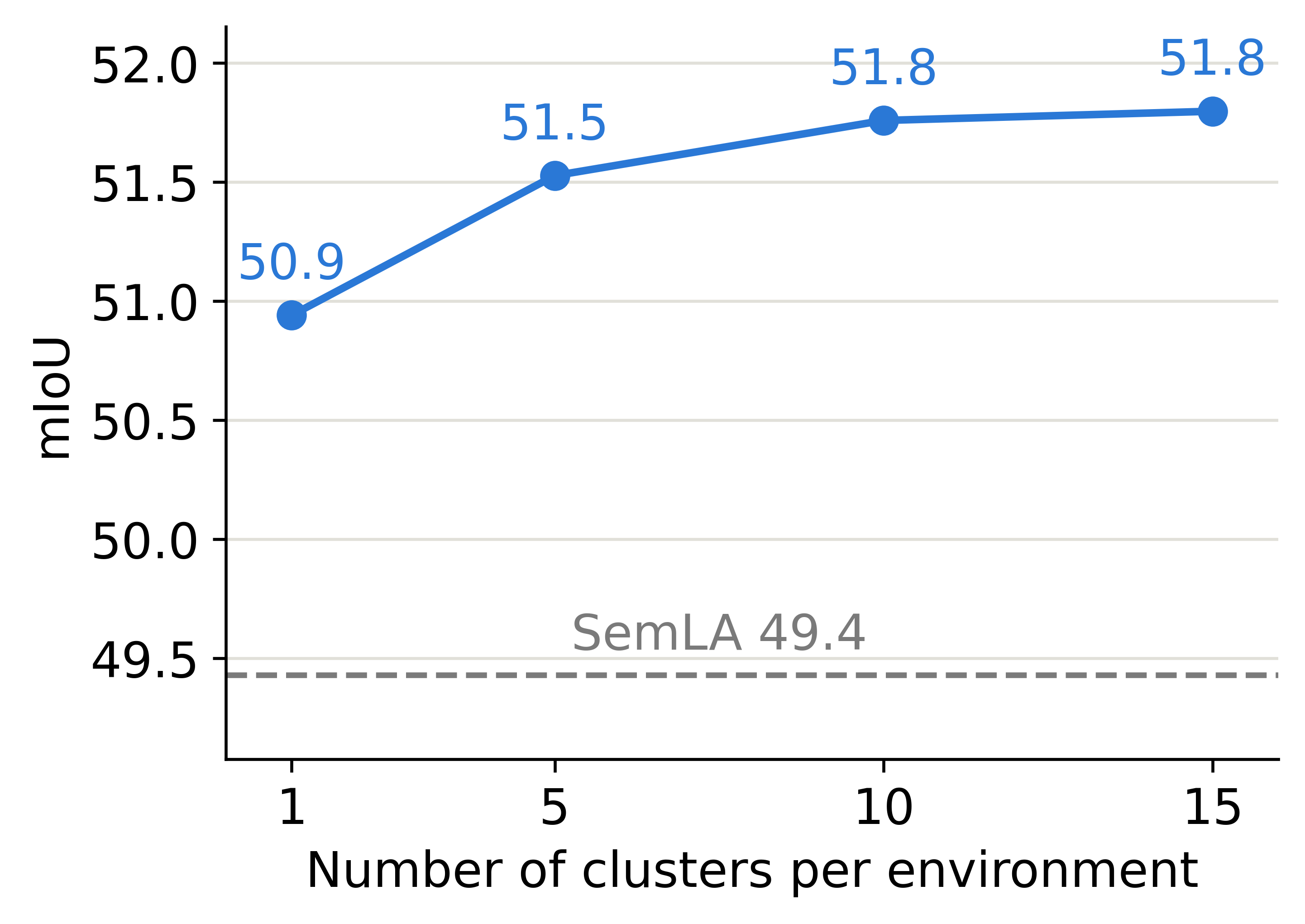}
        \caption{SED -- ScanNet}
        \label{fig:clusters_sed_scannet}
    \end{subfigure}
    \hfill
    \begin{subfigure}[b]{0.49\linewidth}
        \centering
        \includegraphics[width=\linewidth]{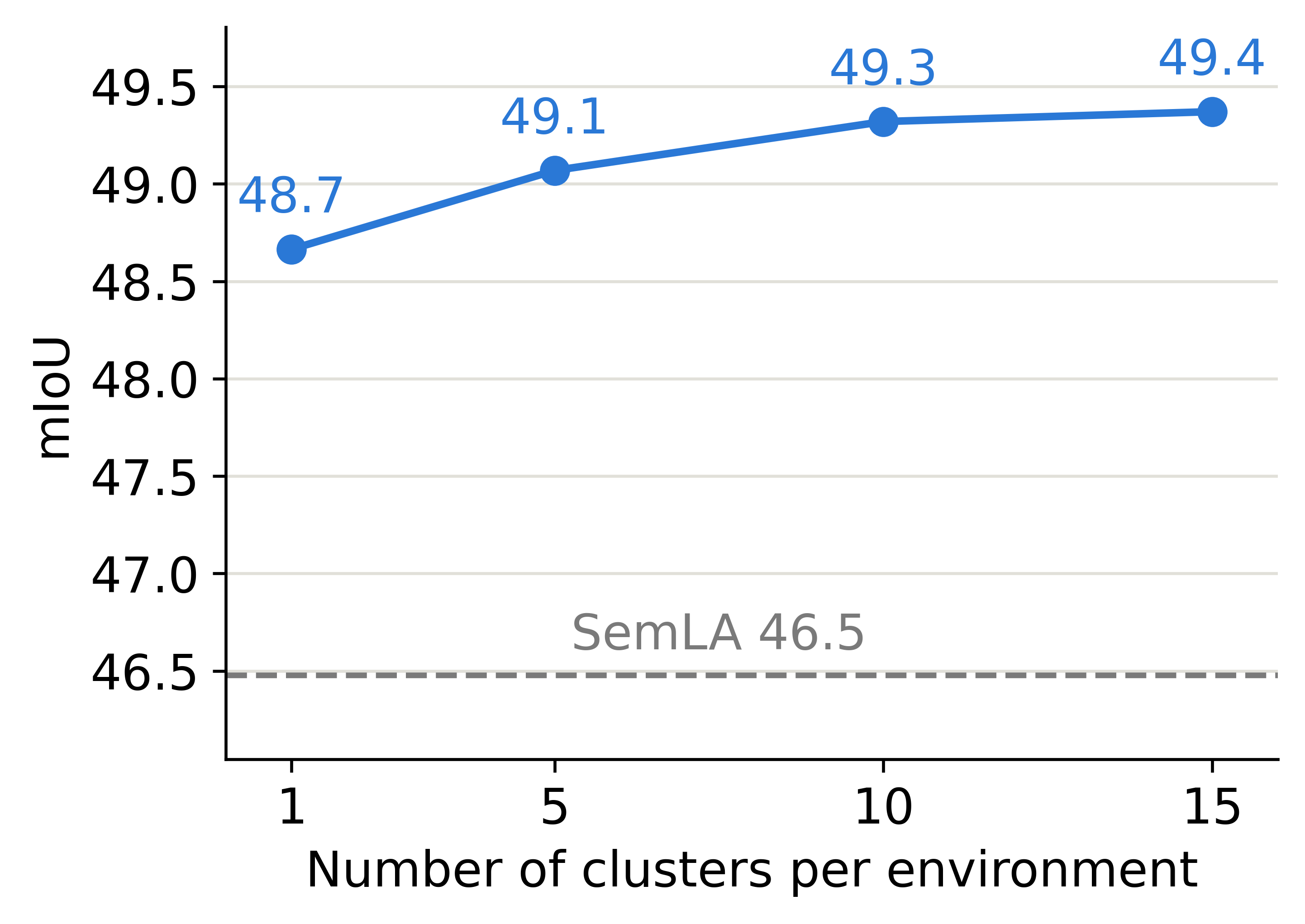}
        \caption{SED -- ScanNet++}
        \label{fig:clusters_sed_scannetpp}
    \end{subfigure}
    \caption{\textbf{Sensitivity on descriptors amount.} Effect of increasing the number of descriptors $C$ for each domain in the library. Results computed in the validation splits with $K=5$.}
    \label{fig:descriptors_ablation}
    \vspace{-0.5cm}
\end{figure}

\begin{figure*}[]
    \centering
    \includegraphics[width=1\linewidth]{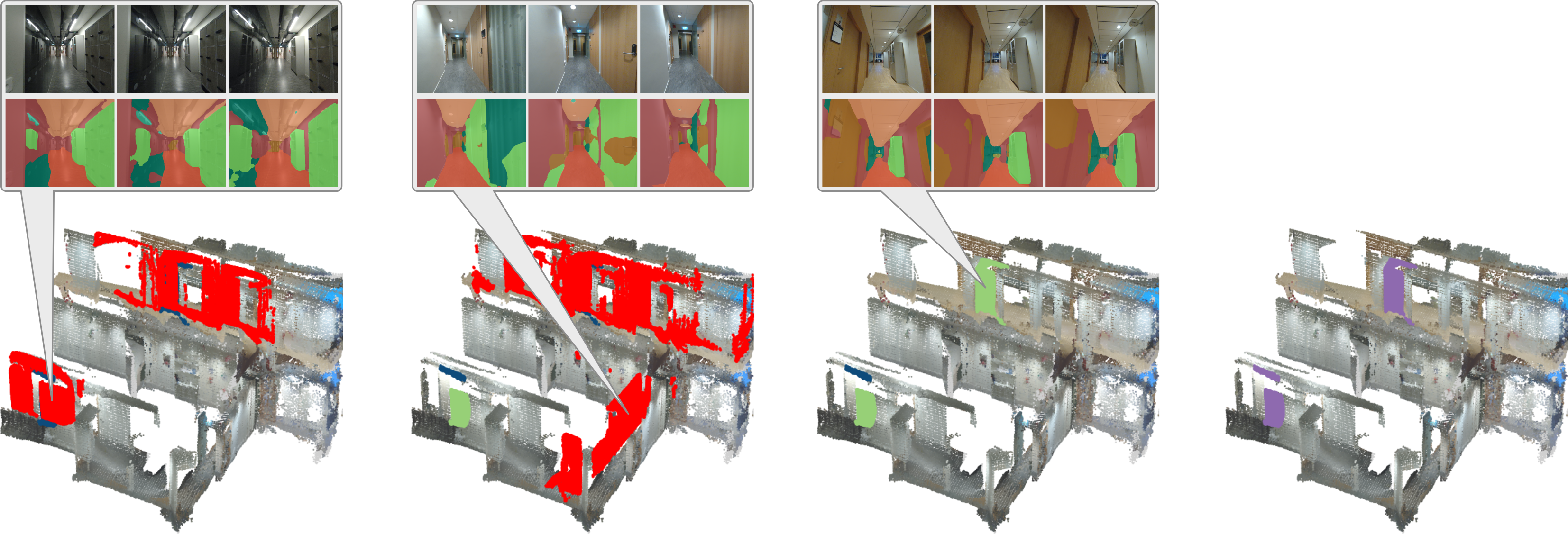}%
    \llap{%
        \raisebox{4.77cm}{
            \small
            \begin{tabular}{l}
                \textcolor[RGB]{142, 106, 175}{\ding{108}}~\texttt{GT cabinet} \\[2pt]
                \textcolor[RGB]{151, 208, 119}{\ding{108}}~\texttt{Matched (TP)}    \\[2pt]
                \textcolor[RGB]{255,0,0}{\ding{108}}~\texttt{Hallucination (FP)} \\
            \end{tabular}\hspace{0cm}
        }%
    }%
    \\[4pt]
    \makebox[0.25\textwidth][c]{\footnotesize Zero-shot~\cite{sed}}%
    \makebox[0.25\textwidth][c]{\footnotesize SemLA~\cite{semla}}%
    \makebox[0.25\textwidth][c]{\footnotesize \textbf{NEMO (ours)}}%
    \makebox[0.25\textwidth][c]{\footnotesize Ground truth}%
    \vspace{-0.2cm}
    \caption{\textbf{Qualitative results on scene graph.} Effect of different perception modalities on scene graph generation. SED Zero-shot and with SemLA produce many \textcolor[RGB]{255,0,0}{\textbf{false positives}} in the scene graph caused by repeated wrong cabinet detections (highlighted in green in the segmentations). Instead, NEMO enables  \textcolor[RGB]{151, 208, 119}{\textbf{true positive}} identifications matching the \textcolor[RGB]{142, 106, 175}{\textbf{ground truth}}. }
    \label{fig:scenegraph_visualization}
    \vspace{-0.4cm}
\end{figure*}

We then evaluate NEMO by varying two hyperparameters: 
the number of adapters retrieved per frame ($K$) and the number of descriptors per domain ($C$).
Table~\ref{tab:validation_topk} shows results for $K$ varying from $3$ to $10$. NEMO consistently outperforms SemLA in every configuration. Notably, with only $K=3$ experts, NEMO matches SemLA with $K=10$, showing that continual merging effectively aggregates knowledge across frames rather than across many adapters loaded at once. 
This result also has practical implications. By achieving superior performance with fewer adapters, NEMO is also more efficient at deployment time: this reduces both retrieval and merging costs, and directly bounds the model's complexity since the number of additional parameters grows with $K$. In our experiments, the overhead of loading and switching adapters dominates GPU time beyond $K=10$.
%
Figure~\ref{fig:descriptors_ablation} shows the impact of the number of descriptors $C$. A single descriptor yields the lowest results, yet still above SemLA. Overall, accuracy increases with $C$, with the largest gain between $C=1$ and $C=5$ and marginal improvements beyond. We therefore use $C=5$. 


\subsection{Validation on Scene Graph Generation}

To evaluate the effectiveness of NEMO in real-world applications, we deploy it as a semantic perception front-end for scene graph generation~\cite{ali2026probabilistic}. We collect a video sequence with our robotic RGB-D sensor (Odin~\cite{odin}), covering two floors of our university building. 
Following the protocol in~\cite{ali2026probabilistic}, we produce the ground-truth scene graph using segmentations from Mask2Former~\cite{mask2former} and SAM V2~\cite{samv2}, fine-tuned with manual annotations from our test environment. We then replace the ground-truth labels with semantic predictions generated by SED Zero-shot and adapted using SemLA~\cite{semla} and NEMO, keeping all the scene graph modules unchanged. 
We evaluate the generated scene graphs from two complementary perspectives: object accuracy (measured on \texttt{sofa}, \texttt{cabinet}, \texttt{whiteboard}, and \texttt{radiator}) and language-grounded object retrieval considering 15 queries. Results are averaged over three independent scene graph generation runs.

As shown in Table~\ref{tab:merged_results}, NEMO consistently outperforms the other semantic front-ends in both metrics. In object accuracy, NEMO achieves an F1-score of 49\%, improving over SemLA and Zero-shot by 21 and 29 points, respectively. For object retrieval, NEMO also outperforms the baselines with a Recall@1 of 69\%. These results demonstrate that NEMO provides more reliable semantic inputs for scene graph generation. Figure~\ref{fig:scenegraph_visualization} shows that both Zero-shot and SemLA consistently misclassify doors and walls in corridors as \texttt{cabinet}, producing repeated hallucinations in the scene graph. We attribute these errors to the narrow field of view, together with challenging lighting conditions. In contrast, the robust adaptation provided by NEMO  prevents these errors and correctly identifies the cabinets in the environment as in the ground truth scene graph.

\begin{table}[!t]
\centering
\resizebox{\linewidth}{!}{%
\begin{tabular}{lcccccc}
\toprule
& \multicolumn{3}{c}{Object accuracy} & \multicolumn{3}{c}{Object retrieval} \\
\cmidrule(lr){2-4} \cmidrule(lr){5-7}
\textbf{Method} & \textbf{Prec.} & \textbf{Rec.} & \textbf{F1} & \textbf{R@1} & \textbf{R@2} & \textbf{R@3} \\
\midrule
Zero-shot & 18 & 22 & 20 & 60 & 60 & 60 \\
SemLA~\cite{semla} & 25 & 33 & 28 & 62 & 67 & 67 \\
\rowcolor{cvprblue!15}
NEMO (ours) & \textbf{55} & \textbf{44} & \textbf{49} & \textbf{69} & \textbf{73} & \textbf{73} \\
\bottomrule
\end{tabular}%
}
\caption{\textbf{Results on scene graph.} Evaluation of NEMO and relevant baselines as front-end for scene graph generation. 
}
\label{tab:merged_results}
\vspace{-0.4cm}
\end{table}

\subsection{Limitations and Future Work}

Although NEMO demonstrates consistent improvement over baselines, we identify some limitations that we plan to address in future work. First, NEMO does not explicitly align the label spaces of the source and target domains, so we plan to extend NEMO to retrieve adapters to better cover the observable object categories at test time. This can be achieved by replacing CLIP queries with more sophisticated solutions. Second, the camera model deployed in the robot can differ from the one used to collect training data. Despite the scene graph validation and the experiment using a fisheye camera in the supplementary material that prove the robustness of NEMO, we plan to close the remaining gap by training specific adapters to fill the sensor mismatch. Finally, extending the library currently requires ground truth, a limitation that we want to solve by exploring self-supervision for adapters training.

\section{Conclusions}
We presented NEMO, a framework for continual test-time 
adaptation in OVSS. The consistent gains over baselines using large-scale datasets and in scene graph generation from robotic hardware demonstrate the robustness of NEMO for real-world perception in autonomous robots.
\clearpage

\section*{Acknowledgments}
This work was partially supported by the Wallenberg AI, Autonomous Systems and Software Program (WASP) funded by the Knut and Alice Wallenberg Foundation. The computations and data handling were enabled by the Berzelius resource provided by the Knut and Alice Wallenberg Foundation at the National Supercomputer Centre.

\section*{LLM Usage Statement}

The authors used Claude Fable 5.2 and Grammarly to help the writing of the manuscript, which was used for polishing text, grammar checking, and improving the clarity of handwritten text. We also leveraged Claude Opus 5.5 to assist the implementation, mainly for fixing bugs, helping implement some specific functions, and writing the code for result visualization. The authors carefully reviewed, edited, and verified all such content and take full responsibility.
{
    \small
    \bibliographystyle{ieeenat_fullname}
    \bibliography{main}
}

\clearpage
\setcounter{page}{1}
\maketitlesupplementary

\section{Comparison with Model Merging Methods}

Table~\ref{tab:related_comparison} summarizes the features of the state-of-the-art MM frameworks listed in Section~\ref{sec:sota} compared to NEMO. The columns correspond to the constraints of our problem formulation (Section~\ref{sec:method:problem}): no ground-truth labels at test time, online adaptation along a stream of images, and no backpropagation (training-free). The comparison focuses on the features that a framework requires for deployment on an autonomous mobile robot. Specifically, we consider the following:
\begin{itemize}
    \item \textbf{Gradient-free:} if the method does not require gradient propagation at test time. Propagating gradients online in a large model is highly inefficient, especially on low-powered robotic hardware. NEMO avoids this by leveraging CLIP to select relevant adapters, which are then merged into the model to align it with the current domain in which the robot is operating. 
    \item \textbf{Large library:} if the method relies on or has been tested on a large library of adapters (hundreds or more). In our robotic scenario, each environment is considered a separate domain, so with large-scale datasets, the library contains thousands of adapters from which NEMO can choose at test time.
    \item \textbf{Extensible library:} if the method allows the library to be extended easily without any retraining or expensive operations. Considering a scenario in which a new domain can become available at any time (new data collected after a mission or new datasets being released), NEMO enables the library to grow easily simply by training adapters that are added to the pool of experts.
    \item \textbf{Per-frame:} if the framework can be applied per-frame, meaning that the utility of the adapters and the adaptation are cheap enough to be carried out per frame. For NEMO, this is an important feature as we need adaptation online for autonomous agent perception.
    \item \textbf{Continual stream:} if the frameworks consider or have been tested on continual streams of data. This is important because NEMO is specifically supposed to work with a highly correlated stream of perceptions as perceived by autonomous mobile robots.
    \item \textbf{Semantic segmentation:} if the method has been tested or designed for semantic segmentation. The majority of the state-of-the-art frameworks have been extensively tested on Large Language Models (LLMs), but rarely on vision tasks (\eg, classification), and SemLA~\cite{semla} is the only one considering semantic segmentation as we do, as this is a very important perception task for real-world understanding, useful for mobile robots.
\end{itemize}

\begin{table}[]
\centering
\small
\setlength{\tabcolsep}{3pt}

\begin{tabular}{lcccccc}
\toprule
\textbf{Method} & \textbf{\thead{Grad.\\free}} & \textbf{\thead{Large\\library}} & \textbf{\thead{Exten.\\library}} & \textbf{\thead{Per\\frame}} & \textbf{\thead{Cont.\\stream}} & \textbf{\thead{Sem.\\seg.}} \\
\midrule
AdaMerging~\cite{adamerging}       & \xmark & \xmark & \xmark & \xmark & \xmark & \xmark \\
SyMerge~\cite{symerge}             & \xmark & \xmark & \xmark & \xmark & \xmark & \pmark \\
MINGLE~\cite{mingle}               & \xmark & \xmark & \pmark & \pmark & \pmark & \xmark \\
DaWin~\cite{dawin}                 & \cmark & \xmark & \xmark & \cmark & \xmark & \xmark \\
LoGo~\cite{logo}                   & \cmark & \cmark & \cmark & \cmark & \xmark & \xmark \\
qa-FLoRA~\cite{qaflora}            & \cmark & \pmark & \pmark & \cmark & \xmark & \xmark \\
SemLA~\cite{semla}                 & \cmark & \xmark & \cmark & \cmark & \xmark & \cmark \\
\rowcolor{cvprblue!15}
\textbf{NEMO (ours)}               & \cmark & \cmark & \cmark & \cmark & \cmark & \cmark \\
\bottomrule
\end{tabular}
\caption{\textbf{MM methods compared to NEMO.} Comparison between NEMO's features and other state-of-the-art MM frameworks. All methods are unsupervised at test time.
$\text{\cmark}=\text{supported}$, $\text{\xmark}=\text{not supported}$, $\text{\pmark}=\text{partially supported}$.
}
\label{tab:related_comparison}
\vspace{-0.4cm}
\end{table}

Table~\ref{tab:related_comparison} also explains our choice of baselines. SemLA is the only framework that can be applied to the TF-CTTA problem of Section~\ref{sec:method:problem}, since each of the other methods lacks at least one feature that prevents its use in our scenario. SemLA itself was not designed for a large library or for a continual stream, and these are the two gaps that NEMO addresses.
AdaMerging~\cite{adamerging}, SyMerge~\cite{symerge}, and MINGLE~\cite{mingle} all require backpropagation at test time, which violates constraint (iii). AdaMerging minimizes the prediction entropy on a set of unlabeled test samples to learn task-wise or layer-wise coefficients. SyMerge jointly optimizes the merging coefficients and a single task-specific layer for each expert, using the predictions of the corresponding expert as labels. MINGLE keeps a pool of low-rank experts frozen and trains their gating function at test time on a few unlabeled samples of the current task. They are also not extensible, since the coefficients or gates are learned for a given set of experts, so every new adapter requires re-running the optimization.
DaWin~\cite{dawin},  LoGo~\cite{logo}, and qa-FLoRA~\cite{qaflora} are training-free and operate per input, but their limitation lies in how the experts are scored. To decide the merging weights, DaWin computes the prediction entropy of each model on the current sample,  and qa-FLoRA measures, for each adapter, the divergence between its output distribution and that of the base model, so both need one inference per candidate. LoGo reduces this to a single forward pass, but with the whole library attached at once, so memory and compute still grow with the number of adapters.  This is affordable for a few experts, but not for a library of thousands of adapters that must be queried once per frame on a robot. The three methods also treat each input independently, ignoring the correlation between consecutive frames, and have only been tested on language or image classification tasks.

\section{Additional Evaluation}
\subsection{Extended Implementation Details}

\paragraph{LoRA training details.} As reported in Section~\ref{sec:evaluation:exp_settings}, we train a LoRA for each unique environment in ScanNet~\cite{scannet} and ScanNet++~\cite{scannetpp}. We attach a LoRA adapter to each \emph{nn.Linear} layer of the two considered architectures (CAT-Seg~\cite{catseg} and SED~\cite{sed}). We exclude the text encoder from adaptation to make text embeddings independent of adapters: acting as keys for mapping pixels to object categories, they can be computed once before deployment and reused along the entire perception sequence. For both architectures, we use the large pre-trained versions, based on ViT-L~\cite{vit} and ConvNeXT-L~\cite{convnext} for CAT-Seg and SED, respectively. The resulting adapters have $2.1$M and $ 2.3$M parameters for CAT-Seg~\cite{catseg} and SED~\cite{sed}, corresponding to $0.48\%$ and $0.64\%$ of the total model size, respectively. For training, we use almost the same hyperparameters as in the original implementation, with a learning rate of 2$e^{-4}$ and a batch size of 2. To maintain a reasonable training budget, we subsample the images by a factor of $10$ and $2$ for ScanNet and ScanNet++, respectively, and we select 100 random frames from the discarded ones to form the validation split. We optimize each adapter using the standard segmentation loss of the two models and an early-stopping criterion on the validation mIoU with a patience of 5 and a tolerance of 0.5. Each adapter takes approximately 30 to 60 minutes to train on a single GPU, depending on the image quantity.

\paragraph{Library composition.} We train a LoRA for all the environments of ScanNet and ScanNet++, excluding the validation splits. In the ScanNet training split, there are a total of 565 unique environments, but many of them have multiple sequences acquired along different trajectories. We consider only the first acquisition for each scene. In total, our library comprises 1421 adapters: 565 for ScanNet and 856 for ScanNet++. For ScanNet++, we train on iPhone data. 

\paragraph{Evaluation protocol.} For all the experiments, we use the full library. During adapter retrieval, we make no distinction between the datasets of origin of each adapter. All results involving the two datasets are computed using their validation splits. In Tables~\ref{tab:main_results}~and~\ref{tab:dslr_camera}, together with the validation results, we perform a more extensive evaluation using the full datasets and considering the main environment types they share: apartments, bathrooms, bedrooms (also hotel bedrooms), living rooms, offices, kitchens, and classrooms. In total, we evaluate NEMO on 525 and 758 unique environments in ScanNet and ScanNet++, respectively (Table~\ref{tab:envs_count} reports the total number of scenes per split). In the splits different from validation, we apply a \emph{leave-one-out} strategy: when testing on an environment, the adapter trained on it is removed from the library. This ensures a fair evaluation following the protocol adopted for the validation splits, where no adapters have been trained.

\begin{table}[t]
    \centering
    \small
    \begin{tabular}{lcc}
        \toprule
        \textbf{Split} & \textbf{ScanNet} & \textbf{ScanNet++} \\
        \midrule
        Apartments           & 14  & 221 \\
        Bathrooms            & 91  & 68  \\
        Bedrooms       & 118 & 155 \\
        Living rooms        & 108 & 28  \\
        Offices              & 68  & 174 \\
        Kitchens             & 53  & 50  \\
        Classrooms           & 23  & 46  \\
        Validation           & 142 & 50  \\
        \midrule
        Unique envs & 525 & 758\\
        \bottomrule
    \end{tabular}
    \caption{\textbf{Scene for each split.} Number of test environments for each evaluation split of the main Tables~\ref{tab:main_results}~and~\ref{tab:dslr_camera}. The environment type splits are disjoint, while the validation split partially overlaps them.}
    \label{tab:envs_count}
\vspace{-0.4cm}
\end{table}

\subsection{Evaluation on a Fisheye Camera}

To further stress NEMO in out-of-distribution settings, we evaluate it on images captured with a fisheye camera. For this purpose, we use the rectified perceptions from a DSLR camera that ScanNet++ provides for each environment. We evaluate on the same environments as in Table~\ref{tab:envs_count}. 

The results in Table~\ref{tab:dslr_camera} show that NEMO outperforms all baselines, reaching on average $39.0$ mIoU with CAT-Seg and $40.3$ mIoU with SED.
The Zero-shot performance on ScanNet++ in Table~\ref{tab:main_results} and Table~\ref{tab:dslr_camera} demonstrates that the base models degrade considerably on DSLR images. On average, CAT-Seg and SED lose $7.2$ and $5.6$ mIoU, respectively. As in the main results in Table~\ref{tab:main_results}, Model Soup remains close to Zero-shot, while Uniform brings improvements, especially in the oracle version. SemLA still surpasses Uniform over the full library, but only by small margins: $+0.7$ mIoU with CAT-Seg and $+0.4$ mIoU with SED on average. 
Again, NEMO is the most robust method: it outperforms all baselines in every environment type with both CAT-Seg and SED, with gains over the strongest of them ranging from $+0.3$ to $+2.6$ mIoU. The only exception is bathrooms with CAT-Seg, where it slightly degrades SemLA by $-0.1$ mIoU. On average, NEMO achieves improvements of $+1.5$ (CAT-Seg) and $+1.9$ (SED) mIoU, surpassing even Uniform in the oracle version. These results demonstrate the robustness of NEMO in out-of-distribution camera settings, a common condition when agents are deployed in the real world with sensors that differ from those used to train the adapter library.

\begin{table}[t]
    \centering
    \resizebox{\columnwidth}{!}{%
    \begin{tabular}{cl|cccccccc|c}
    \toprule[1.05pt]
        & & \multicolumn{8}{c|}{ScanNet++~\cite{scannetpp} DSLR} & \\
        & \textbf{Method} & \textbf{Apt.} & \textbf{Bath.} & \textbf{Bed.} & \textbf{Liv.} & \textbf{Off.} & \textbf{Kit.} & \textbf{Class.} & \textbf{Val.} & \textbf{Mean} \\
    \midrule
         & \textbf{Zero-shot} & 30.8 & 41.0 & 30.4 & 34.2 & 32.7 & 35.8 & 38.1 & 36.0 & 34.9 \\
         & \textbf{Pre-adapt. (oracle)$^\dagger$} & & & & & & & & & \\
         & \hspace{1em}Model Soup~\cite{modelsoup} & 30.8 & 41.1 & 30.4 & 34.3 & 32.8 & 35.8 & 38.2 & 36.2 & 34.9 \\
         & \hspace{1em}Uniform~\cite{tf_model_merging} & 34.4 & 43.7 & 33.8 & 35.5 & 37.2 & 37.8 & 40.7 & 38.1 & 37.6 \\
    \cmidrule[0.8pt]{2-11}
         & \textbf{Pre-adapt. (full library)} & & & & & & & & & \\
         & \hspace{1em}Model Soup~\cite{modelsoup} & 30.8 & 41.0 & 30.4 & 34.2 & 32.7 & 35.8 & 38.1 & 36.0 & 34.9 \\
         & \hspace{1em}Uniform~\cite{tf_model_merging} & 33.0 & 43.5 & 32.7 & 36.8 & \second{34.8} & 37.4 & 39.4 & \second{37.0} & 36.8 \\
    \cmidrule{2-11}
         & \textbf{Per-frame} & & & & & & & & & \\
         & \hspace{1em}SemLA~\cite{semla} & \second{33.7} & \best{44.7} & \second{34.0} & \second{37.1} & 33.4 & \second{38.2} & \second{42.0} & 36.6 & \second{37.5} \\
        \rowcolor{cvprblue!15}
        \cellcolor{white} & \hspace{1em}NEMO (ours) & \best{35.2} & \second{44.6} & \best{35.1} & \best{38.1} & \best{36.7} & \best{39.5} & \best{44.2} & \best{38.7} & \best{39.0} \\
        \rowcolor{cvprblue!15}
        \cellcolor{white}\multirow{-11}{*}{\rotatebox[origin=c]{90}{CAT-Seg~\cite{catseg}}} & \hspace{1em}$\Delta$ & \increment{+1.5} & \decrement{-0.1} & \increment{+1.1} & \increment{+1.0} & \increment{+1.9} & \increment{+1.3} & \increment{+2.2} & \increment{+1.7} & \increment{+1.5} \\
    \midrule[1.05pt]
         & \textbf{Zero-shot} & 31.7 & 36.9 & 31.0 & 34.7 & 34.8 & 37.3 & 37.6 & 36.5 & 35.1 \\
         & \textbf{Pre-adapt. (oracle)$^\dagger$} & & & & & & & & & \\
         & \hspace{1em}Model Soup~\cite{modelsoup} & 31.7 & 37.0 & 31.0 & 34.8 & 34.8 & 37.5 & 37.9 & 36.7 & 35.2 \\
         & \hspace{1em}Uniform~\cite{tf_model_merging} & 35.9 & 46.0 & 35.5 & 36.9 & 38.6 & 39.6 & 41.1 & 39.6 & 39.2 \\
    \cmidrule[0.8pt]{2-11}
         & \textbf{Pre-adapt. (full library)} & & & & & & & & & \\
         & \hspace{1em}Model Soup~\cite{modelsoup} & 31.7 & 36.9 & 31.0 & 34.7 & 34.8 & 37.3 & 37.6 & 36.5 & 35.1 \\
         & \hspace{1em}Uniform~\cite{tf_model_merging} & 34.4 & 43.7 & 34.0 & 38.2 & \second{36.8} & 38.4 & 39.9 & \second{38.6} & 38.0 \\
    \cmidrule{2-11}
         & \textbf{Per-frame} & & & & & & & & & \\
         & \hspace{1em}SemLA~\cite{semla} & \second{34.9} & \second{45.6} & \second{35.0} & \second{38.6} & 34.6 & \second{38.9} & \second{41.9} & 37.8 & \second{38.4} \\
        \rowcolor{cvprblue!15}
        \cellcolor{white} & \hspace{1em}NEMO (ours) & \best{36.5} & \best{45.9} & \best{36.3} & \best{39.6} & \best{38.2} & \best{40.7} & \best{44.5} & \best{40.4} & \best{40.3} \\
        \rowcolor{cvprblue!15}
        \cellcolor{white}\multirow{-11}{*}{\rotatebox[origin=c]{90}{SED~\cite{sed}}} & \hspace{1em}$\Delta$ & \increment{+1.6} & \increment{+0.3} & \increment{+1.3} & \increment{+1.0} & \increment{+1.4} & \increment{+1.8} & \increment{+2.6} & \increment{+1.8} & \increment{+1.9} \\
    \bottomrule[1.05pt]
    \end{tabular}
    }
    \caption{\textbf{Results on fisheye perceptions.} Comparison of NEMO against baselines in out-of-distribution camera settings. The adapter library is trained on iPhone data, but testing happens using rectified fisheye perceptions. $^\dagger$Oracle baselines are not ranked.}
    \label{tab:dslr_camera}
\vspace{-0.4cm}
\end{table}

\subsection{Effect of the Accumulation Factor}

We further study the effect of adapter accumulation in the merging strategy of NEMO. In our framework, the adapters retrieved at each frame are averaged with the accumulated ones. This can be easily generalized by introducing an accumulation factor $\alpha$ in Equation~\ref{eq:merging}:
\begin{equation}
\begin{aligned}
d_k^{(t)} &= \alpha d_k^{(t-1)} + (1-\alpha) d_j^{(t)}, \\
M_k^{(t)} &= \alpha M_k^{(t-1)} + (1-\alpha) M_j^{(t)},
\end{aligned}
\label{eq:merging_ema}
\end{equation}
Thus, an $\alpha$ close to $1$ results in a long memory and slow adaptation, while a low $\alpha$ means fast adaptation as the contribution of the adapters accumulated in the slots is reduced, behaving similarly to SemLA. Our simple averaging corresponds to $\alpha = 0.5$.

\begin{figure}[t]
    \centering
    \includegraphics[width=0.39\linewidth]{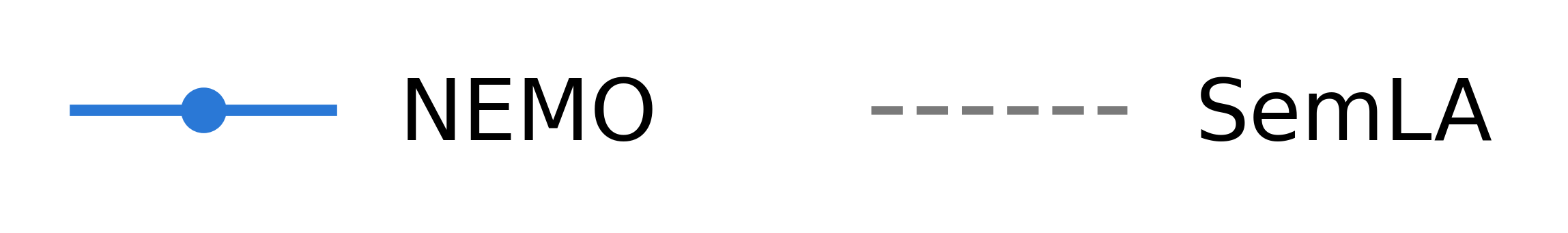}\\[2pt]
    \begin{subfigure}[b]{0.49\linewidth}
        \centering
        \includegraphics[width=\linewidth]{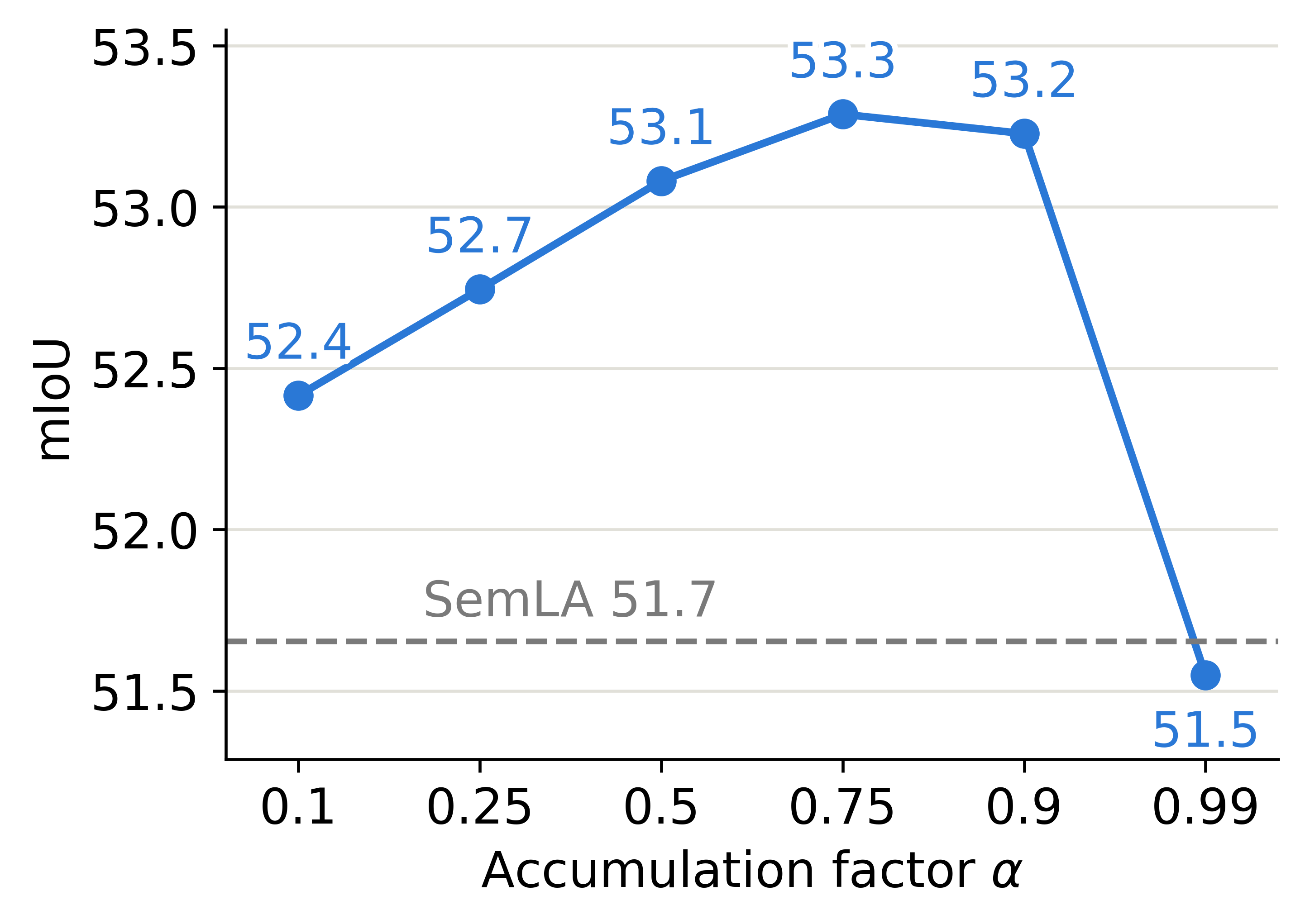}
        \caption{CAT-Seg -- ScanNet}
        \label{fig:accumulation_catseg_scannet}
    \end{subfigure}
    \hfill
    \begin{subfigure}[b]{0.49\linewidth}
        \centering
        \includegraphics[width=\linewidth]{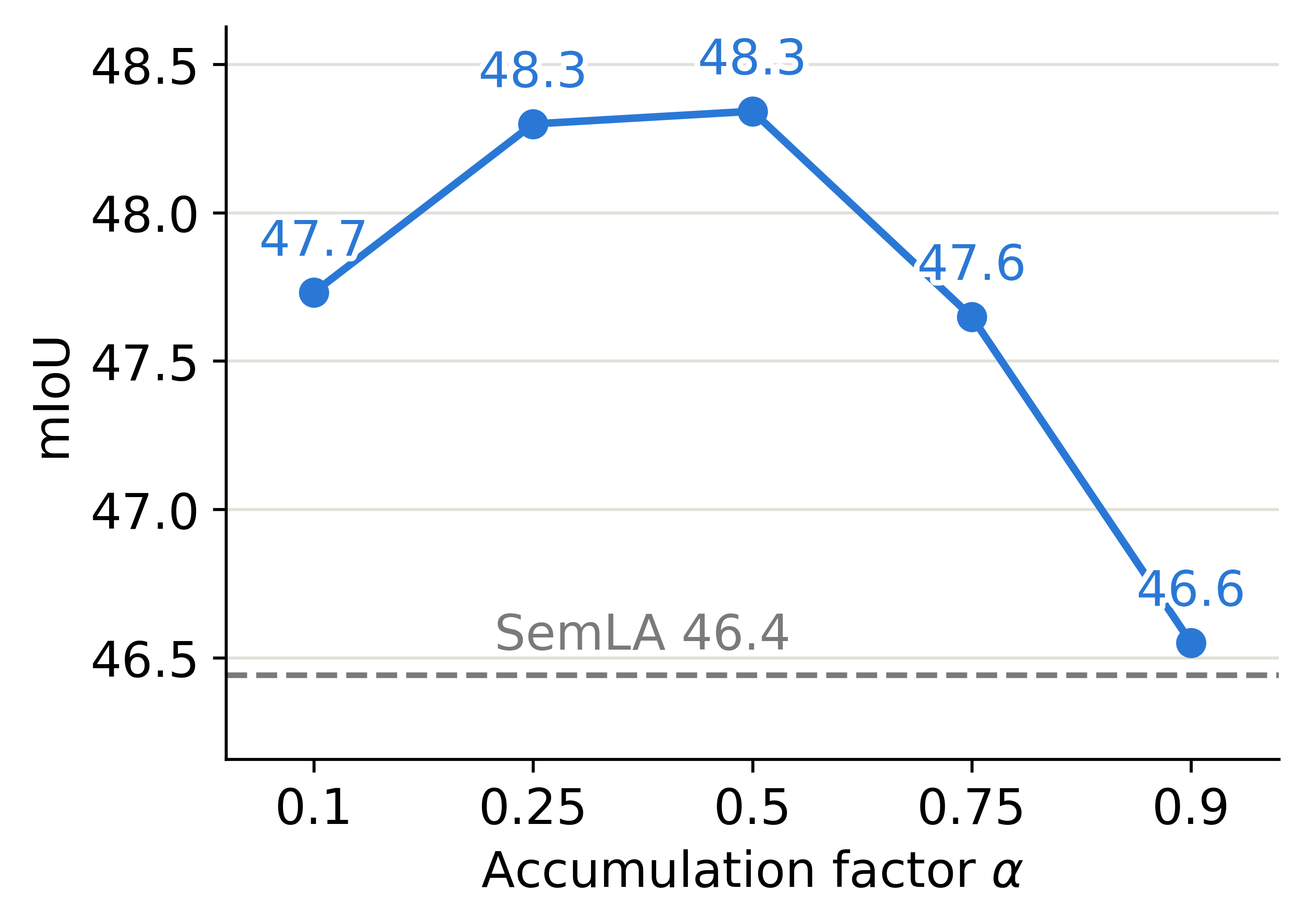}
        \caption{CAT-Seg -- ScanNet++}
        \label{fig:accumulation_catseg_scannetpp}
    \end{subfigure}
    \\[4pt]
    \begin{subfigure}[b]{0.49\linewidth}
        \centering
        \includegraphics[width=\linewidth]{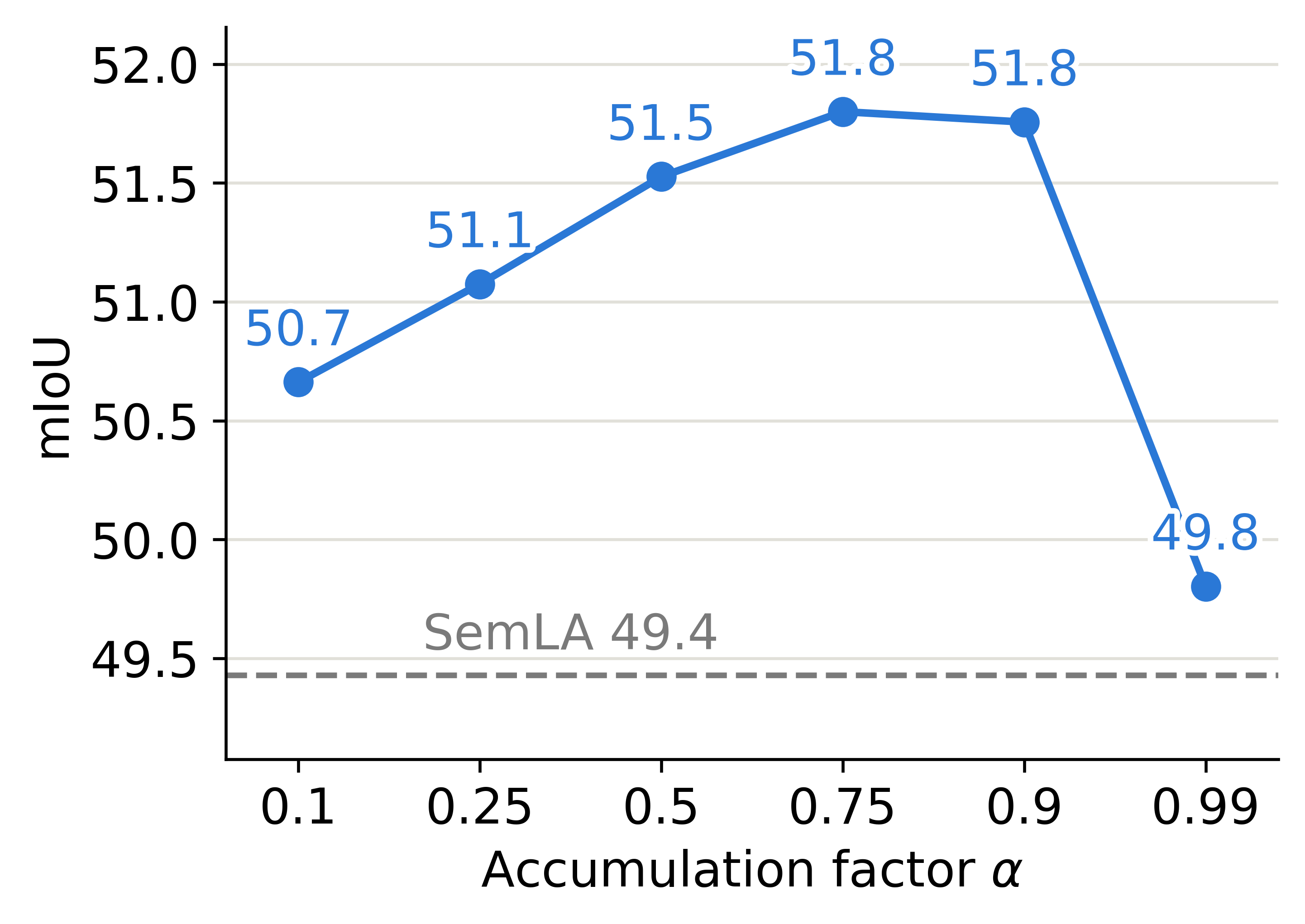}
        \caption{SED -- ScanNet}
        \label{fig:accumulation_sed_scannet}
    \end{subfigure}
    \hfill
    \begin{subfigure}[b]{0.49\linewidth}
        \centering
        \includegraphics[width=\linewidth]{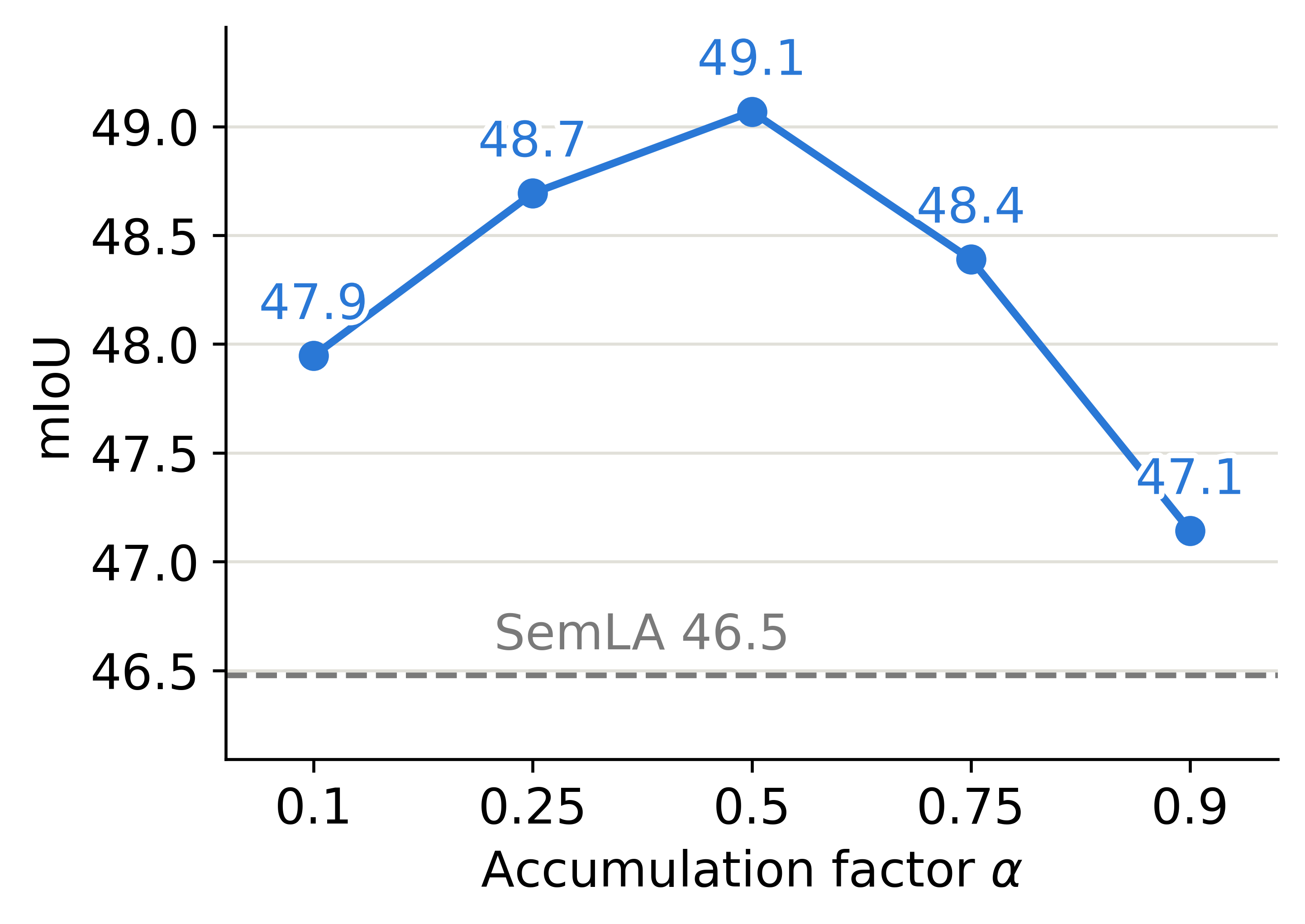}
        \caption{SED -- ScanNet++}
        \label{fig:accumulation_sed_scannetpp}
    \end{subfigure}
    \caption{\textbf{Ablation on adapter accumulation.} Effect of varying the accumulation factor $\alpha$ in the merging strategy of NEMO (Equation~\ref{eq:merging_ema}). Results computed in the validation splits with $K,C=5$.}
    \label{fig:accumulation_ablation}
\vspace{-0.4cm}
\end{figure}

Figure~\ref{fig:accumulation_ablation} reports the results on the validation splits. The two datasets show similar trends, which are consistent across both architectures. On ScanNet, performance improves up to $\alpha = 0.75$, remains stable until $\alpha = 0.9$, and then drops sharply at $\alpha = 0.99$, losing $1.8$ (CAT-Seg) and $2.0$ (SED) mIoU with respect to the peak. On ScanNet++, the peak is at $\alpha = 0.5$, and the decrease starts earlier.
This difference in the plateau is related to the frame rate used for data acquisition: $30$ and $6$ FPS for ScanNet and ScanNet++, respectively. At a high frame rate, consecutive images are nearly identical, so a longer memory is tolerated and can even help by smoothing the per-frame retrieval. Conversely, the change between consecutive frames is greater at a low frame rate, and a long memory causes the accumulated adapters to become outdated quickly, requiring faster adaptation. This is why the degradation starts at a higher $\alpha$ for ScanNet and at a lower value for ScanNet++. Overall, our choice of averaging adapters is a good trade-off that requires no tuning.

\subsection{Robustness at Different Frame Rates}

\begin{figure}[t]
    \centering
    \includegraphics[width=0.39\linewidth]{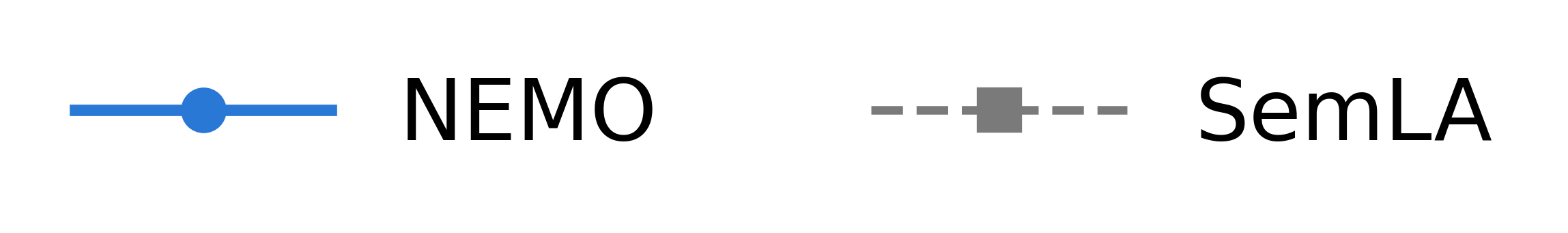}\\[2pt]
    \begin{subfigure}[b]{0.49\linewidth}
        \centering
        \includegraphics[width=\linewidth]{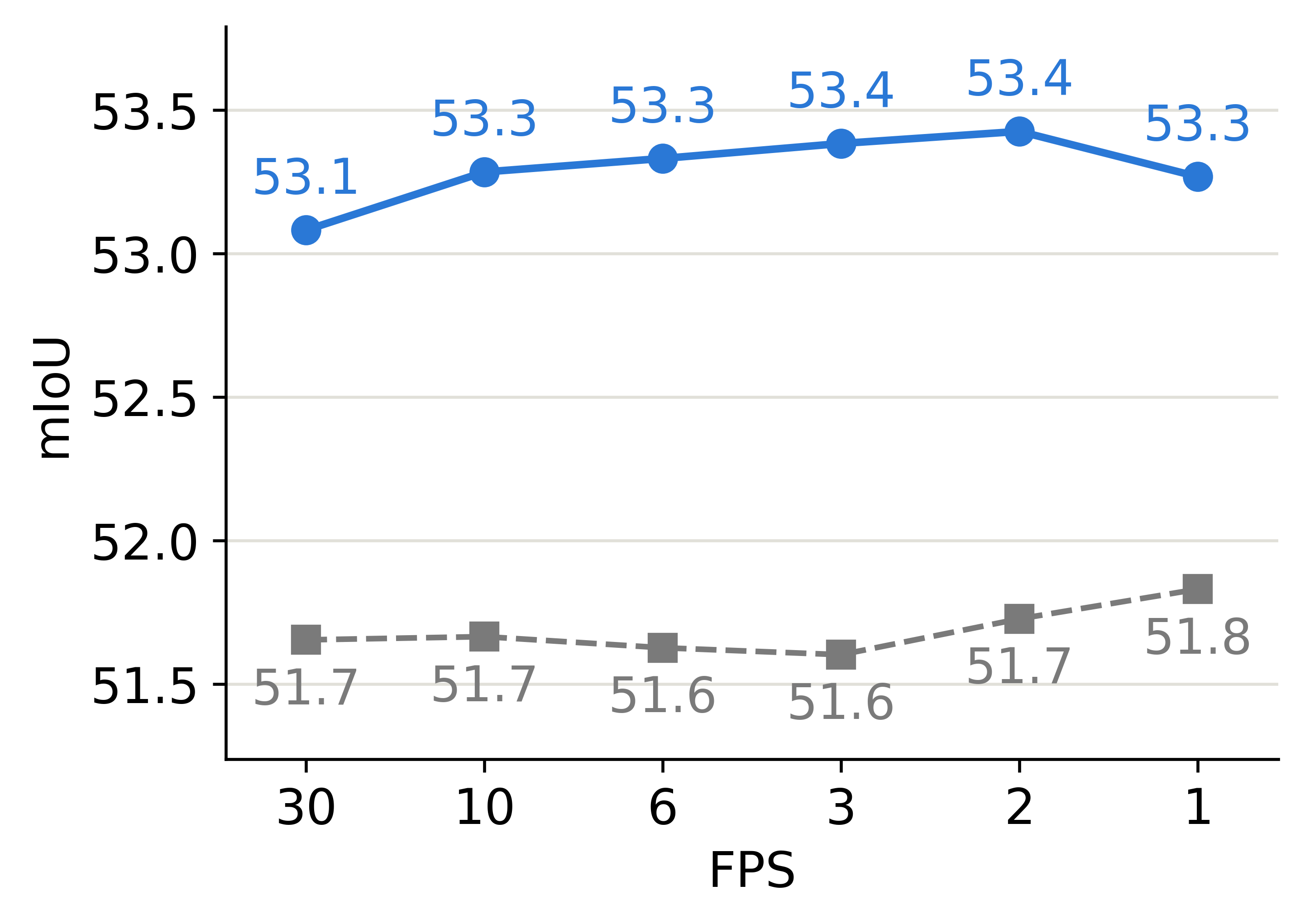}
        \caption{CAT-Seg -- ScanNet}
        \label{fig:subsample_catseg_scannet}
    \end{subfigure}
    \hfill
    \begin{subfigure}[b]{0.49\linewidth}
        \centering
        \includegraphics[width=\linewidth]{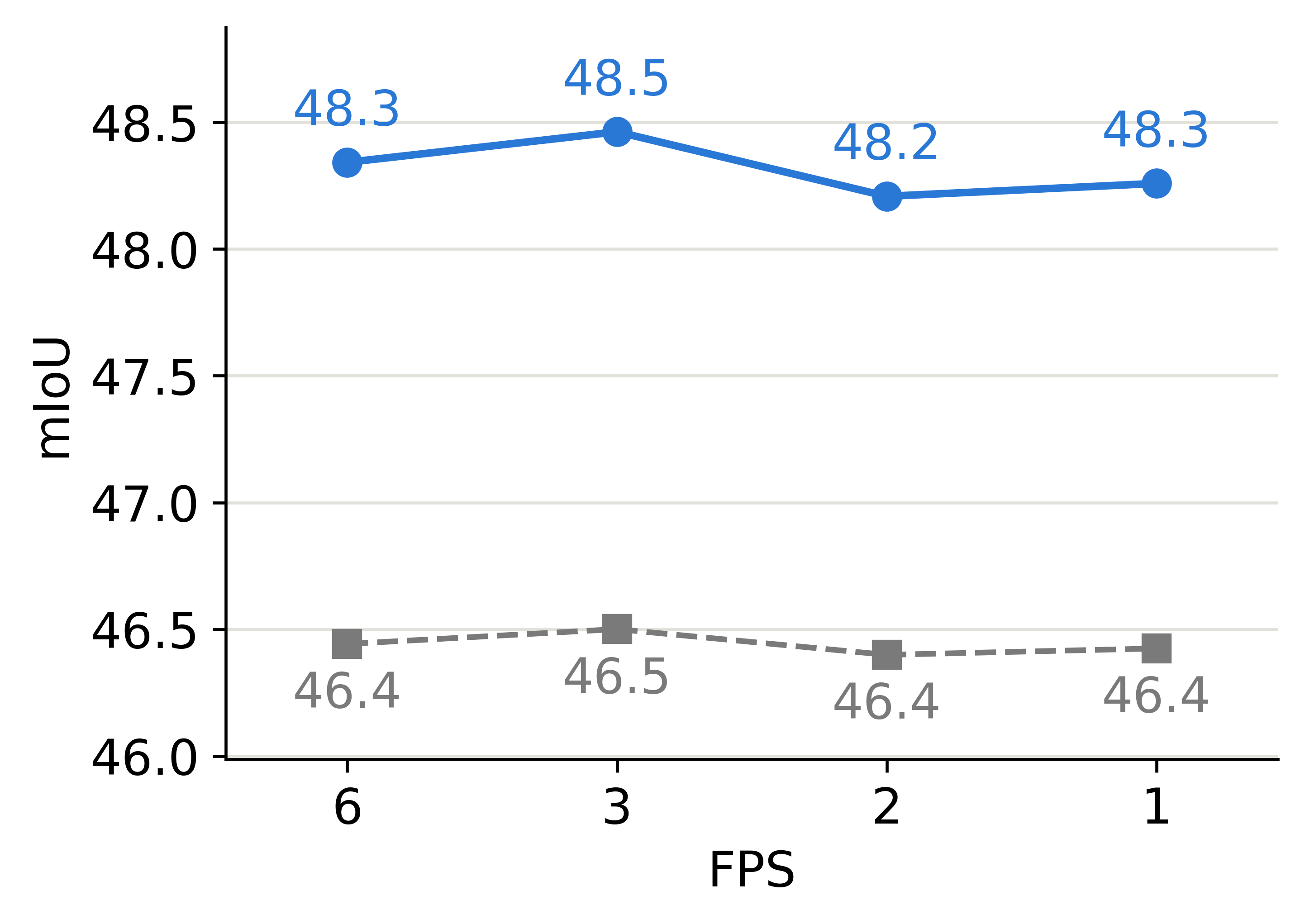}
        \caption{CAT-Seg -- ScanNet++}
        \label{fig:subsample_catseg_scannetpp}
    \end{subfigure}
    \\[4pt]
    \begin{subfigure}[b]{0.49\linewidth}
        \centering
        \includegraphics[width=\linewidth]{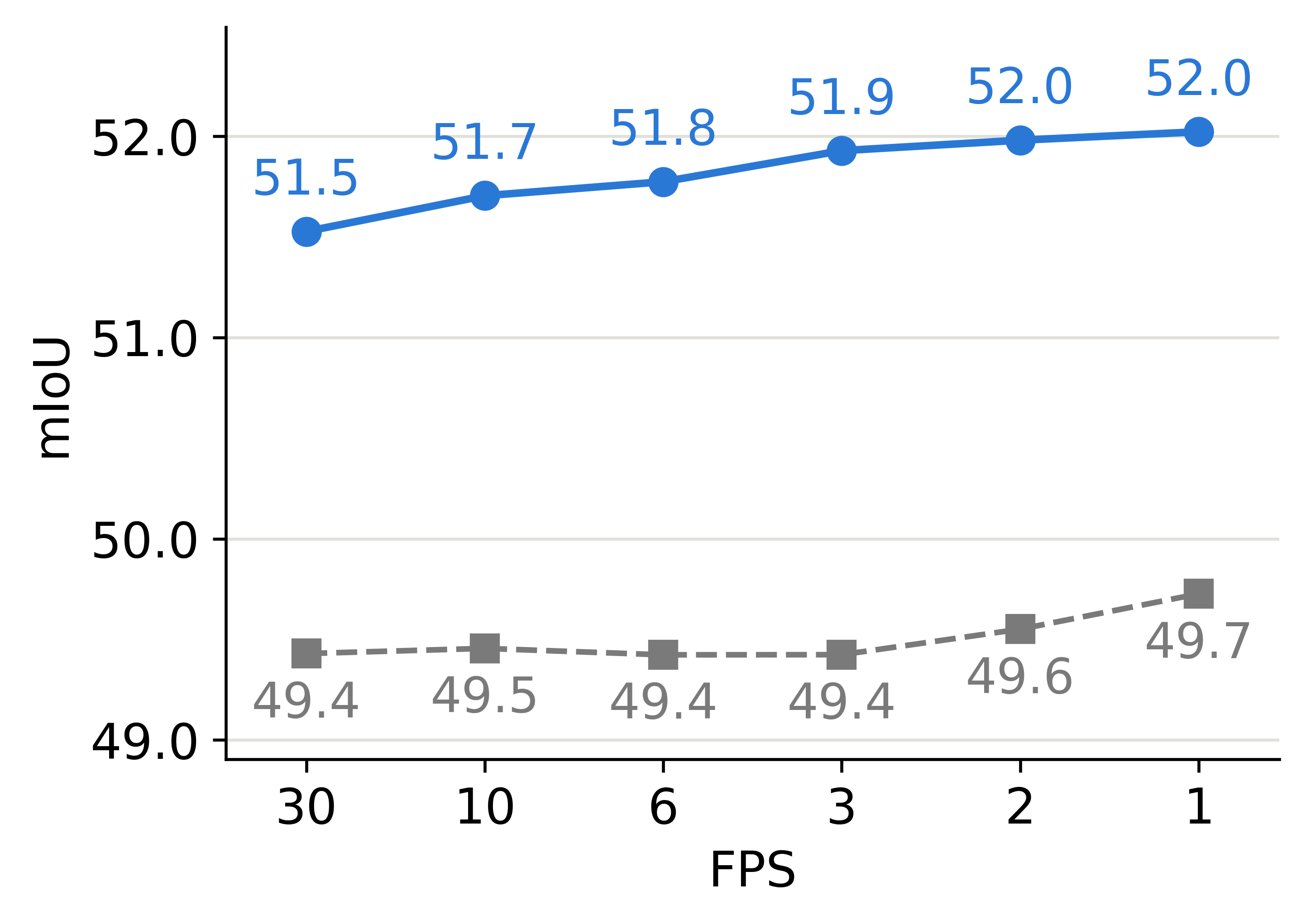}
        \caption{SED -- ScanNet}
        \label{fig:subsample_sed_scannet}
    \end{subfigure}
    \hfill
    \begin{subfigure}[b]{0.49\linewidth}
        \centering
        \includegraphics[width=\linewidth]{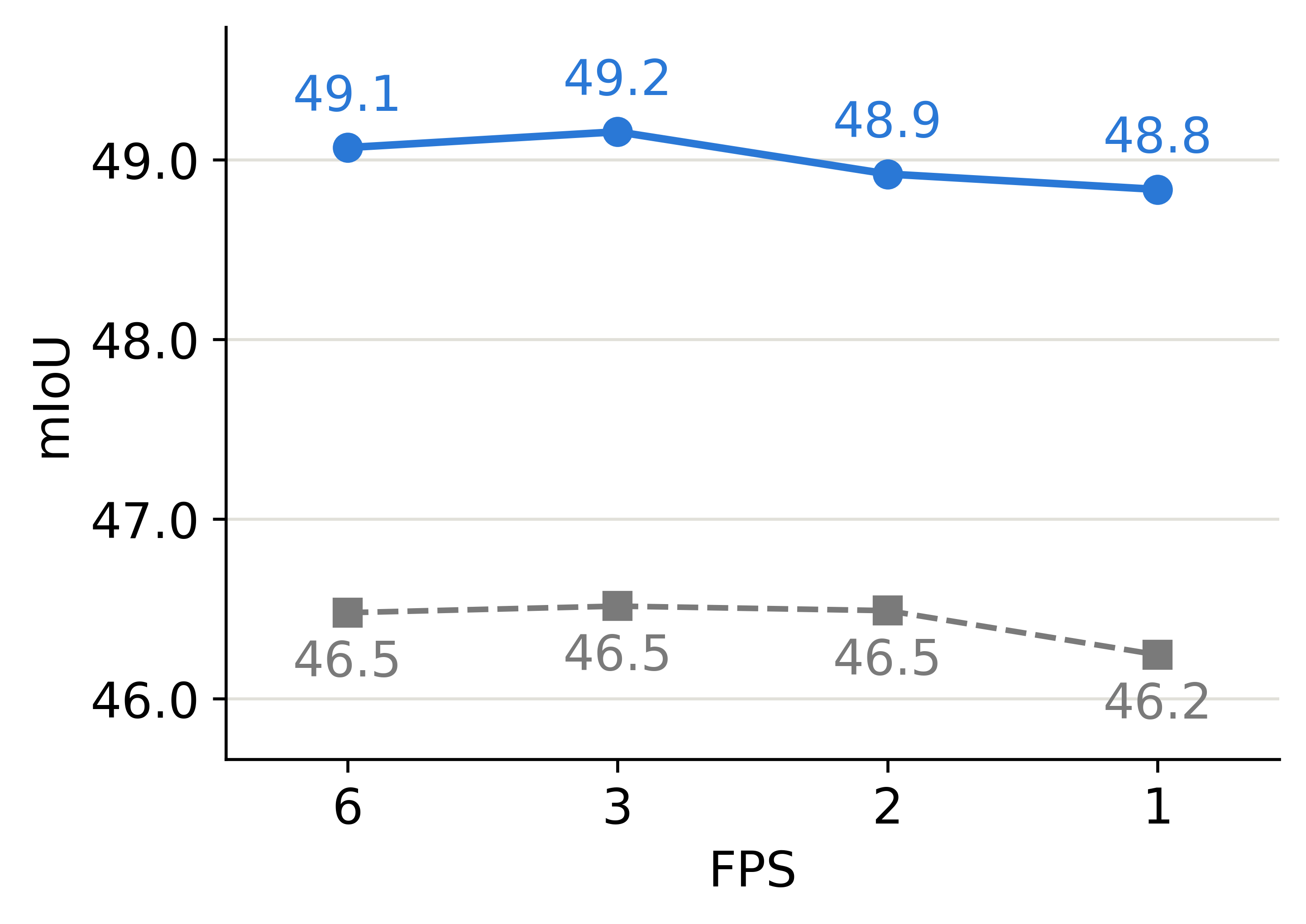}
        \caption{SED -- ScanNet++}
        \label{fig:subsample_sed_scannetpp}
    \end{subfigure}
    \caption{\textbf{NEMO at different inference speeds.} Effect of the frame rate on NEMO and SemLA on the ScanNet (base 30 FPS) and ScanNet++ (base 6 FPS). Results computed in the validation splits by selecting the top-$K=5$ adapters for NEMO and SemLA and using $C=5$ for NEMO.}
    \label{fig:fps_ablation}
    \vspace{-0.6cm}
\end{figure}

Since the merging strategy of NEMO exploits the correlation between consecutive frames, we compare NEMO against SemLA on data streams at different frame rates, obtained by subsampling the sequences of ScanNet and ScanNet++ from their original frame rates ($30$ and $6$ FPS, respectively) down to $1$ FPS. The results in Figure~\ref{fig:fps_ablation} demonstrate that NEMO consistently outperforms SemLA at all frame rates, with gains ranging from $+1.4$ to $+2.0$ mIoU with CAT-Seg and from $+2.1$ to $+2.7$ mIoU with SED. NEMO performances are also stable, varying by at most $0.5$ mIoU across frame rates. Even at $1$ FPS, the gains with respect to SemLA remain between $+1.5$ and $+2.6$ mIoU. This study further corroborates the effectiveness of NEMO for deployment on autonomous robots, where the rate at which frames are processed is strongly related to their low-powered hardware configurations.

\subsection{Evaluation in Sequences of Domains}

\begin{table*}[t]
    \centering
    \footnotesize
    
    \begin{tabular}{cl|cccc|cccc|c}
    \toprule[1.05pt]
        & & \multicolumn{4}{c|}{ScanNet~\cite{scannet}} & \multicolumn{4}{c|}{ScanNet++~\cite{scannetpp}} & \\
        & \textbf{Method} & \textbf{Env 1} & \textbf{Env 2} & \textbf{Env 3} & \textbf{Env 4} & \textbf{Env 1} & \textbf{Env 2} & \textbf{Env 3} & \textbf{Env 4} & \textbf{Mean} \\
        \multicolumn{2}{c|}{}&\multicolumn{4}{c|}{ \textbf{t} $\xrightarrow{\hspace{3.9cm}}$}&\multicolumn{4}{c|}{ \textbf{t} $\xrightarrow{\hspace{3.9cm}}$}\\
    \midrule[0.5pt]
         & \textbf{Zero-shot} & 46.1 & 45.6 & 44.5 & 43.7 & 42.6 & 44.7 & 41.4 & 41.9 & 43.8 \\
    \cmidrule[0.5pt]{2-11}
         & \textbf{Pre-adaptation} & & & & & & & & & \\
         & \hspace{1em}Uniform oracle~\cite{tf_model_merging}$^\dagger$ & 51.1 & 45.5 & 45.3 & 45.1 & 45.8 & 45.8 & 41.3 & 42.7 & 45.3 \\
         & \hspace{1em}Uniform~\cite{tf_model_merging} & 48.8 & 46.7 & 46.6 & 46.0 & 44.0 & 46.5 & 41.8 & 42.1 & 45.3 \\
    \cmidrule[0.5pt]{2-11}
         & \textbf{Per-frame} & & & & & & & & & \\
         & \hspace{1em}SemLA~\cite{semla} & \second{51.0} & \second{51.7} & \second{50.0} & \second{51.7} & \second{47.5} & \second{47.6} & \second{45.7} & \second{45.4} & \second{48.8} \\
        \rowcolor{cvprblue!15}
        \cellcolor{white} & \hspace{1em}NEMO (ours) & \best{53.5} & \best{52.8} & \best{51.8} & \best{52.8} & \best{48.9} & \best{49.7} & \best{47.6} & \best{47.4} & \best{50.5} \\
        \rowcolor{cvprblue!15}
        \cellcolor{white}\multirow{-8}{*}{\rotatebox[origin=c]{90}{CAT-Seg~\cite{catseg}}} & \hspace{1em}$\Delta$ & \increment{+2.5} & \increment{+1.1} & \increment{+1.8} & \increment{+1.1} & \increment{+1.4} & \increment{+2.1} & \increment{+1.9} & \increment{+2.0} & \increment{+1.7} \\
    \midrule[1.1pt]
         & \textbf{Zero-shot} & 38.1 & 38.2 & 36.0 & 35.5 & 42.4 & 43.3 & 40.3 & 41.3 & 39.4 \\
    \cmidrule[0.5pt]{2-11}
         & \textbf{Pre-adaptation} & & & & & & & & & \\
         & \hspace{1em}Uniform oracle~\cite{tf_model_merging}$^\dagger$ & 48.2 & 41.7 & 40.6 & 40.4 & 47.2 & 44.8 & 41.1 & 42.5 & 43.3 \\
         & \hspace{1em}Uniform~\cite{tf_model_merging} & 45.2 & 44.1 & 43.3 & 42.3 & 45.1 & 46.2 & 42.1 & 42.4 & 43.8 \\
    \cmidrule[0.5pt]{2-11}
         & \textbf{Per-frame} & & & & & & & & & \\
         & \hspace{1em}SemLA~\cite{semla} & \second{48.9} & \second{49.7} & \second{48.0} & \second{48.8} & \second{48.3} & \second{47.5} & \second{46.0} & \second{45.5} & \second{47.8} \\
        \rowcolor{cvprblue!15}
        \cellcolor{white} & \hspace{1em}NEMO (ours) & \best{51.8} & \best{51.2} & \best{50.2} & \best{50.9} & \best{50.4} & \best{50.2} & \best{48.1} & \best{48.2} & \best{50.1} \\
        \rowcolor{cvprblue!15}
        \cellcolor{white}\multirow{-8}{*}{\rotatebox[origin=c]{90}{SED~\cite{sed}}} & \hspace{1em}$\Delta$ & \increment{+2.9} & \increment{+1.5} & \increment{+2.2} & \increment{+2.1} & \increment{+2.1} & \increment{+2.7} & \increment{+2.1} & \increment{+2.7} & \increment{+2.3} \\
    \bottomrule[1.05pt]
    \end{tabular}
    
    \caption{\textbf{Evaluation in sequences of domains.} Results (\best{best} and \second{second} best) in a sequence of multiple environments. This setup emulates the deployment conditions of a mobile robot traversing multiple domains during operation. Results computed with $K = C = 5$. $^\dagger$Oracle baselines are not ranked.}
    \label{tab:multi_domain}
    \vspace{-0.4cm}
\end{table*}

We evaluate NEMO against baselines by concatenating multiple domains in a single sequence. This setup emulates the working conditions of a real mobile robot, which can traverse and operate in multiple different domains during deployment. 
We run 50 sequences of 4 randomly chosen environments. Sequences are independent between datasets (ScanNet and ScanNet++).

The results in Table~\ref{tab:multi_domain} show that NEMO achieves the best
performance in every environment of the sequences, on both datasets and with
both backbones, reaching $50.5$ and $50.1$ mIoU on average with CAT-Seg and
SED, respectively. Consistent with the main results, NEMO outperforms all
baselines, with gains over SemLA ranging from $+1.1$ to $+2.9$ mIoU.
As expected, pre-adaptation baselines highlight the limits of a static model under multiple domain shifts. The oracle variant of Uniform considers only adapters matching the type of the first environment of the sequence. This is similar to a deployment scenario where the model is adapted considering only the place where the robot starts operating, neglecting all the domains it will visit during the mission. As expected, Uniform oracle is
competitive in the first environment, reaching performance close to SemLA, but its
advantage vanishes when the first domain shift occurs (going from the first to the second scene). In the following
environments, Uniform oracle degrades sharply, and it is generally outperformed even by the domain-agnostic Uniform
merge. This confirms that prior knowledge of the initial domain brings benefits only
in the first environment, and that a static model is not suitable for
real-world deployment as it does not evolve together with the domains the robot traverses.
Per-frame methods, in contrast, remain stable along the whole sequence.
Notably, NEMO surpasses Uniform oracle even in the first environment, by
$+2.4$ and $+3.6$ mIoU on ScanNet and by $+3.1$ and $+3.2$ mIoU on ScanNet++
with CAT-Seg and SED, respectively. Moreover, the gain of NEMO over SemLA
persists after every domain transition. This indicates that the adapters accumulation strategy of NEMO is robust to domain changes: the contribution of the adapters of past domains becomes negligible (around $6\%$ after 4 frames), allowing the model to quickly adapt to a new domain.

\subsection{NEMO for Scene Graph Generation}

\begin{table}[t]
\centering
\small

\begin{tabular}{@{}l@{}}
\toprule
\textbf{Object with attribute} \\
\hspace{1em}The burgundy armchairs \\
\hspace{1em}The white glass-door display cabinet \\
\hspace{1em}The whiteboard with equations \\
\hspace{1em}The white radiator \\
\hspace{1em}The beige metal lockers \\
\textbf{Spatial relational} \\
\hspace{1em}The green sofa next to the burgundy armchairs \\
\hspace{1em}The armchairs next to the radiator \\
\hspace{1em}The whiteboard near the green sofa \\
\hspace{1em}The green sofa beside the Christmas tree \\
\hspace{1em}The radiator next to the burgundy armchairs \\
\hspace{1em}The sofa closest to the display cabinet \\
\hspace{1em}The sofa closest to the lockers \\
\hspace{1em}The green sofa closest to the radiator \\
\hspace{1em}The white cabinets closest to the lockers \\
\hspace{1em}The lockers closest to the white cabinets \\
\bottomrule
\end{tabular}
\caption{\textbf{Language queries for object retrieval.} List of the textual queries we used to retrieve objects from the scene graph built with data from the Odin sensor. Quantitative results are reported in Table~\ref{tab:merged_results}.}
\label{tab:queries}
\end{table}

Table~\ref{tab:queries} lists the 15 queries we use for object retrieval from the scene graph~\cite{ali2026probabilistic}: the first 5 queries describe the target object through an attribute, while the remaining 10 specify a relation between two objects to disambiguate the target from other instances of the same category. Quantitative results on these queries are reported in Table~\ref{tab:merged_results}. The results show that building the scene graph using NEMO as semantic front-end improves the quality of the resulting graph, in terms of both object accuracy and object retrieval. This is because NEMO's segmentations are more accurate, reliable, and stable across frames. As a result, the graph contains objects that the baselines miss, and many false positives caused by spurious segmentation errors are removed.

\subsection{Additional Visualizations}

\begin{figure*}[t]
    \centering
    \setlength{\tabcolsep}{0.5pt}
    \renewcommand{\arraystretch}{0.5}
    \begin{tabular}{@{}c@{\hspace{2pt}}c@{}}
        & \begin{tabular}{ccccccc}
            \makebox[0.134\textwidth]{\footnotesize RGB} & \makebox[0.134\textwidth]{\footnotesize Zero-shot} & \makebox[0.134\textwidth]{\footnotesize Uniform oracle~\cite{tf_model_merging}} & \makebox[0.134\textwidth]{\footnotesize Uniform full~\cite{tf_model_merging}} & \makebox[0.134\textwidth]{\footnotesize SemLA~\cite{semla}} & \makebox[0.134\textwidth]{\footnotesize \textbf{NEMO (ours)}} & \makebox[0.134\textwidth]{\footnotesize Ground truth} \\
        \end{tabular} \\[2pt]
        \rotatebox[origin=c]{90}{\footnotesize CAT-Seg} & \begin{tabular}{ccccccc}
            \includegraphics[width=0.134\textwidth]{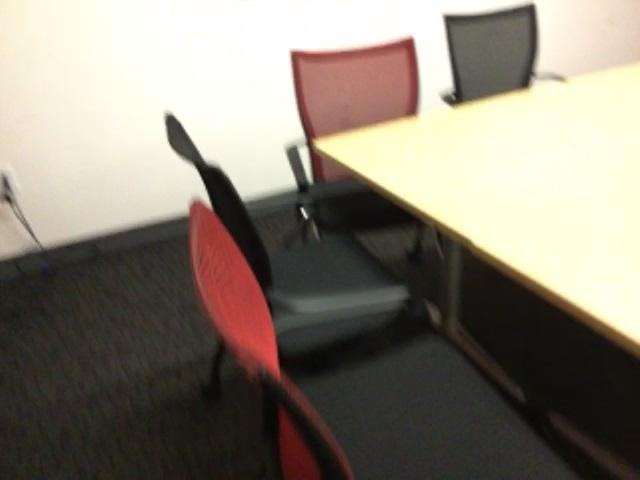} &
            \includegraphics[width=0.134\textwidth]{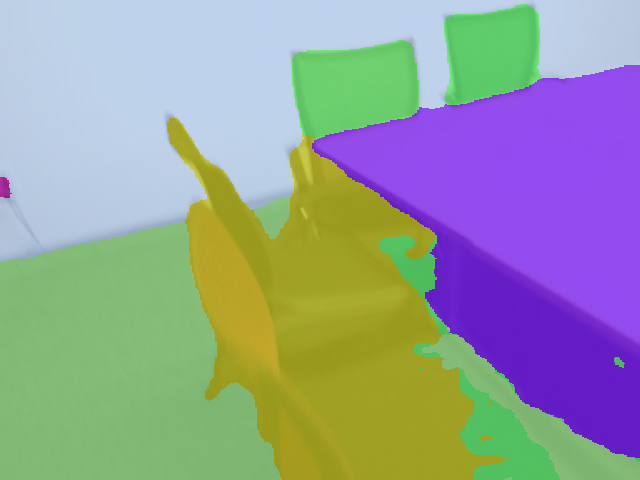} &
            \includegraphics[width=0.134\textwidth]{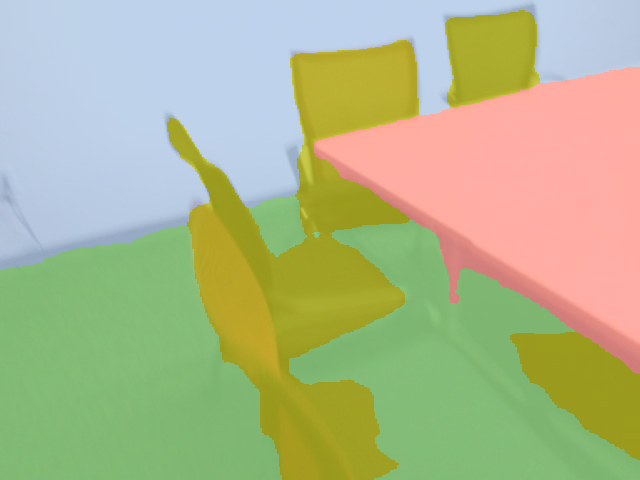} &
            \includegraphics[width=0.134\textwidth]{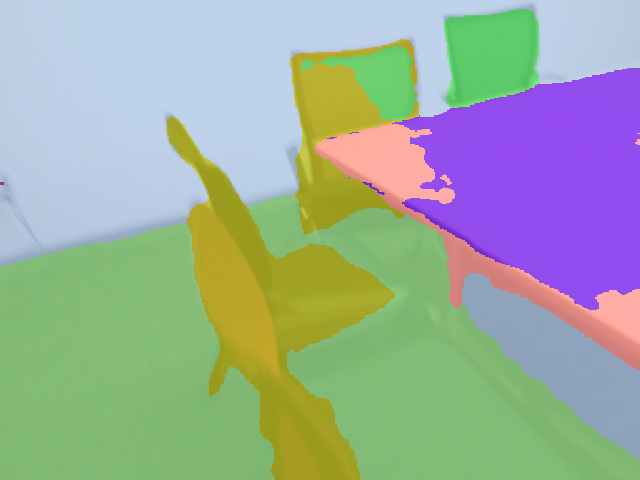} &
            \includegraphics[width=0.134\textwidth]{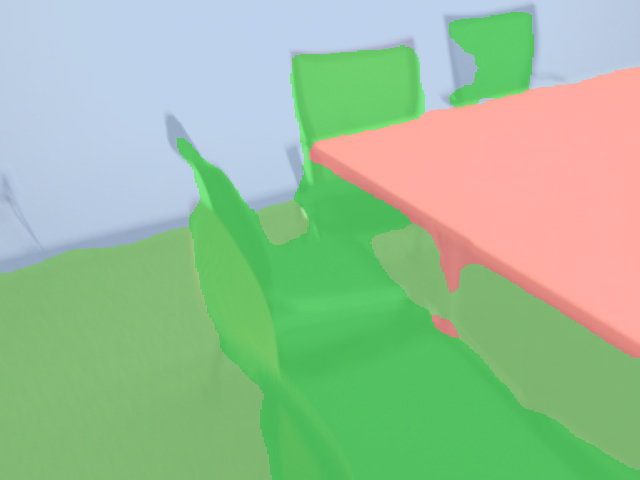} &
            \includegraphics[width=0.134\textwidth]{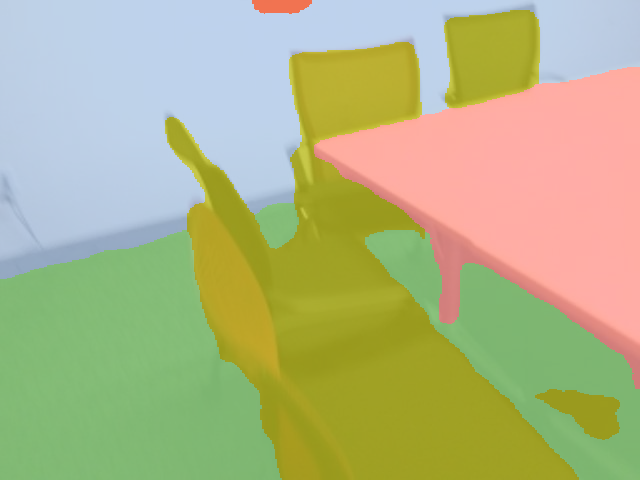} &
            \includegraphics[width=0.134\textwidth]{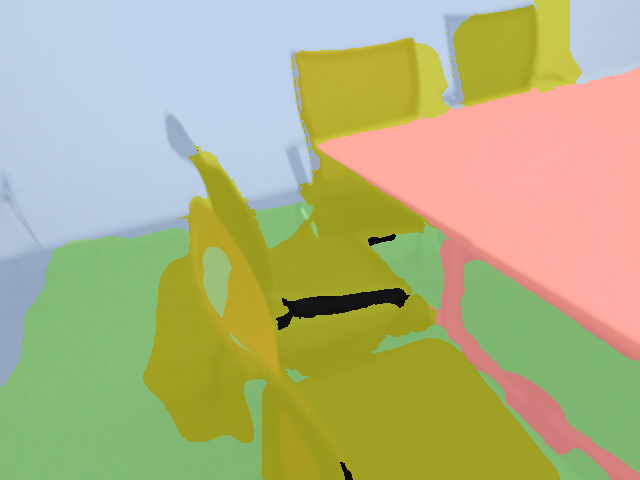} \\
            \includegraphics[width=0.134\textwidth]{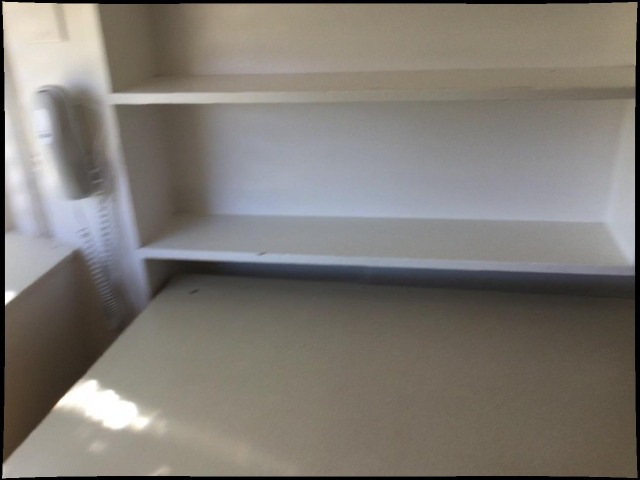} &
            \includegraphics[width=0.134\textwidth]{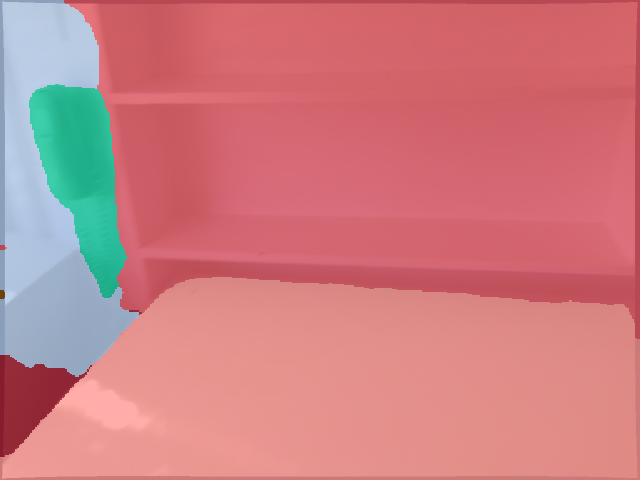} &
            \includegraphics[width=0.134\textwidth]{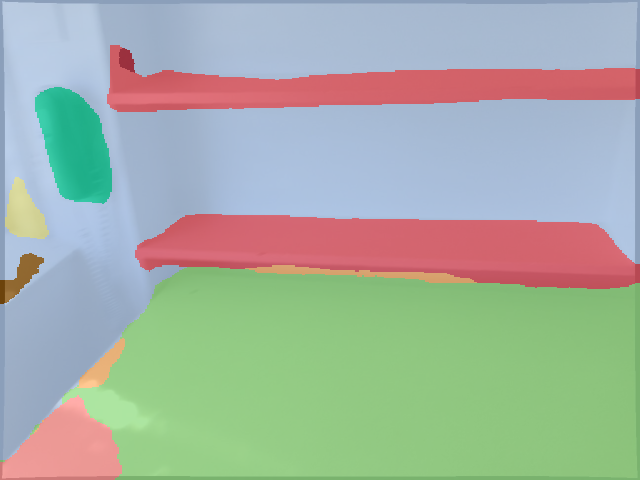} &
            \includegraphics[width=0.134\textwidth]{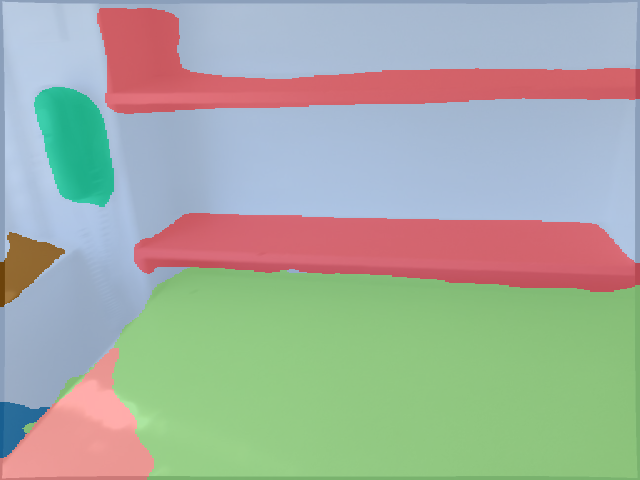} &
            \includegraphics[width=0.134\textwidth]{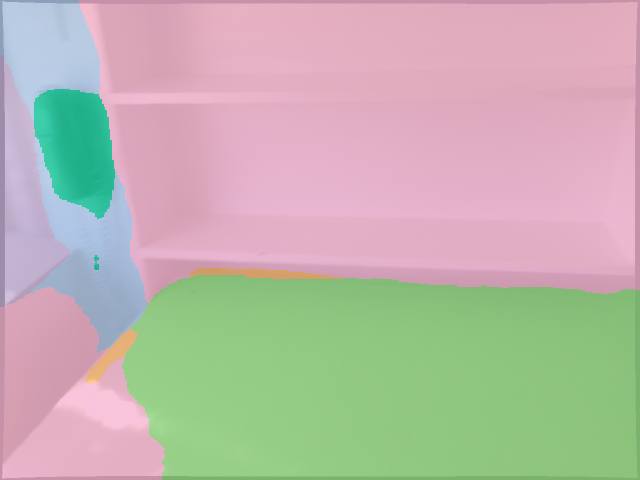} &
            \includegraphics[width=0.134\textwidth]{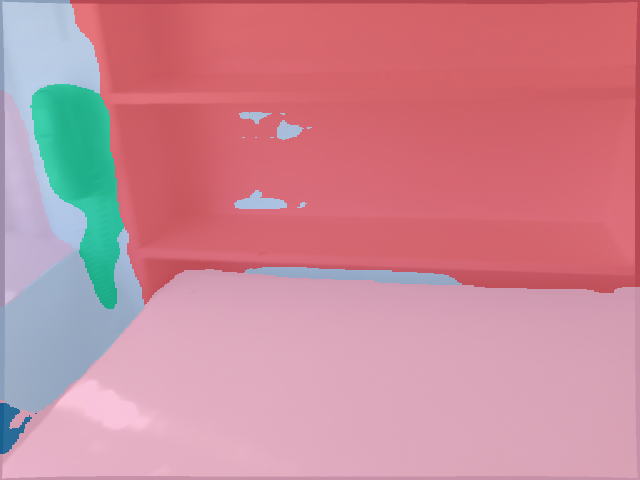} &
            \includegraphics[width=0.134\textwidth]{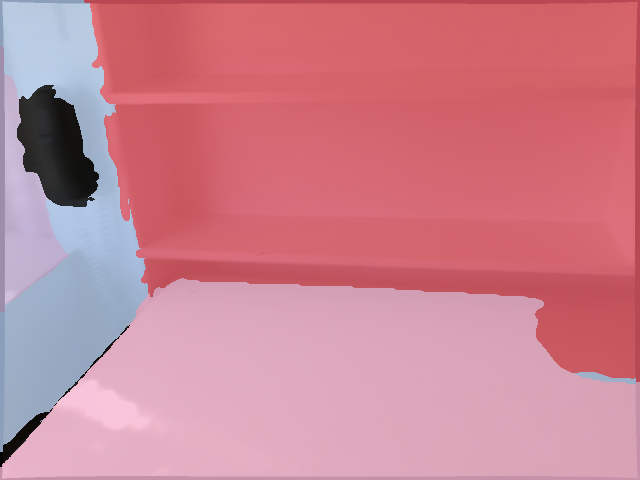} \\
            \includegraphics[width=0.134\textwidth]{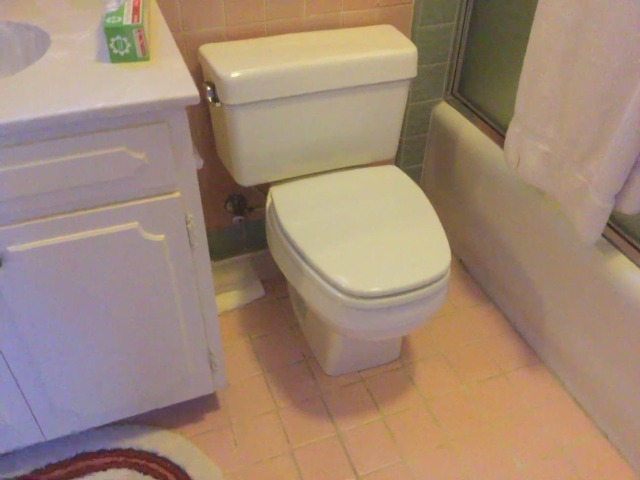} &
            \includegraphics[width=0.134\textwidth]{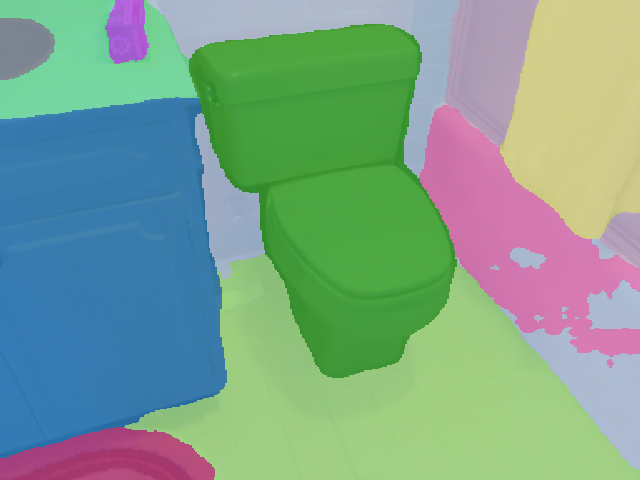} &
            \includegraphics[width=0.134\textwidth]{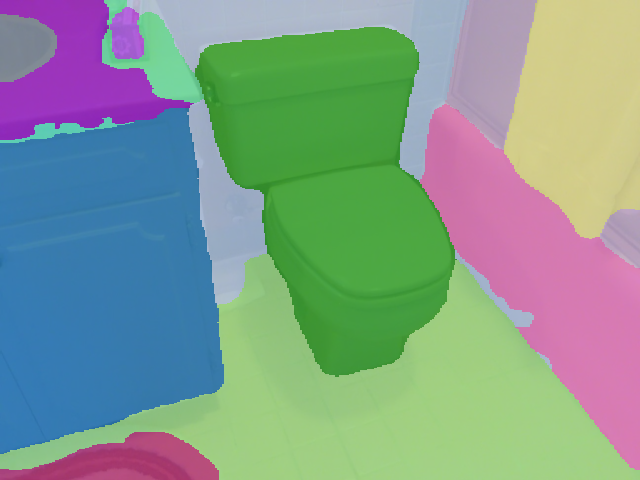} &
            \includegraphics[width=0.134\textwidth]{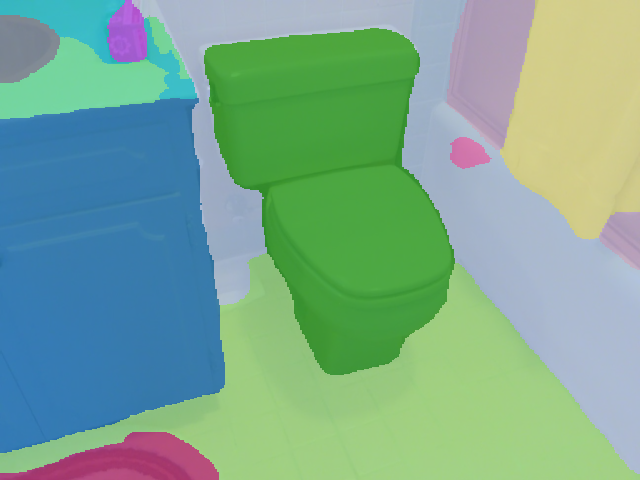} &
            \includegraphics[width=0.134\textwidth]{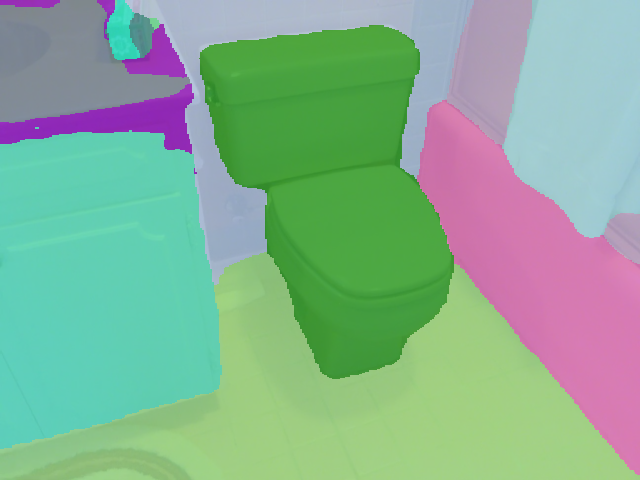} &
            \includegraphics[width=0.134\textwidth]{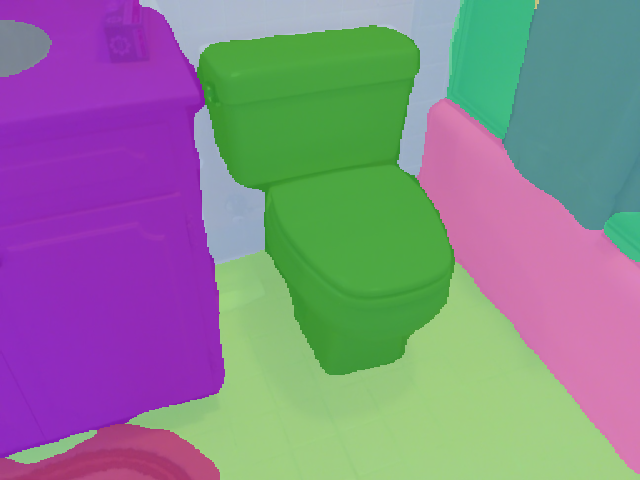} &
            \includegraphics[width=0.134\textwidth]{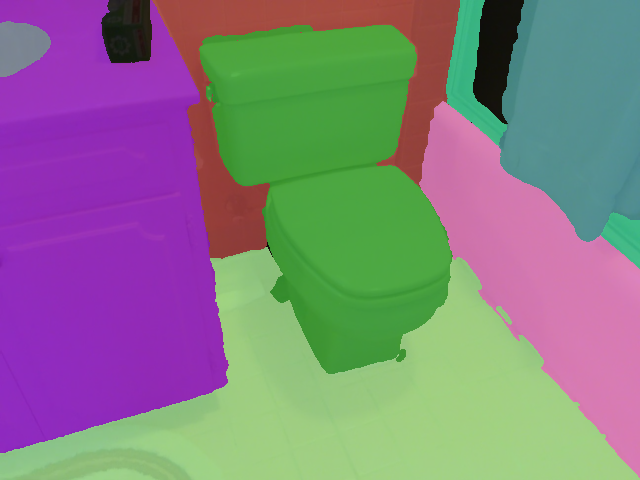} \\
            \includegraphics[width=0.134\textwidth]{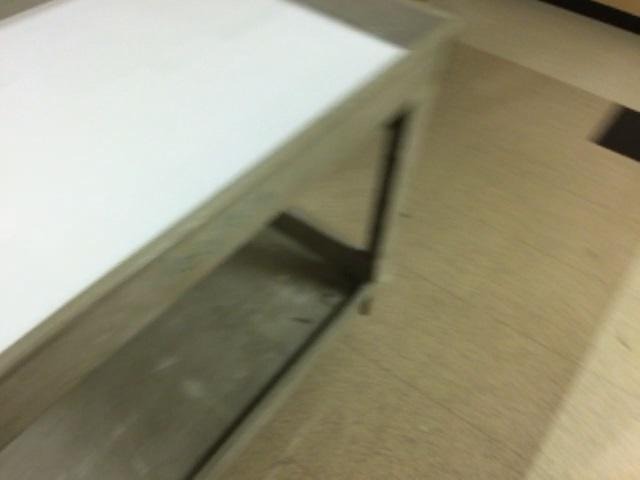} &
            \includegraphics[width=0.134\textwidth]{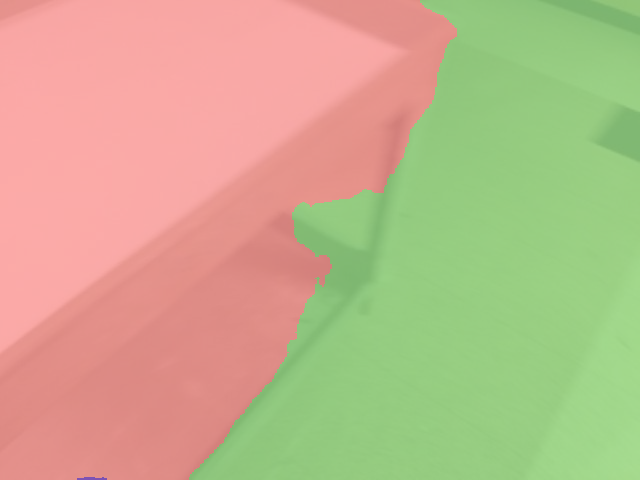} &
            \includegraphics[width=0.134\textwidth]{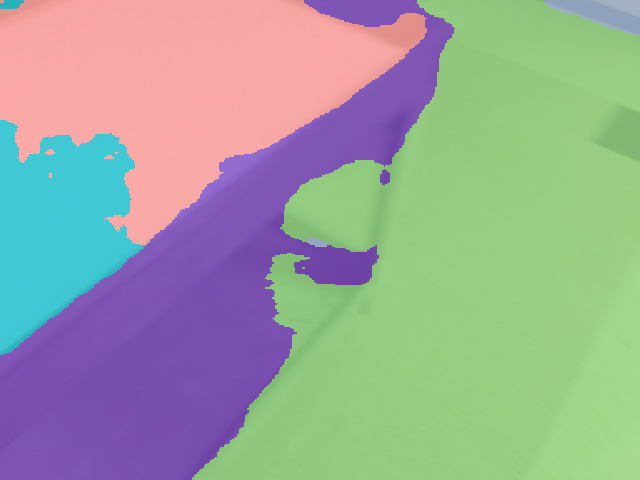} &
            \includegraphics[width=0.134\textwidth]{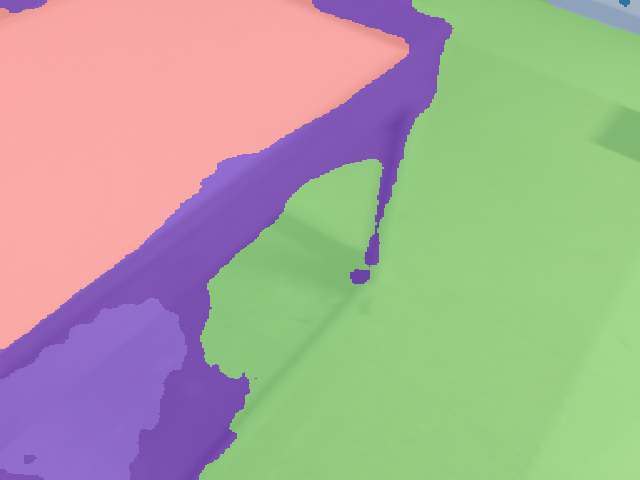} &
            \includegraphics[width=0.134\textwidth]{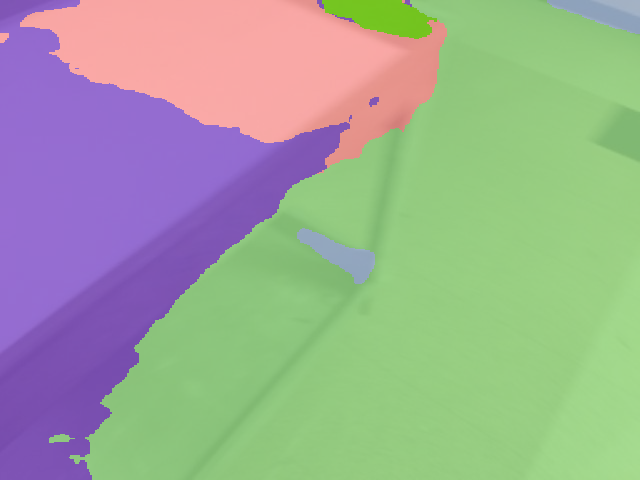} &
            \includegraphics[width=0.134\textwidth]{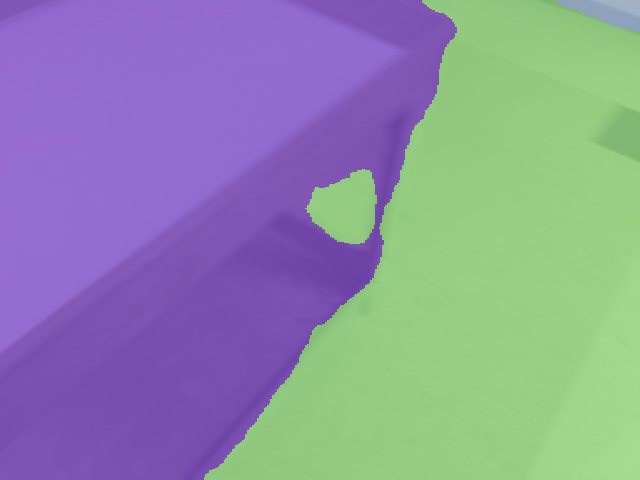} &
            \includegraphics[width=0.134\textwidth]{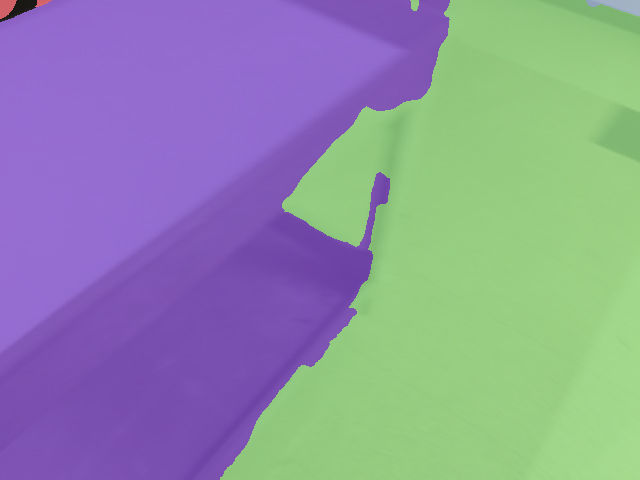} \\
            \includegraphics[width=0.134\textwidth]{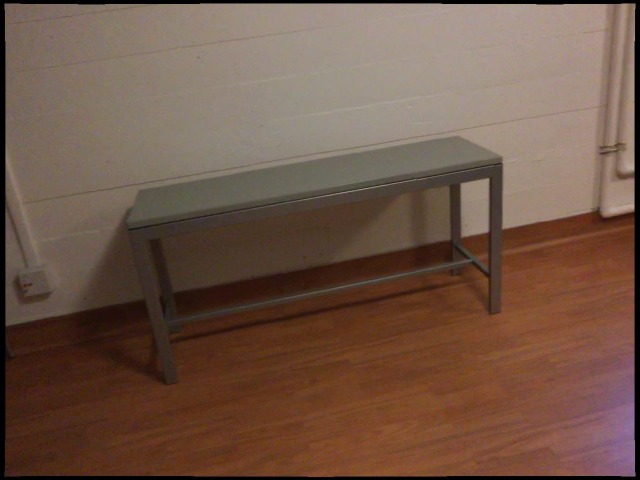} &
            \includegraphics[width=0.134\textwidth]{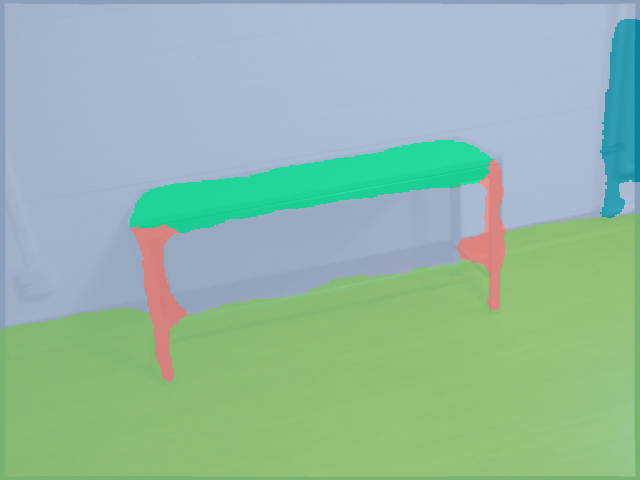} &
            \includegraphics[width=0.134\textwidth]{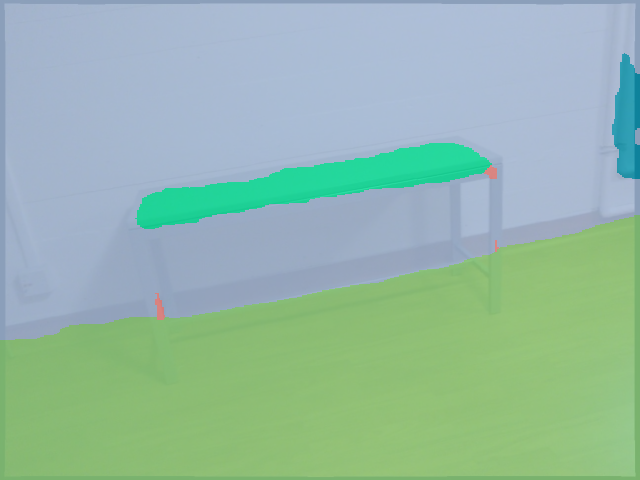} &
            \includegraphics[width=0.134\textwidth]{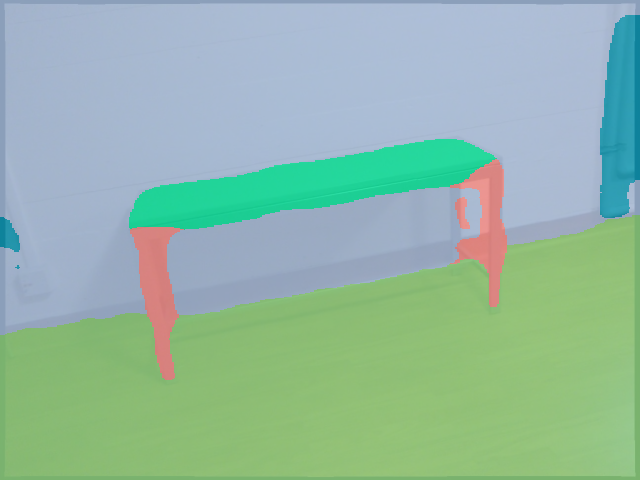} &
            \includegraphics[width=0.134\textwidth]{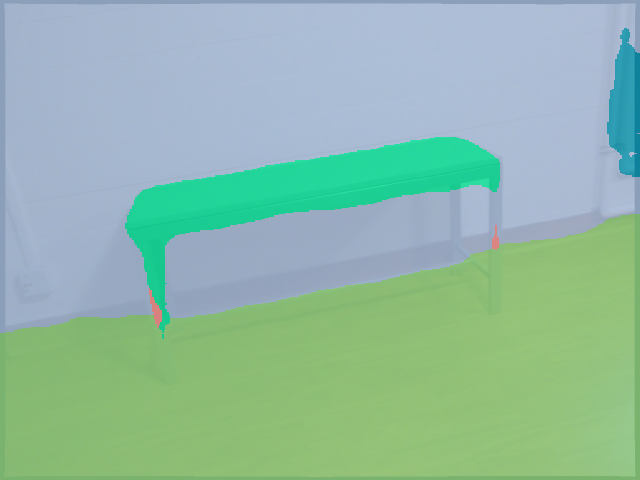} &
            \includegraphics[width=0.134\textwidth]{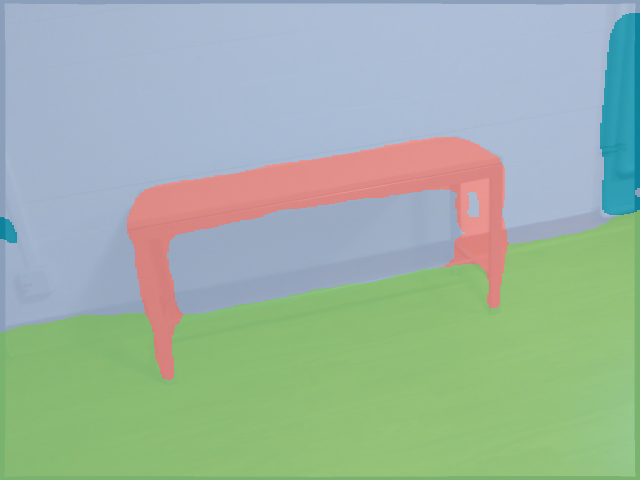} &
            \includegraphics[width=0.134\textwidth]{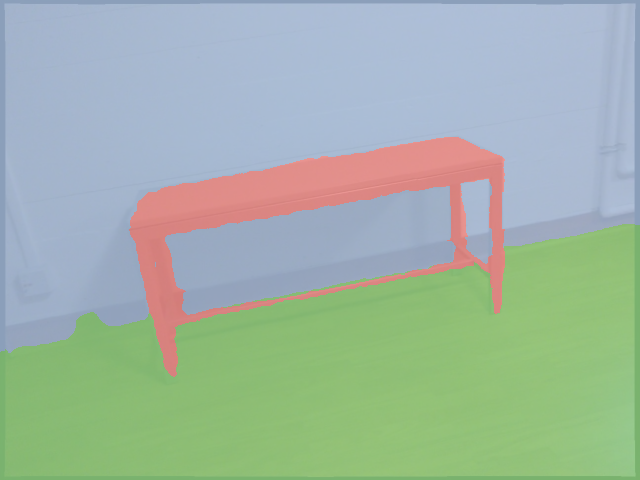} \\
        \end{tabular} \\[3pt]
        \rotatebox[origin=c]{90}{\footnotesize SED} & \begin{tabular}{ccccccc}
            \includegraphics[width=0.134\textwidth]{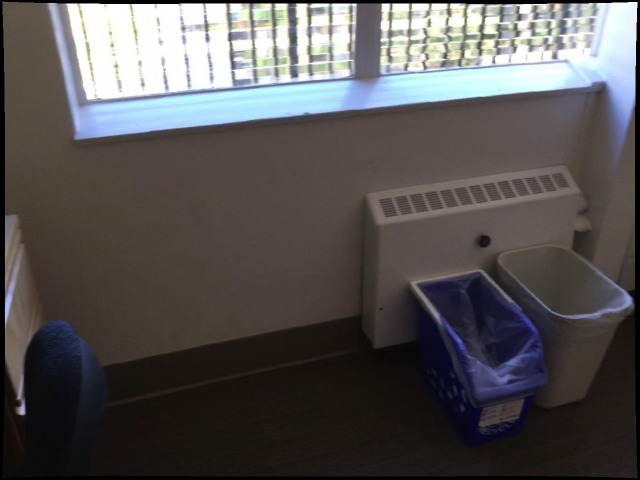} &
            \includegraphics[width=0.134\textwidth]{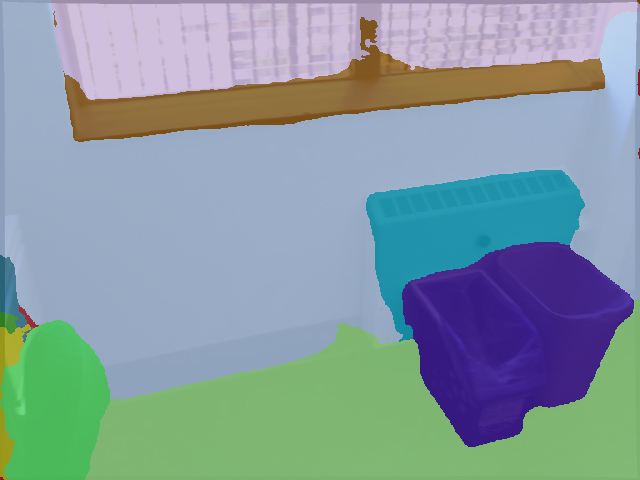} &
            \includegraphics[width=0.134\textwidth]{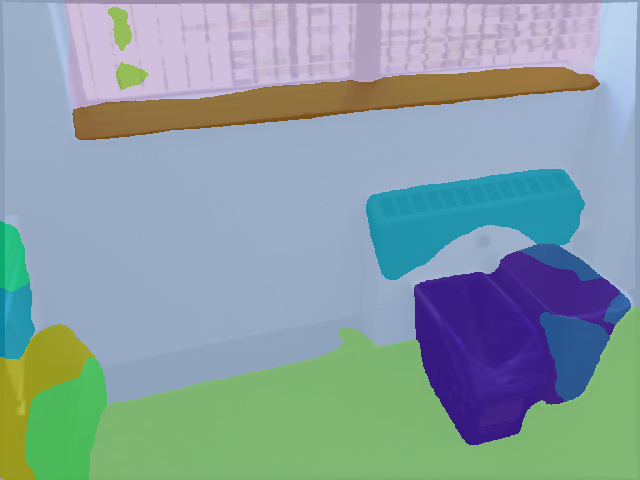} &
            \includegraphics[width=0.134\textwidth]{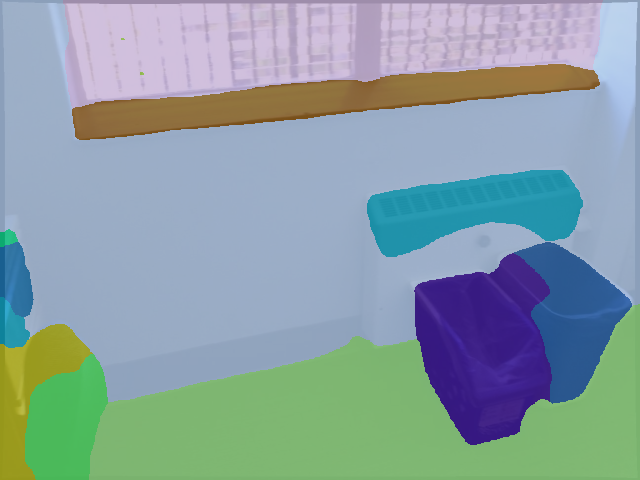} &
            \includegraphics[width=0.134\textwidth]{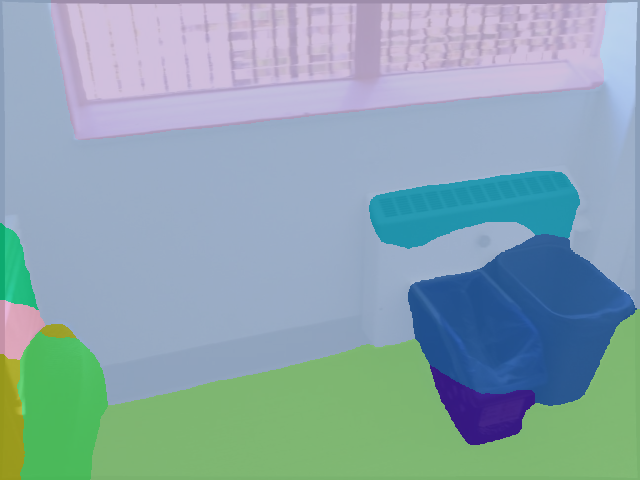} &
            \includegraphics[width=0.134\textwidth]{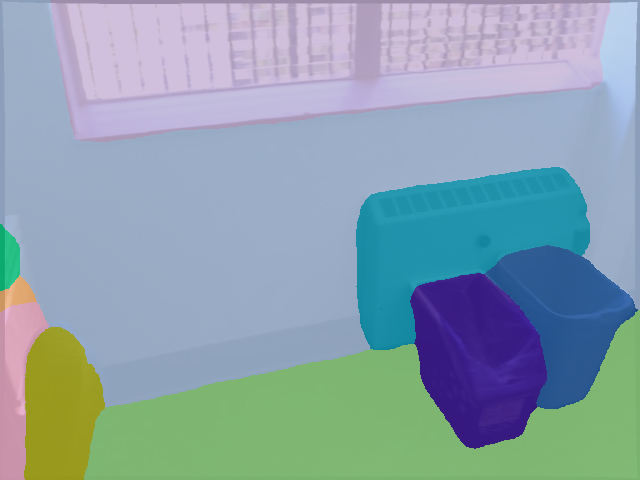} &
            \includegraphics[width=0.134\textwidth]{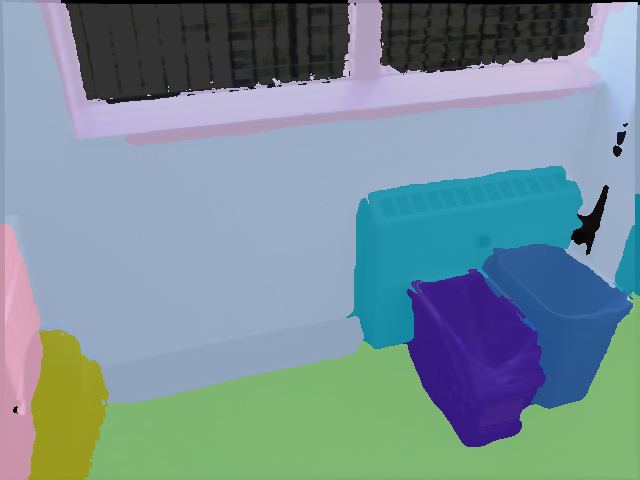} \\
            \includegraphics[width=0.134\textwidth]{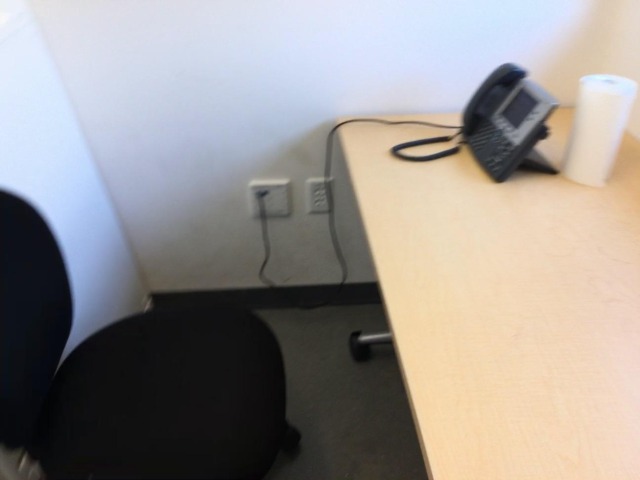} &
            \includegraphics[width=0.134\textwidth]{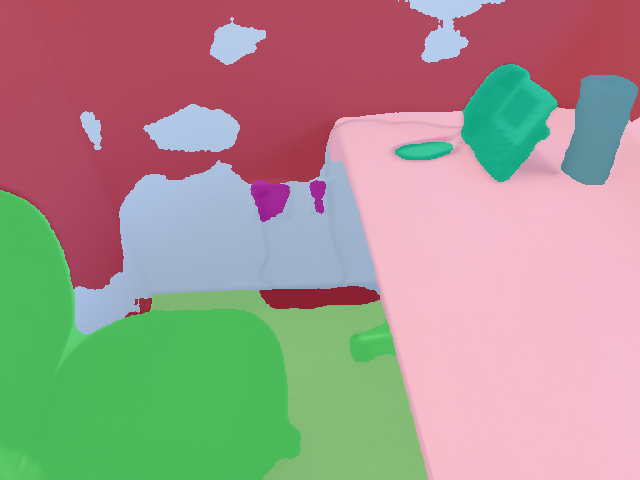} &
            \includegraphics[width=0.134\textwidth]{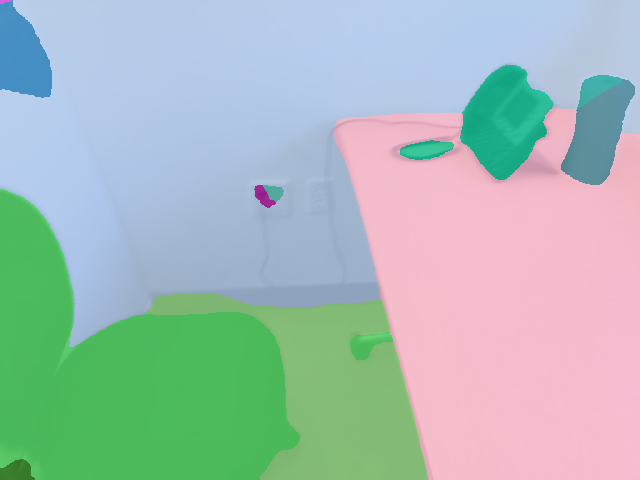} &
            \includegraphics[width=0.134\textwidth]{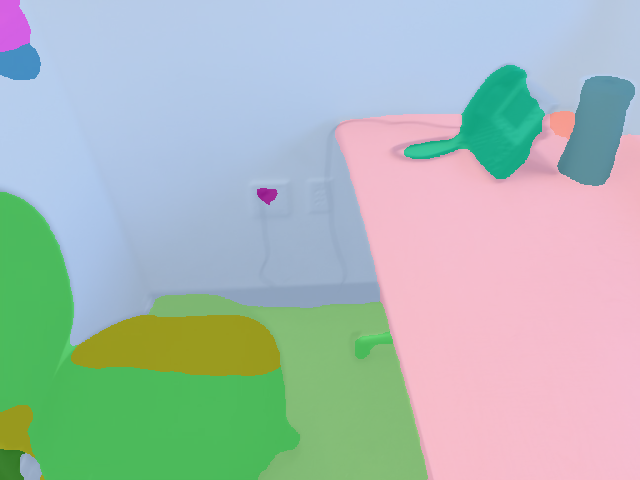} &
            \includegraphics[width=0.134\textwidth]{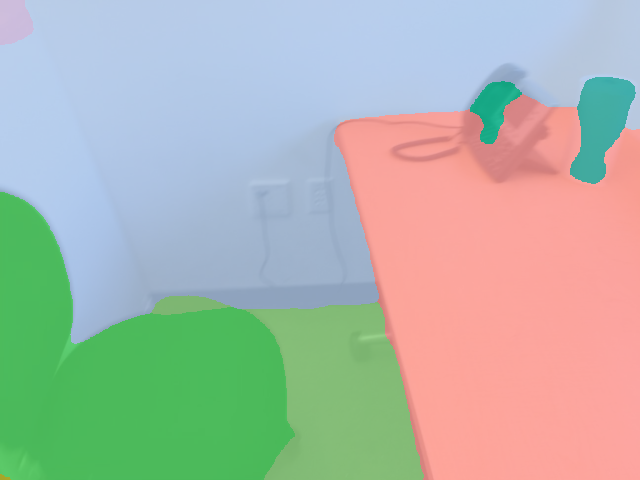} &
            \includegraphics[width=0.134\textwidth]{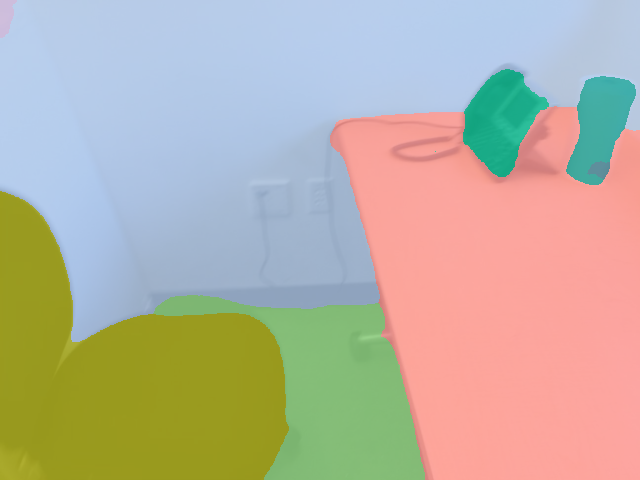} &
            \includegraphics[width=0.134\textwidth]{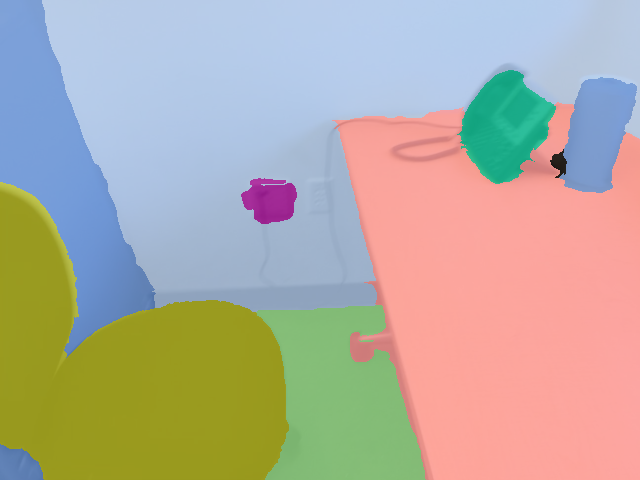} \\
            \includegraphics[width=0.134\textwidth]{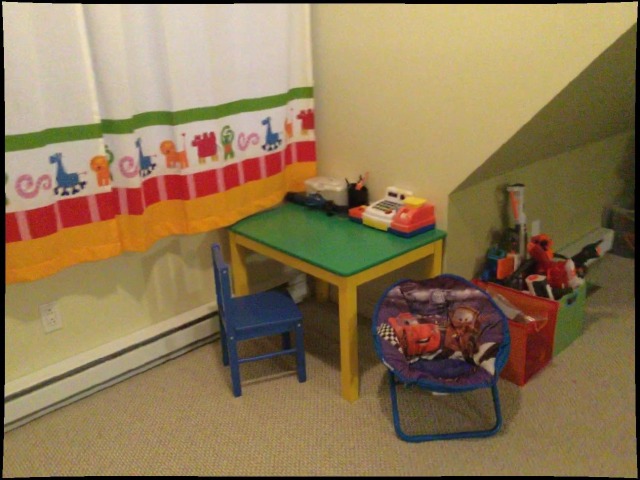} &
            \includegraphics[width=0.134\textwidth]{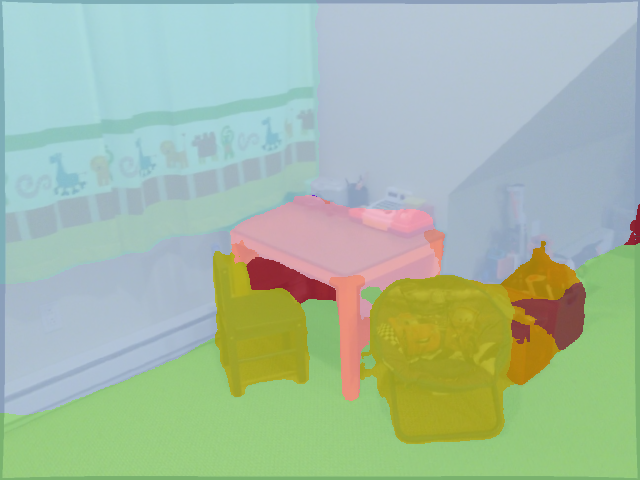} &
            \includegraphics[width=0.134\textwidth]{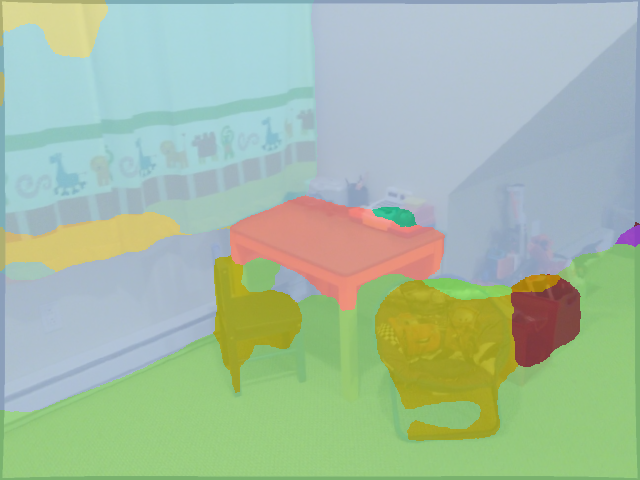} &
            \includegraphics[width=0.134\textwidth]{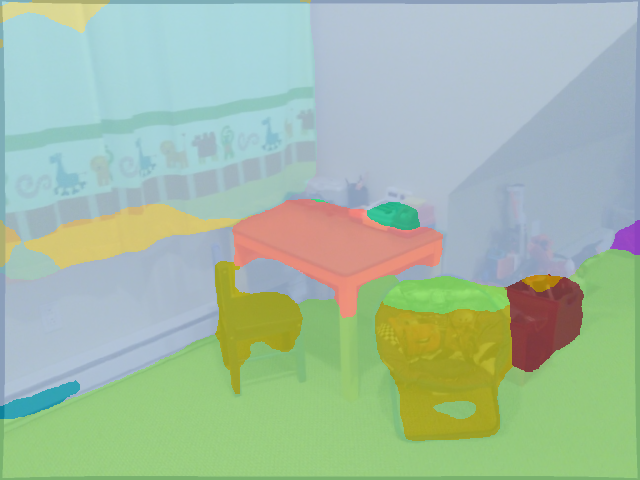} &
            \includegraphics[width=0.134\textwidth]{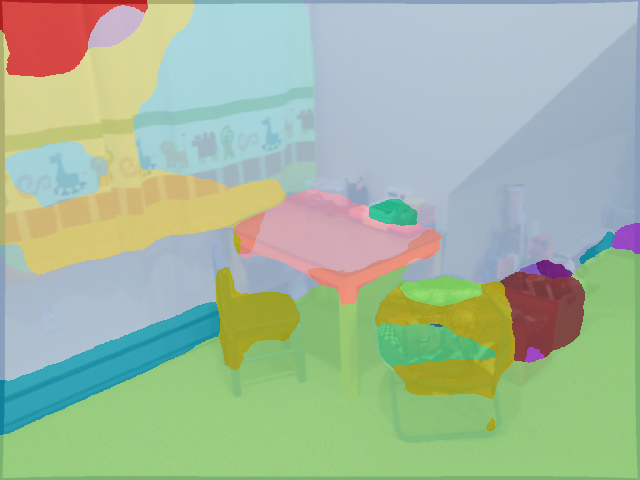} &
            \includegraphics[width=0.134\textwidth]{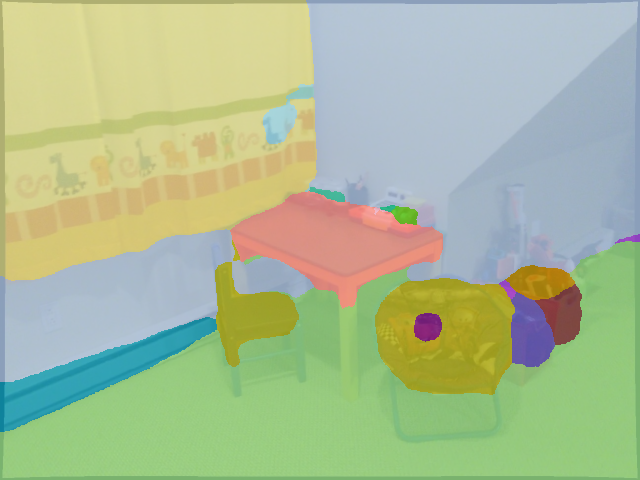} &
            \includegraphics[width=0.134\textwidth]{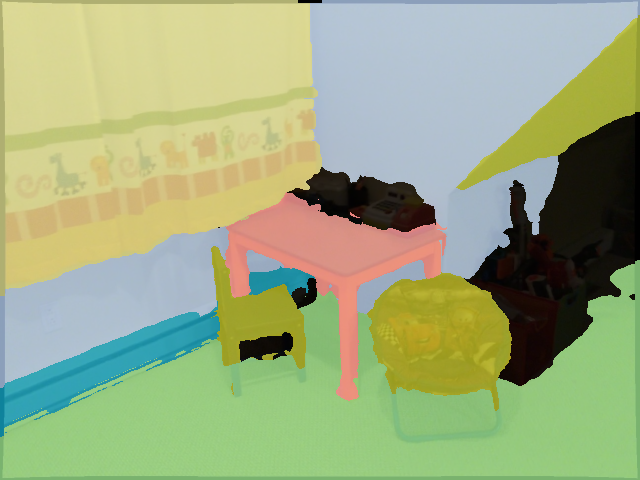} \\
            \includegraphics[width=0.134\textwidth]{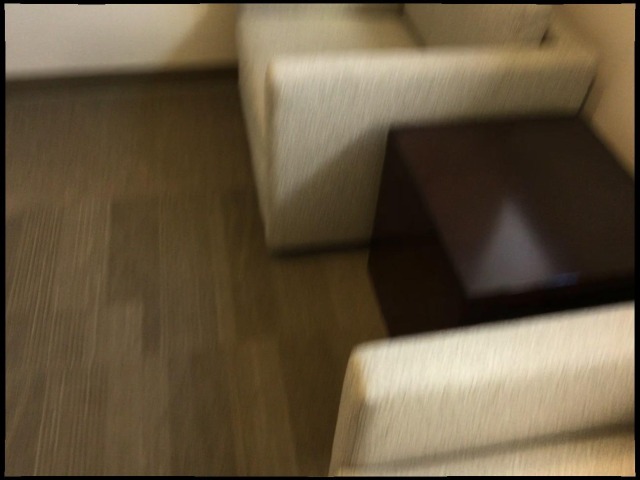} &
            \includegraphics[width=0.134\textwidth]{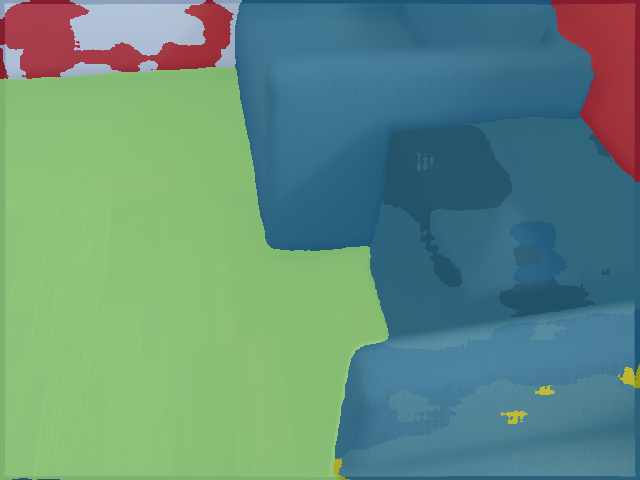} &
            \includegraphics[width=0.134\textwidth]{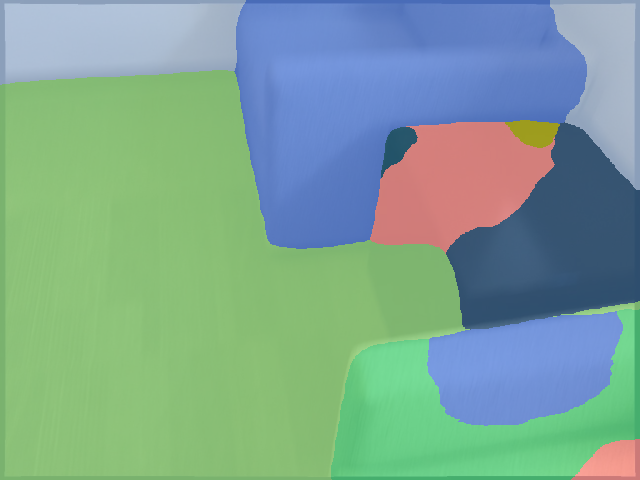} &
            \includegraphics[width=0.134\textwidth]{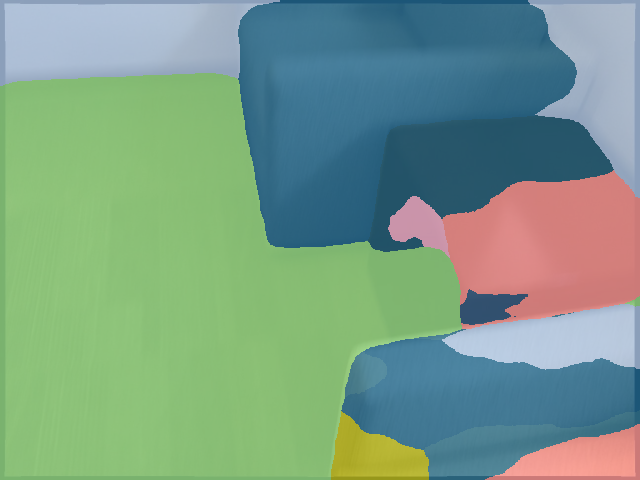} &
            \includegraphics[width=0.134\textwidth]{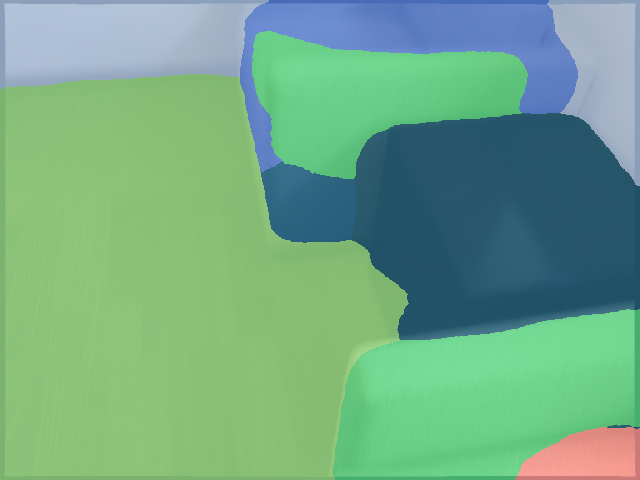} &
            \includegraphics[width=0.134\textwidth]{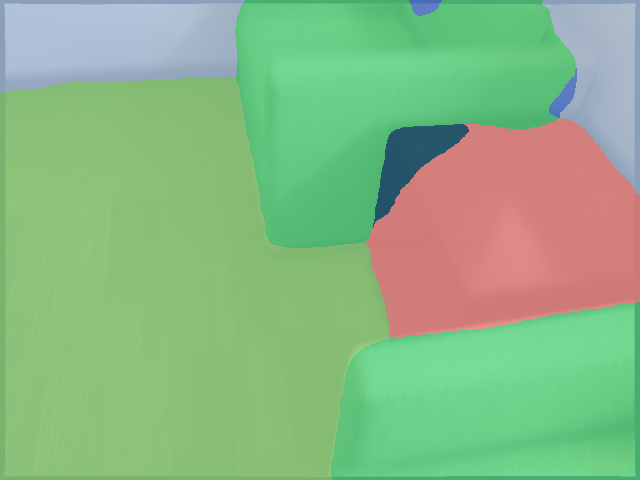} &
            \includegraphics[width=0.134\textwidth]{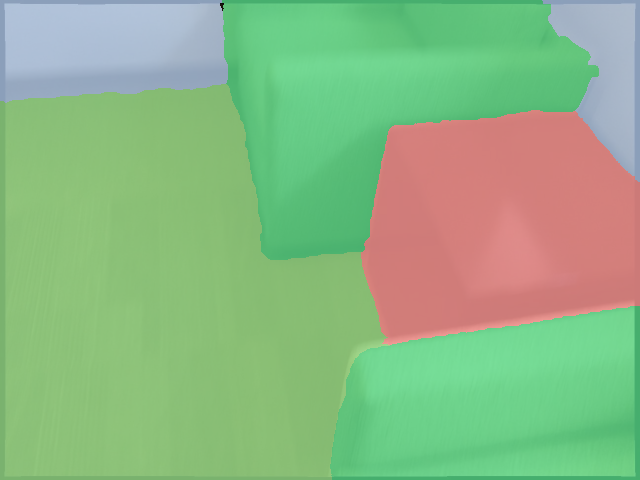} \\
            \includegraphics[width=0.134\textwidth]{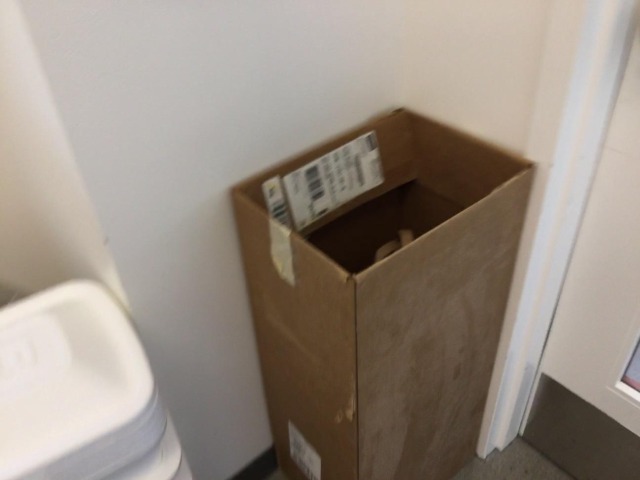} &
            \includegraphics[width=0.134\textwidth]{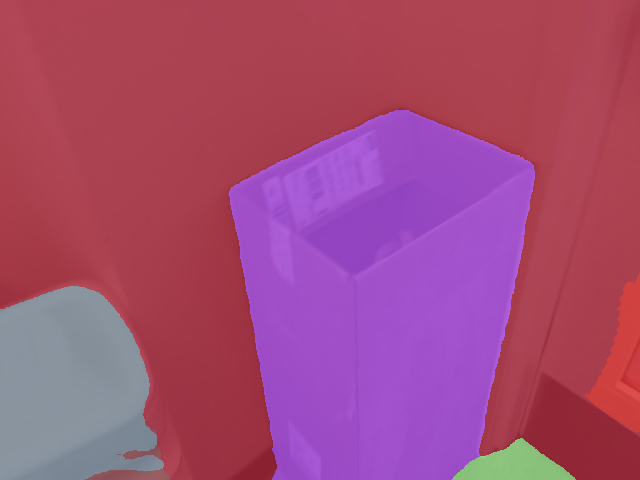} &
            \includegraphics[width=0.134\textwidth]{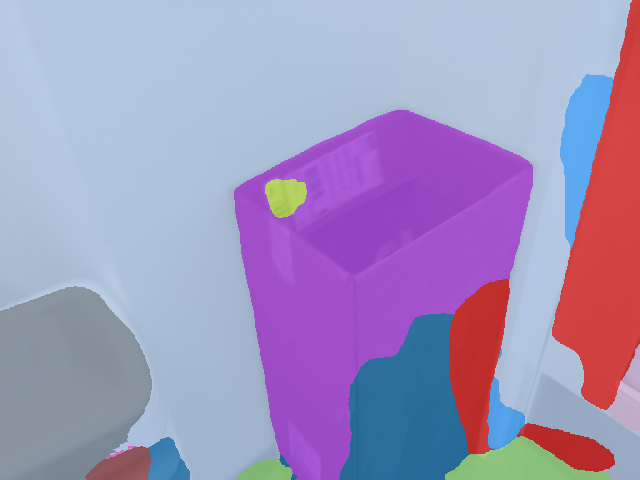} &
            \includegraphics[width=0.134\textwidth]{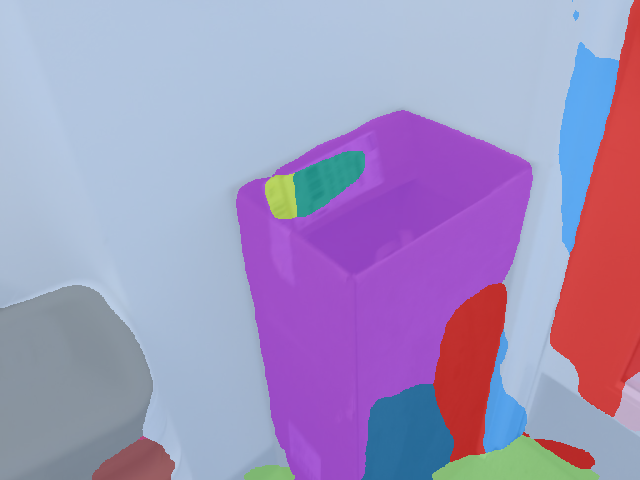} &
            \includegraphics[width=0.134\textwidth]{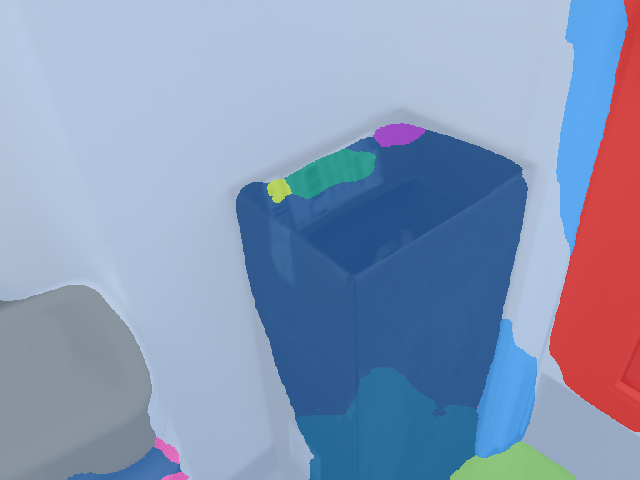} &
            \includegraphics[width=0.134\textwidth]{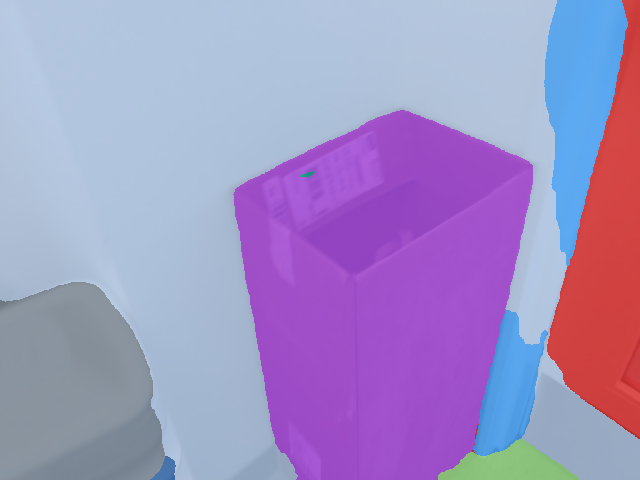} &
            \includegraphics[width=0.134\textwidth]{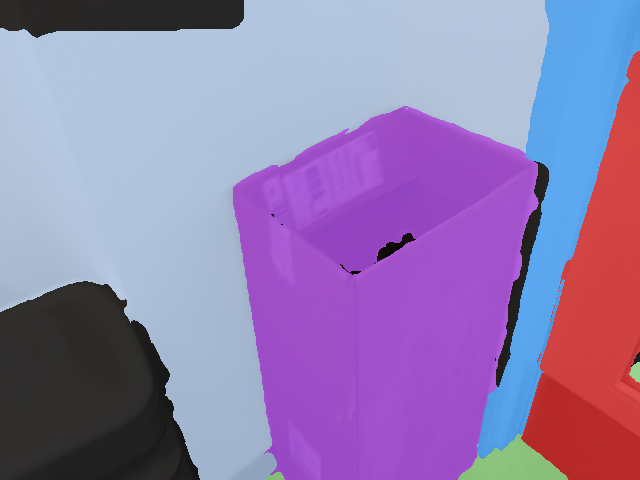} \\
        \end{tabular} \\
    \end{tabular}
    \\[3pt]
    {\scriptsize
    \scannetclasswall\hspace{4pt}
    \scannetclassfloor\hspace{4pt}
    \scannetclasstable\hspace{4pt}
    \scannetclassdesk\hspace{4pt}
    \scannetclasschair\hspace{4pt}
    \scannetclassshelf\hspace{4pt}
    \scannetclasscart\hspace{4pt}
    \scannetclassbox\hspace{4pt}
    \scannetclassofficechair\hspace{4pt}
    \scannetclasswindow\hspace{4pt}
    \scannetclasstoilet\hspace{4pt}
    \scannetclassclosetwall\hspace{4pt}
    \scannetclassarmchair\hspace{4pt}
    \scannetclasscurtain\hspace{4pt}
    \scannetclassshowercurtain\hspace{4pt}
    \scannetclasscabinet\hspace{4pt}
    \scannetclassbathroomvanity\hspace{4pt}
    \scannetclassbathtub\hspace{4pt}
    \scannetclassradiator\hspace{4pt}
    \scannetclasssofachair\hspace{4pt}
    \scannetclasssink\hspace{4pt}
    \scannetclassdoor\hspace{4pt}
    \scannetclasstrashcan\hspace{4pt}
    \scannetclassdiningtable
    }
    \caption{\textbf{Qualitative results.} Predictions of CAT-Seg and SED on ScanNet frames from validation environments using different methods.}
    \label{fig:qualitative_scannet}
\end{figure*}

\begin{figure*}[t]
    \centering
    \setlength{\tabcolsep}{0.5pt}
    \renewcommand{\arraystretch}{0.5}
    \begin{tabular}{@{}c@{\hspace{2pt}}c@{}}
        & \begin{tabular}{ccccccc}
            \makebox[0.134\textwidth]{\footnotesize RGB} & \makebox[0.134\textwidth]{\footnotesize Zero-shot} & \makebox[0.134\textwidth]{\footnotesize Uniform oracle~\cite{tf_model_merging}} & \makebox[0.134\textwidth]{\footnotesize Uniform full~\cite{tf_model_merging}} & \makebox[0.134\textwidth]{\footnotesize SemLA~\cite{semla}} & \makebox[0.134\textwidth]{\footnotesize \textbf{NEMO (ours)}} & \makebox[0.134\textwidth]{\footnotesize Ground truth} \\
        \end{tabular} \\[2pt]
        \rotatebox[origin=c]{90}{\footnotesize CAT-Seg} & \begin{tabular}{ccccccc}
            \includegraphics[width=0.134\textwidth]{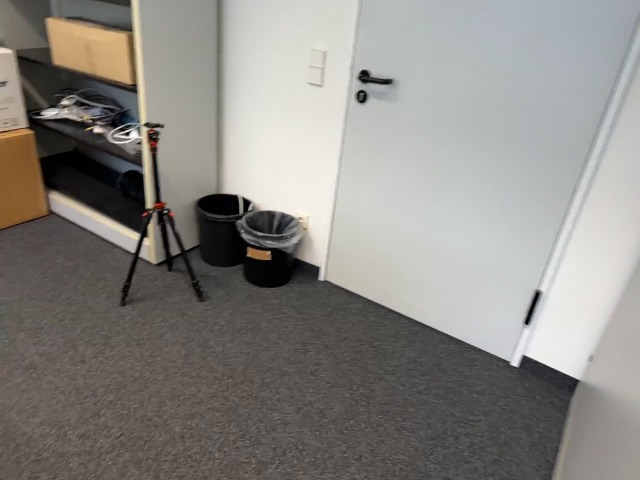} &
            \includegraphics[width=0.134\textwidth]{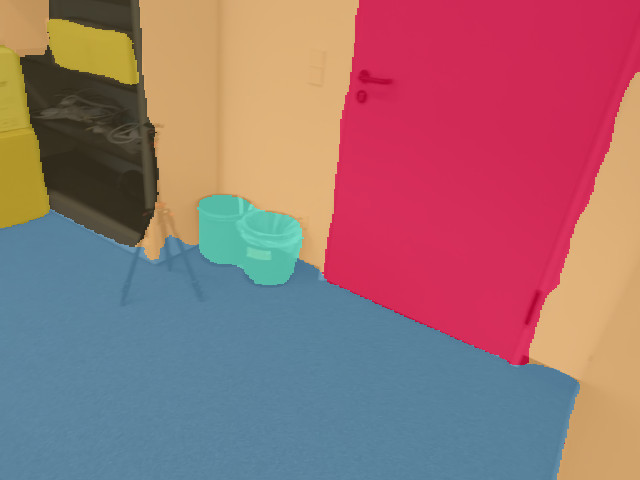} &
            \includegraphics[width=0.134\textwidth]{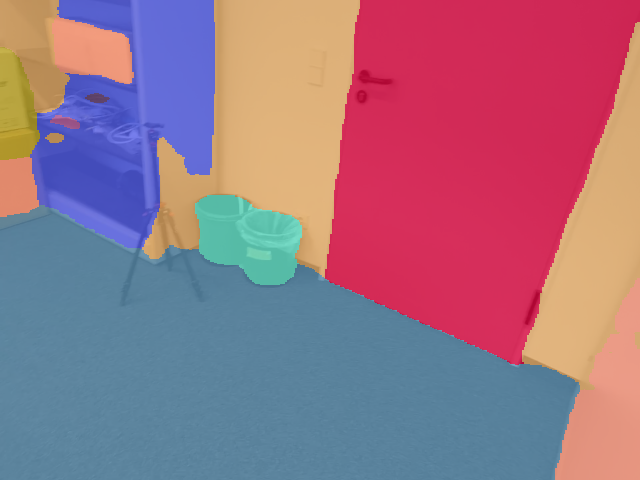} &
            \includegraphics[width=0.134\textwidth]{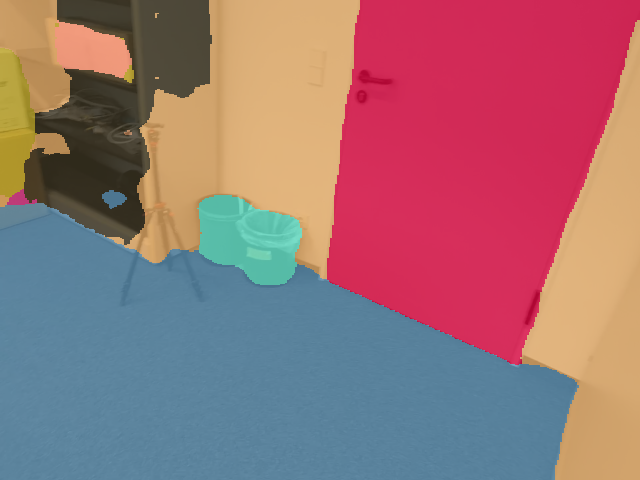} &
            \includegraphics[width=0.134\textwidth]{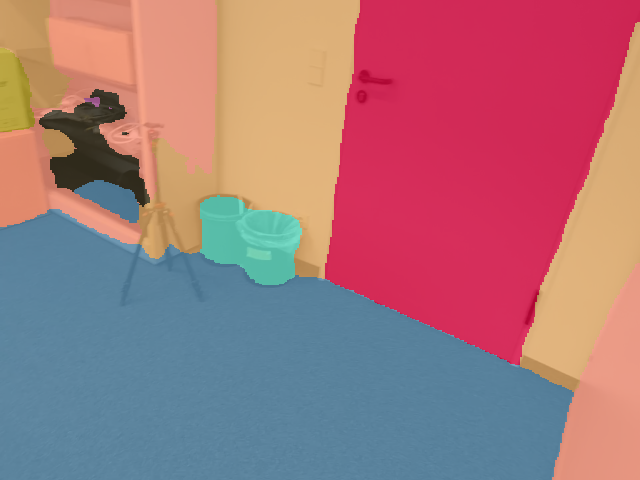} &
            \includegraphics[width=0.134\textwidth]{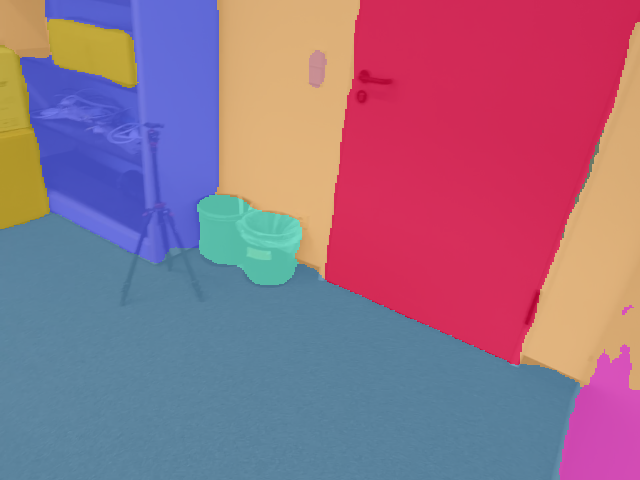} &
            \includegraphics[width=0.134\textwidth]{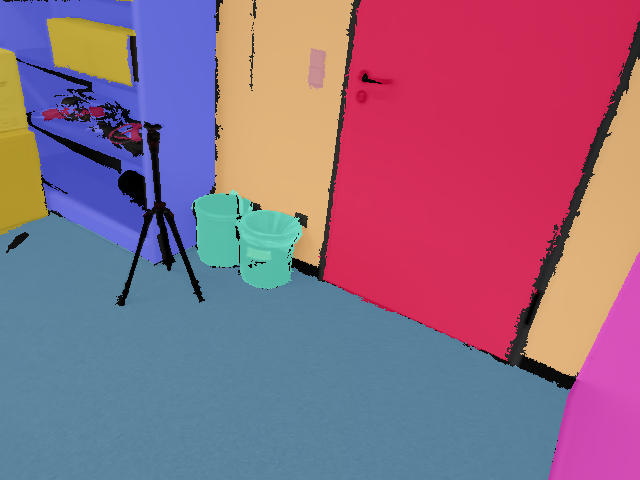} \\
            \includegraphics[width=0.134\textwidth]{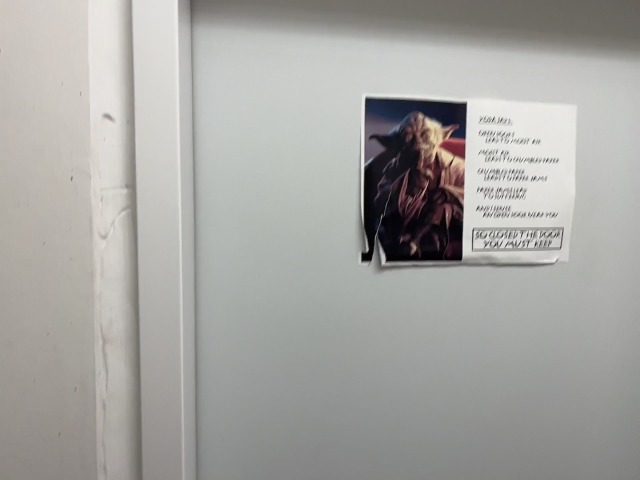} &
            \includegraphics[width=0.134\textwidth]{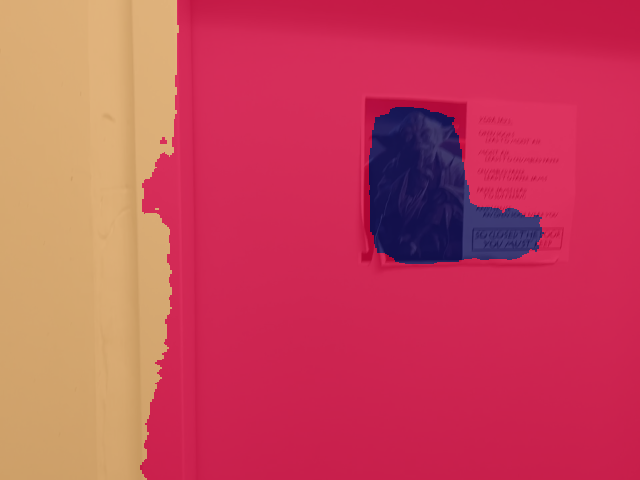} &
            \includegraphics[width=0.134\textwidth]{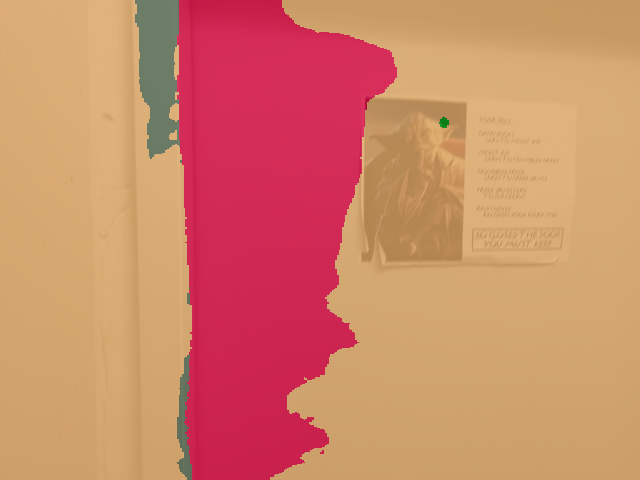} &
            \includegraphics[width=0.134\textwidth]{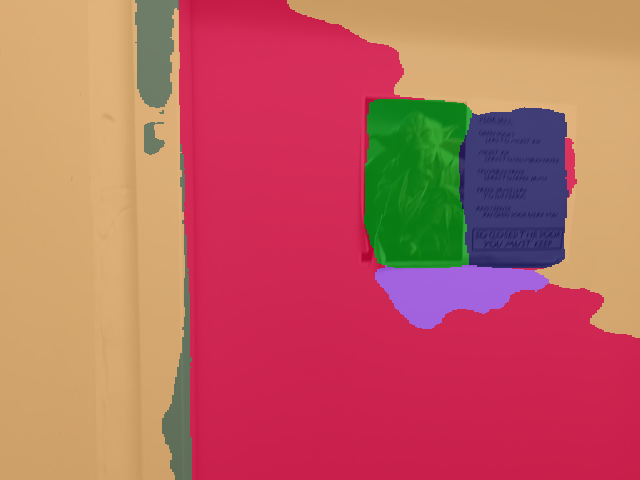} &
            \includegraphics[width=0.134\textwidth]{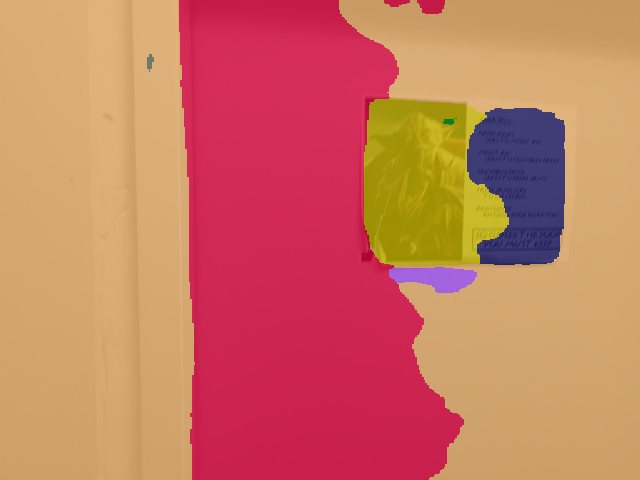} &
            \includegraphics[width=0.134\textwidth]{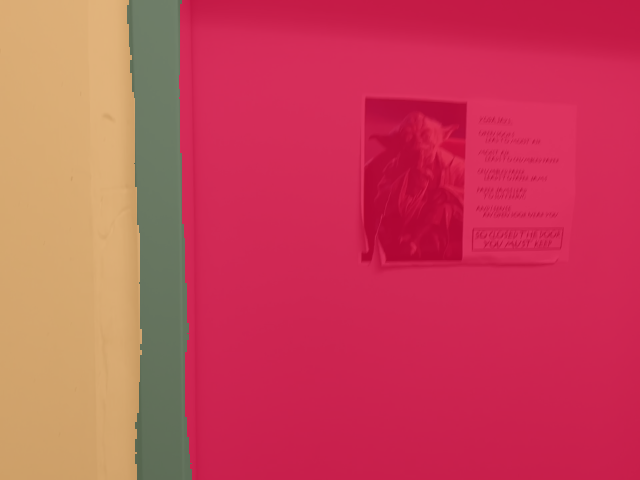} &
            \includegraphics[width=0.134\textwidth]{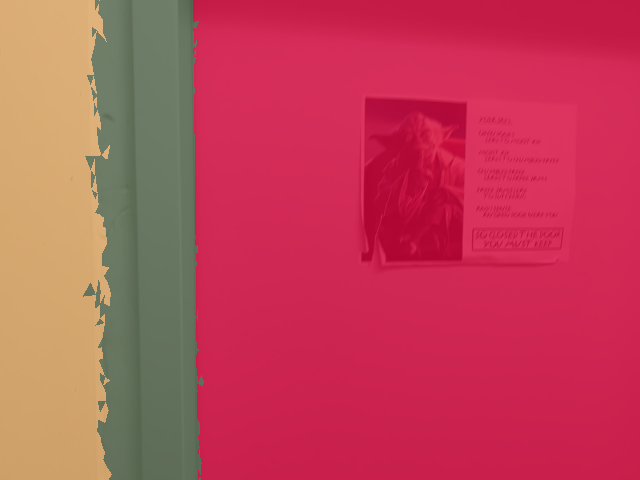} \\
            \includegraphics[width=0.134\textwidth]{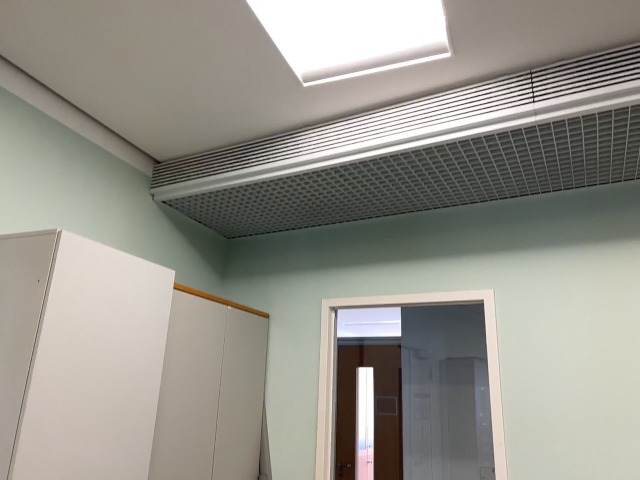} &
            \includegraphics[width=0.134\textwidth]{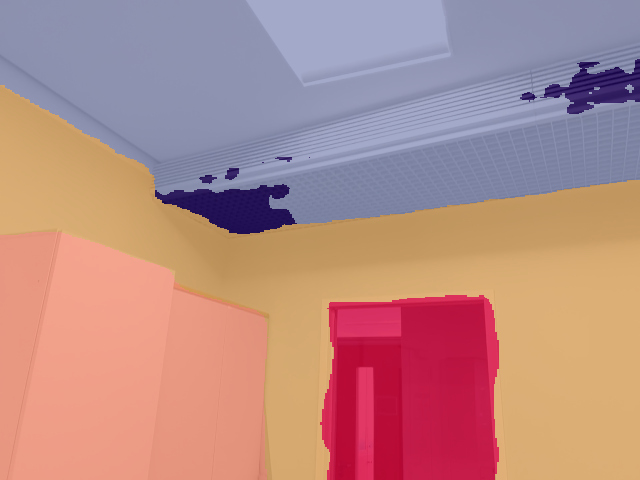} &
            \includegraphics[width=0.134\textwidth]{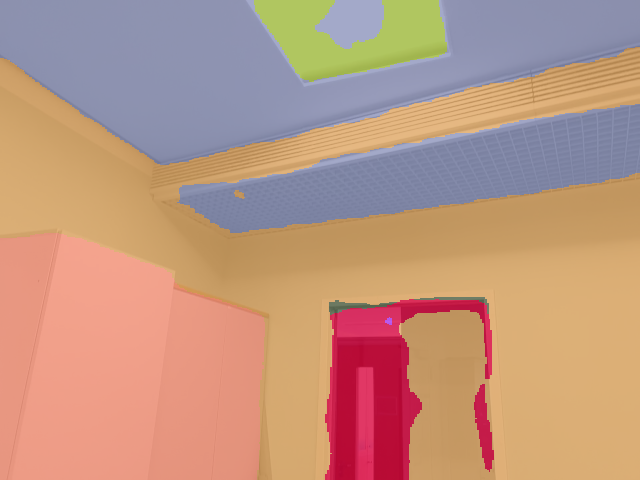} &
            \includegraphics[width=0.134\textwidth]{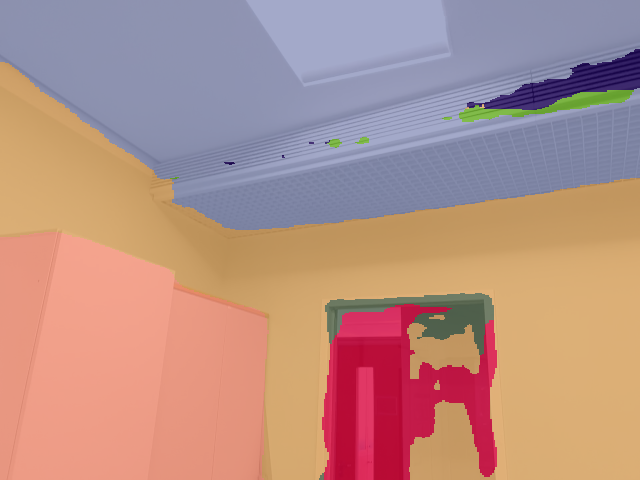} &
            \includegraphics[width=0.134\textwidth]{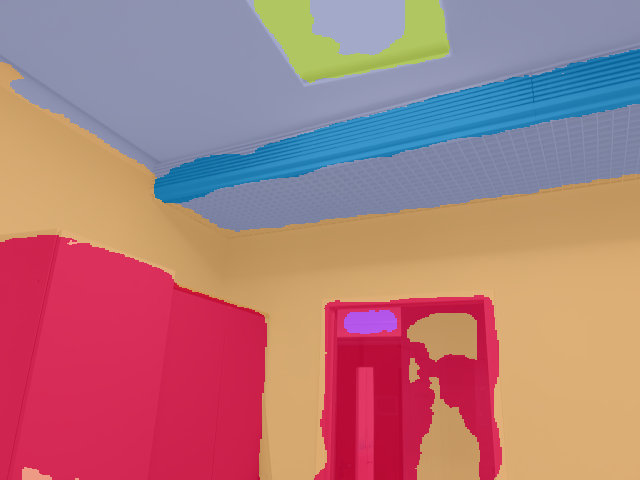} &
            \includegraphics[width=0.134\textwidth]{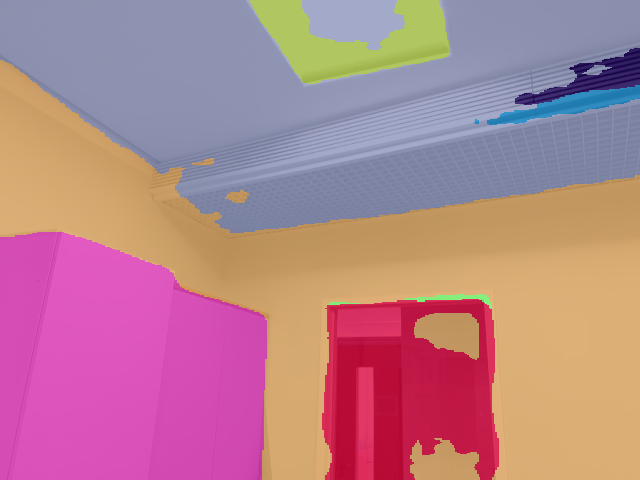} &
            \includegraphics[width=0.134\textwidth]{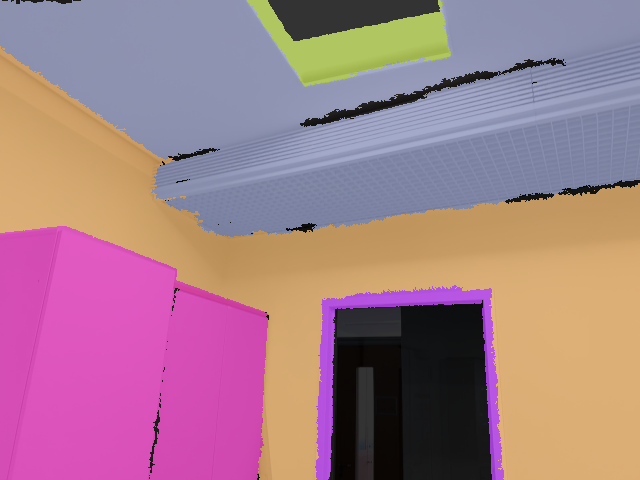} \\
            \includegraphics[width=0.134\textwidth]{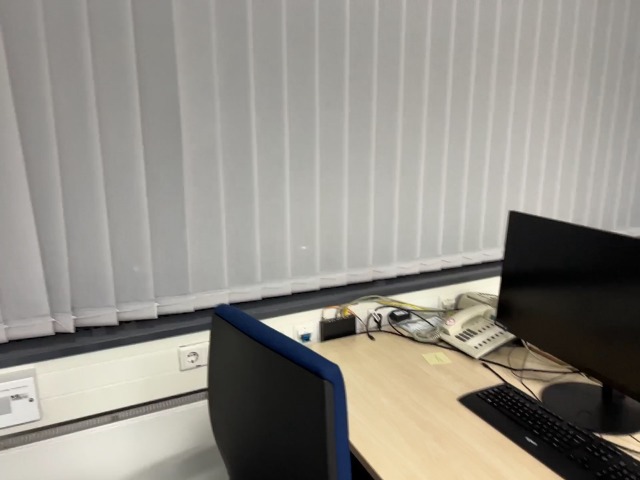} &
            \includegraphics[width=0.134\textwidth]{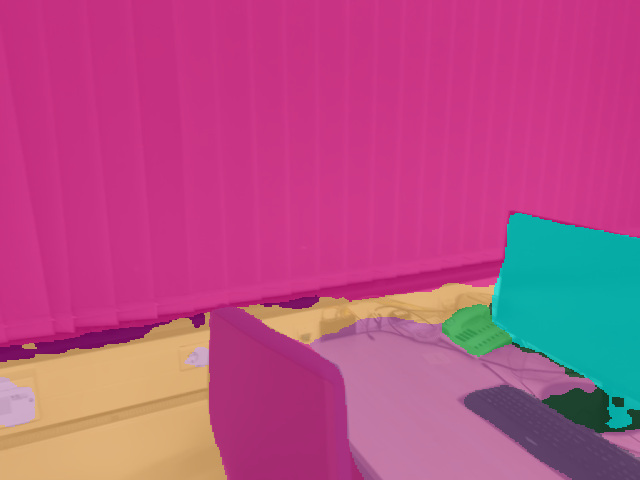} &
            \includegraphics[width=0.134\textwidth]{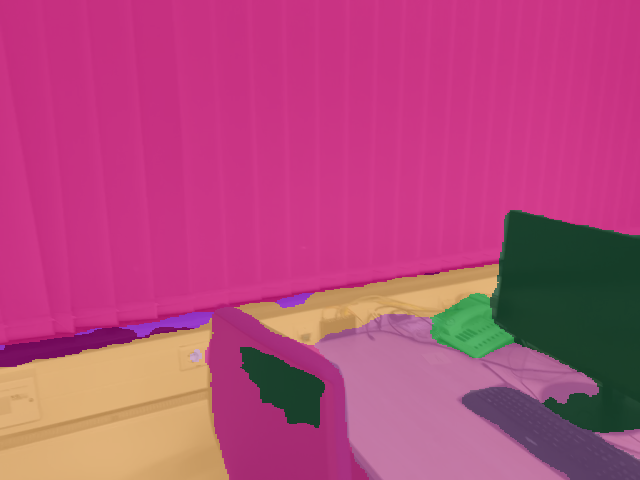} &
            \includegraphics[width=0.134\textwidth]{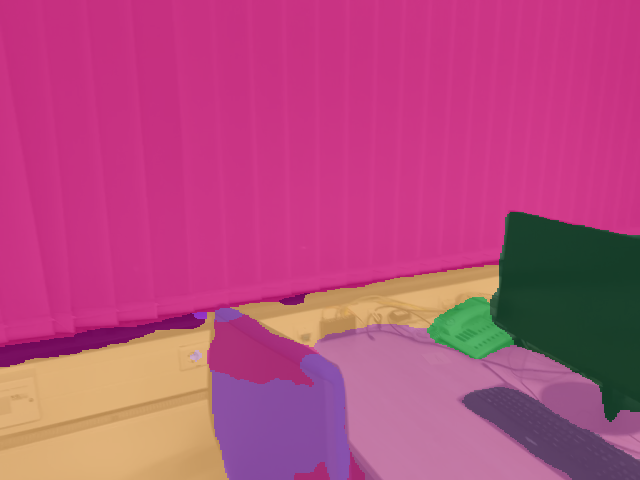} &
            \includegraphics[width=0.134\textwidth]{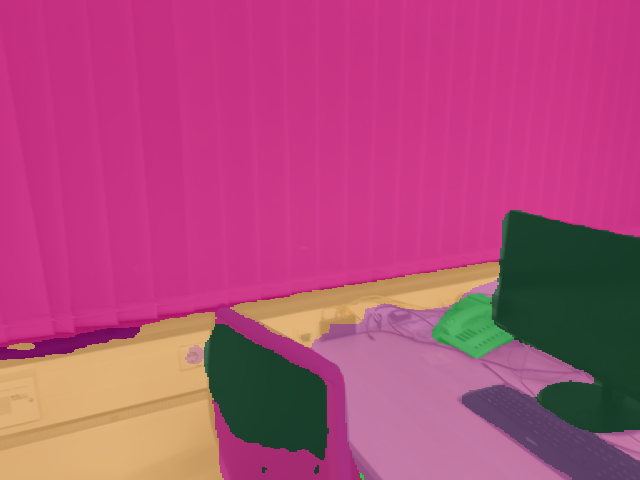} &
            \includegraphics[width=0.134\textwidth]{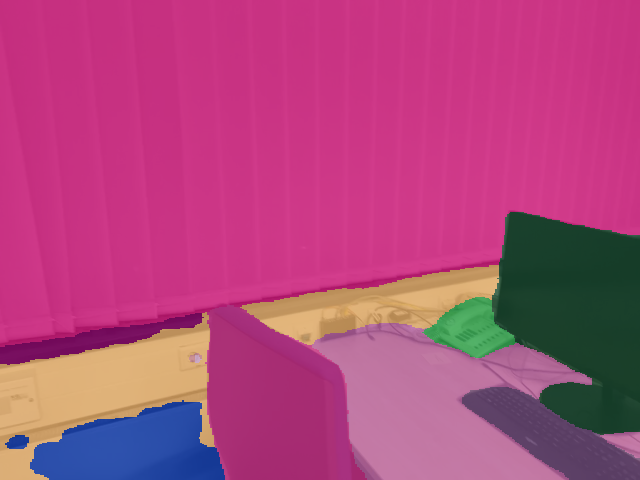} &
            \includegraphics[width=0.134\textwidth]{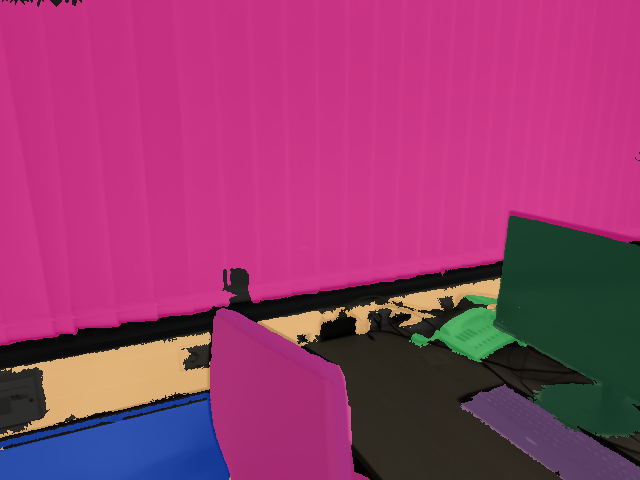} \\
            \includegraphics[width=0.134\textwidth]{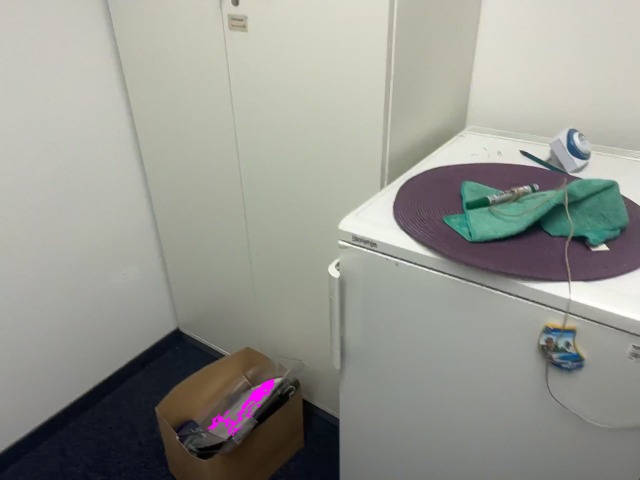} &
            \includegraphics[width=0.134\textwidth]{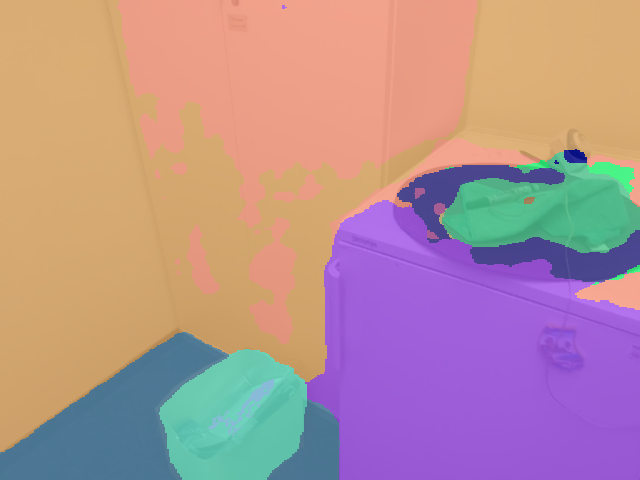} &
            \includegraphics[width=0.134\textwidth]{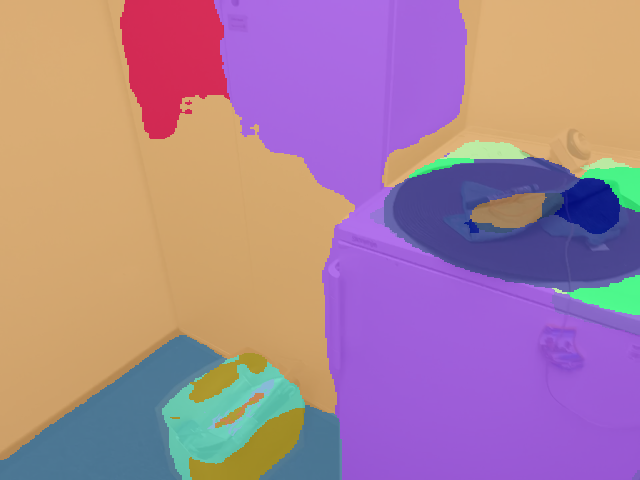} &
            \includegraphics[width=0.134\textwidth]{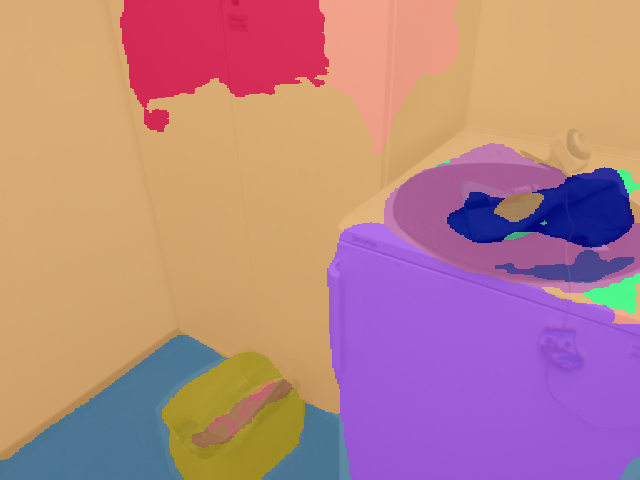} &
            \includegraphics[width=0.134\textwidth]{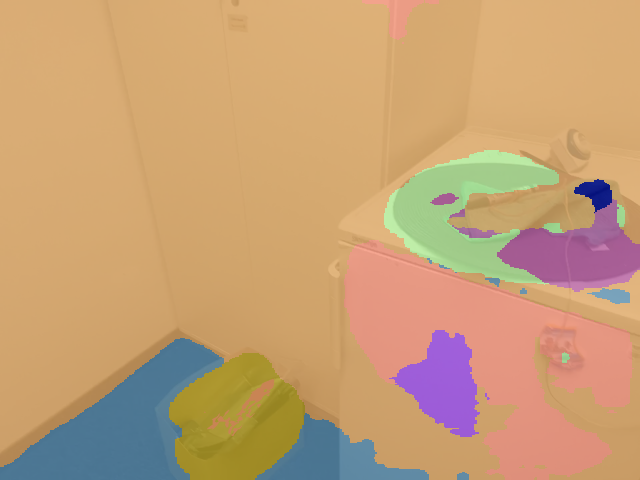} &
            \includegraphics[width=0.134\textwidth]{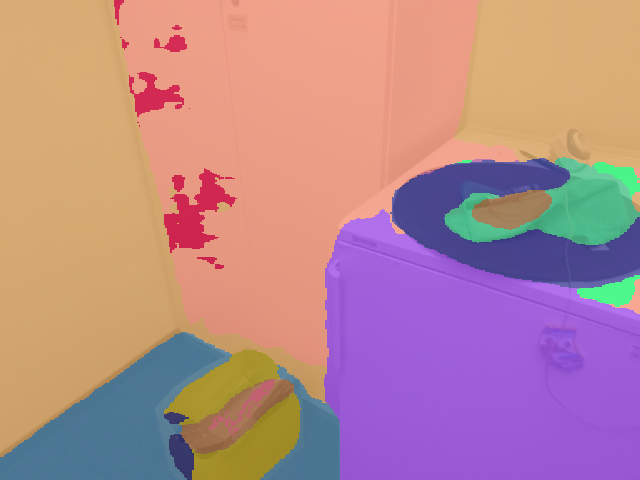} &
            \includegraphics[width=0.134\textwidth]{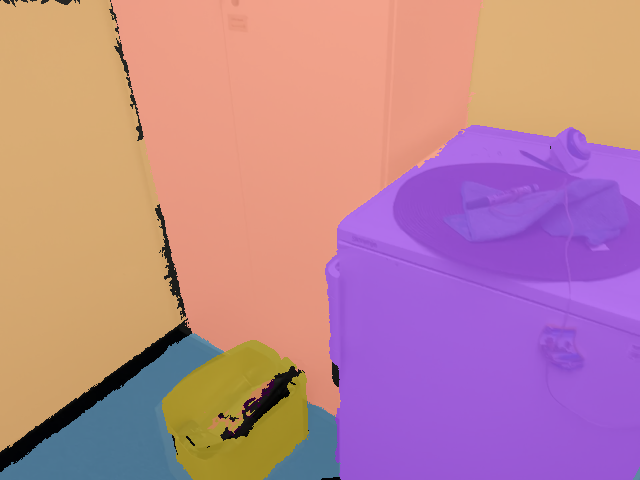} \\
        \end{tabular} \\[3pt]
        \rotatebox[origin=c]{90}{\footnotesize SED} & \begin{tabular}{ccccccc}
            \includegraphics[width=0.134\textwidth]{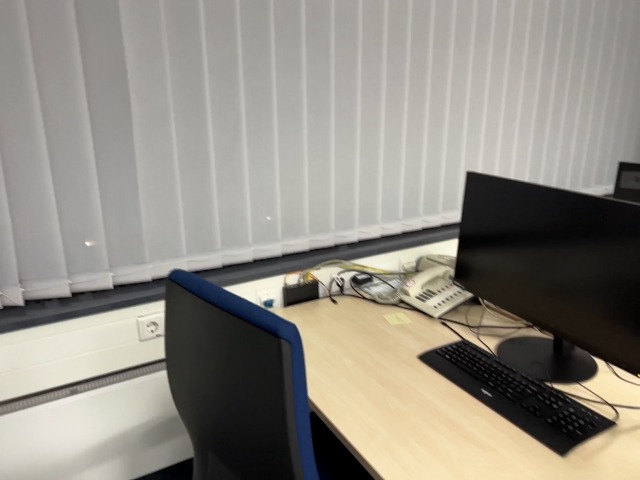} &
            \includegraphics[width=0.134\textwidth]{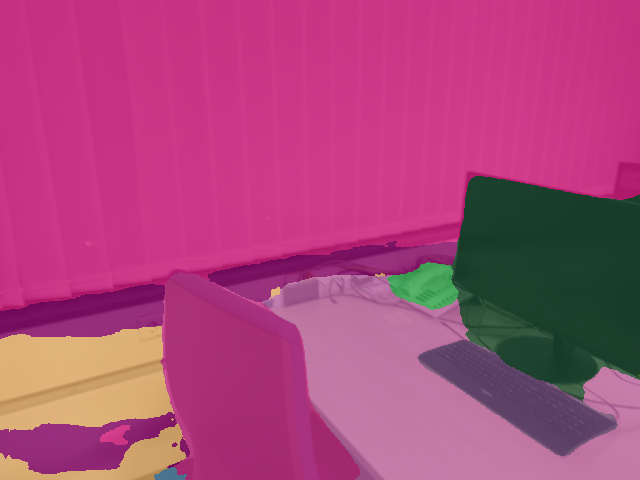} &
            \includegraphics[width=0.134\textwidth]{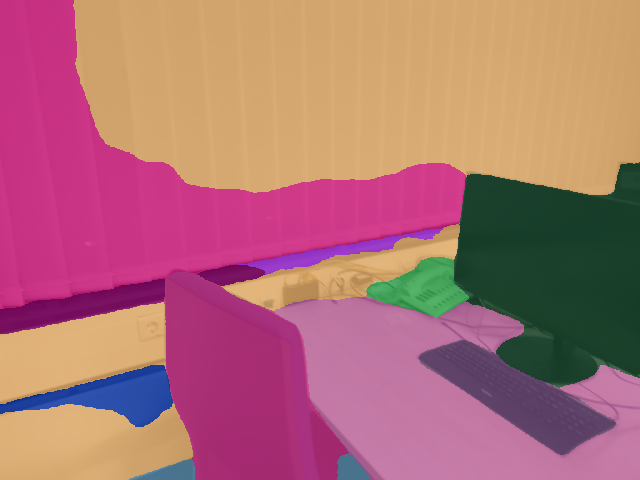} &
            \includegraphics[width=0.134\textwidth]{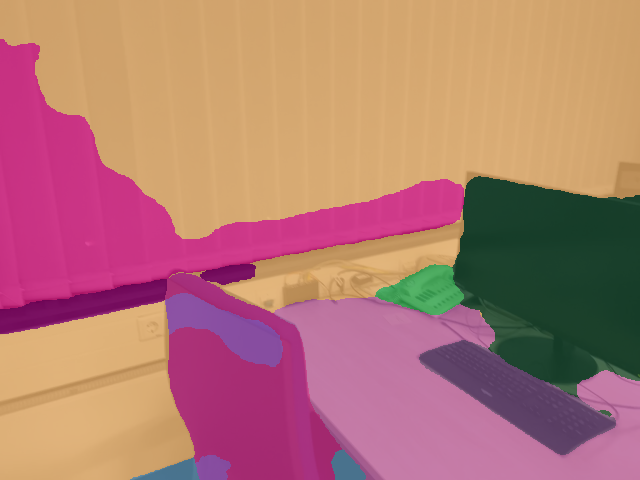} &
            \includegraphics[width=0.134\textwidth]{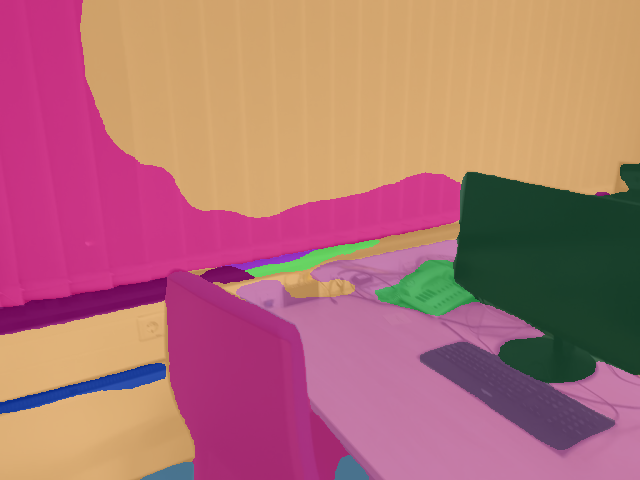} &
            \includegraphics[width=0.134\textwidth]{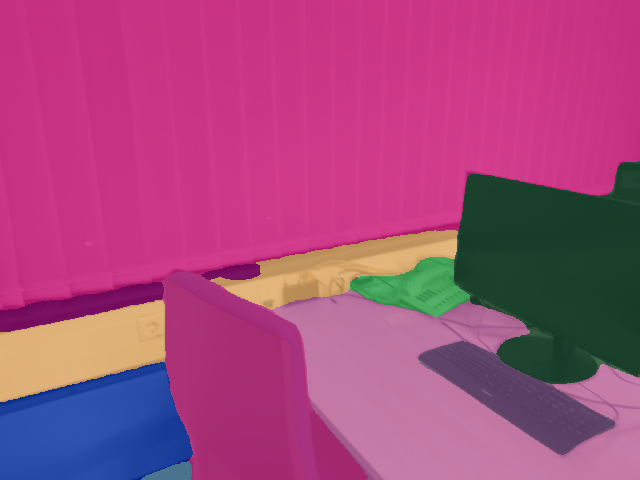} &
            \includegraphics[width=0.134\textwidth]{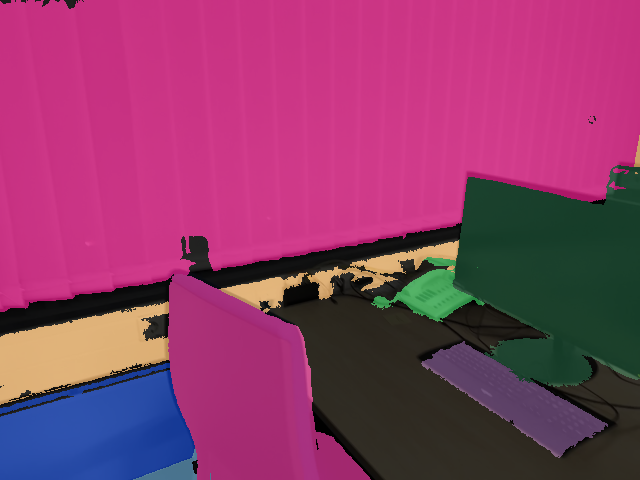} \\
            \includegraphics[width=0.134\textwidth]{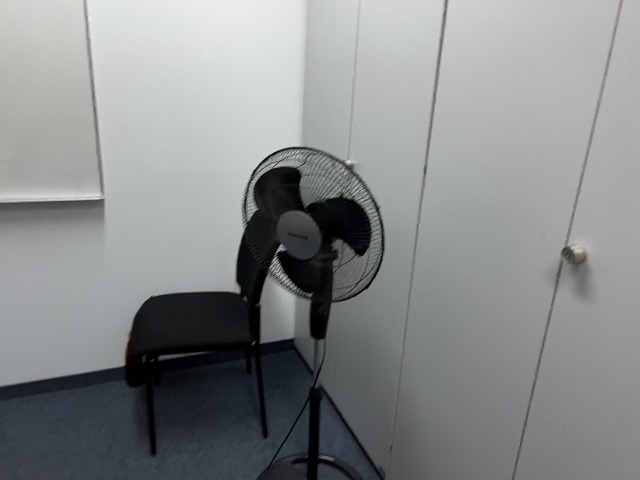} &
            \includegraphics[width=0.134\textwidth]{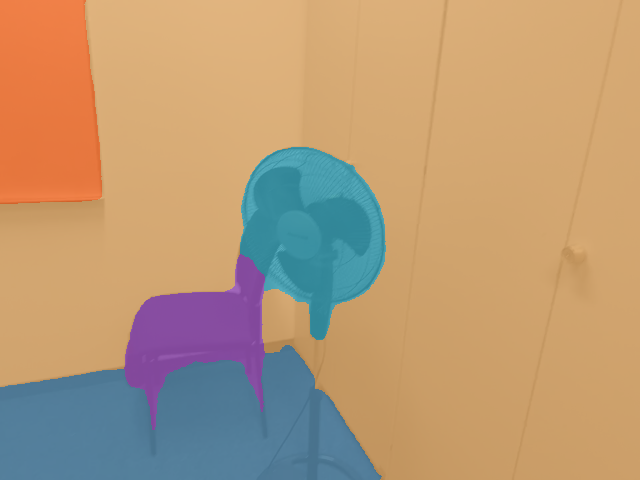} &
            \includegraphics[width=0.134\textwidth]{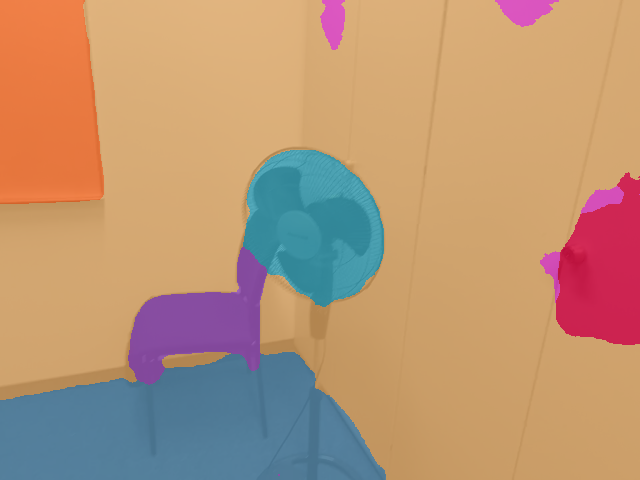} &
            \includegraphics[width=0.134\textwidth]{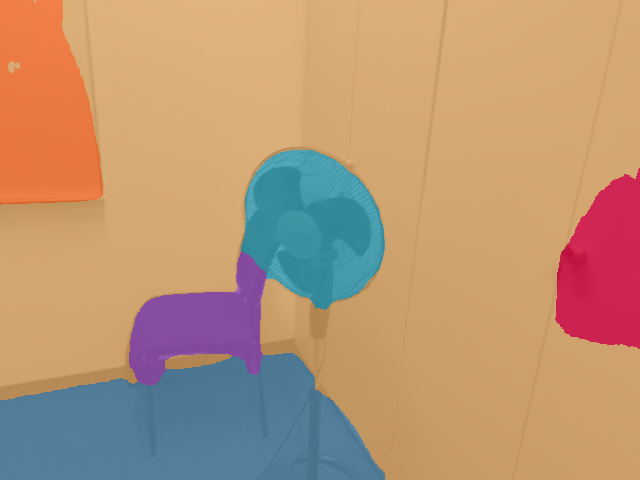} &
            \includegraphics[width=0.134\textwidth]{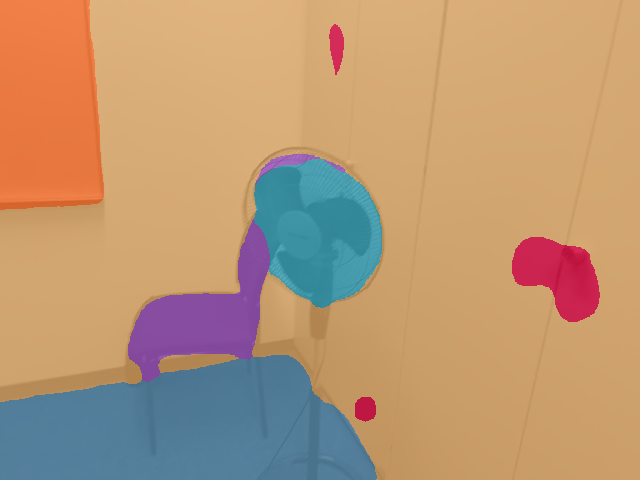} &
            \includegraphics[width=0.134\textwidth]{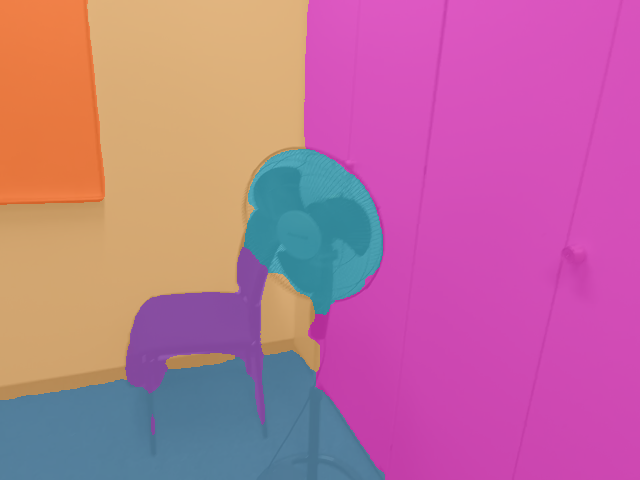} &
            \includegraphics[width=0.134\textwidth]{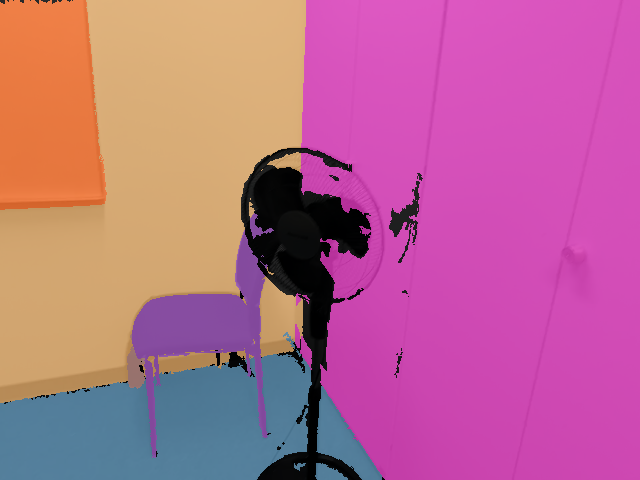} \\
            \includegraphics[width=0.134\textwidth]{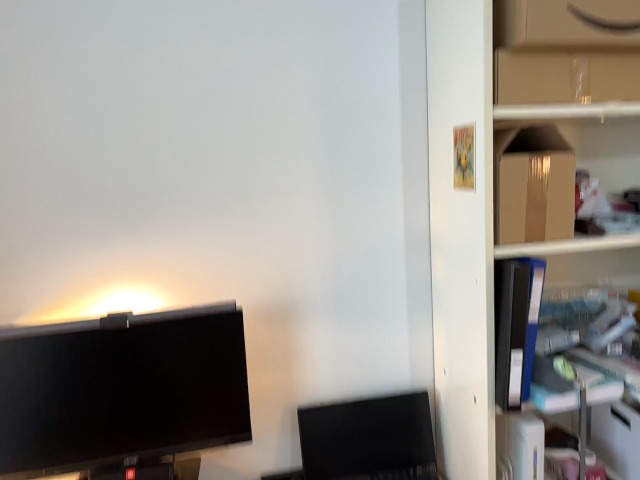} &
            \includegraphics[width=0.134\textwidth]{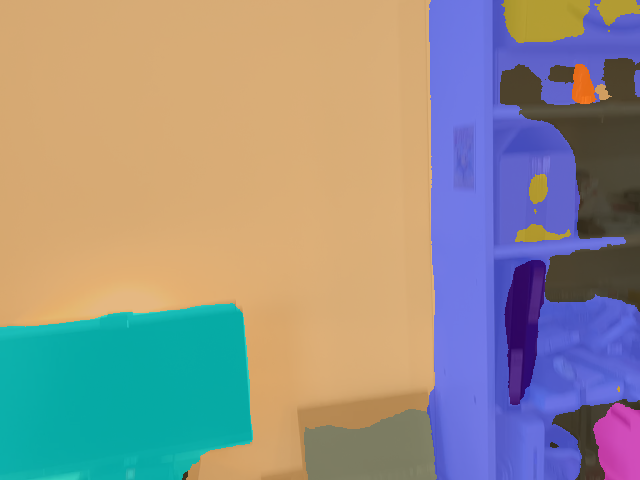} &
            \includegraphics[width=0.134\textwidth]{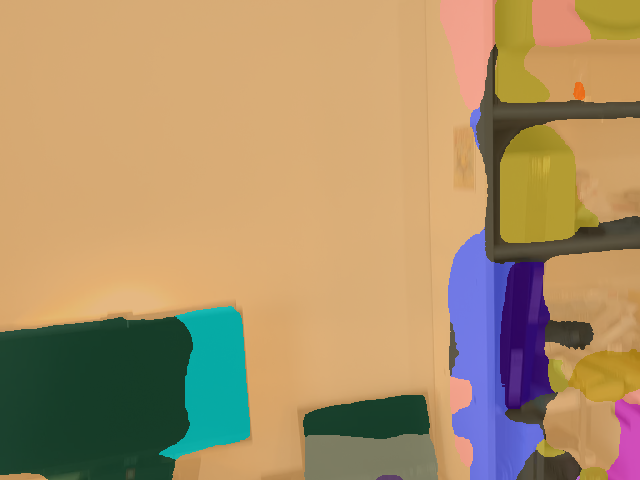} &
            \includegraphics[width=0.134\textwidth]{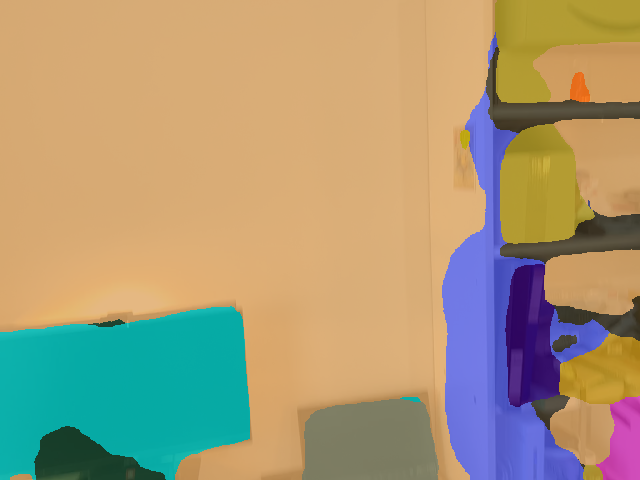} &
            \includegraphics[width=0.134\textwidth]{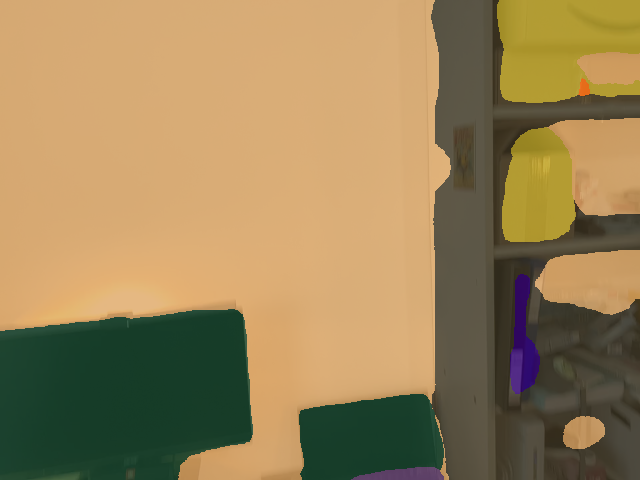} &
            \includegraphics[width=0.134\textwidth]{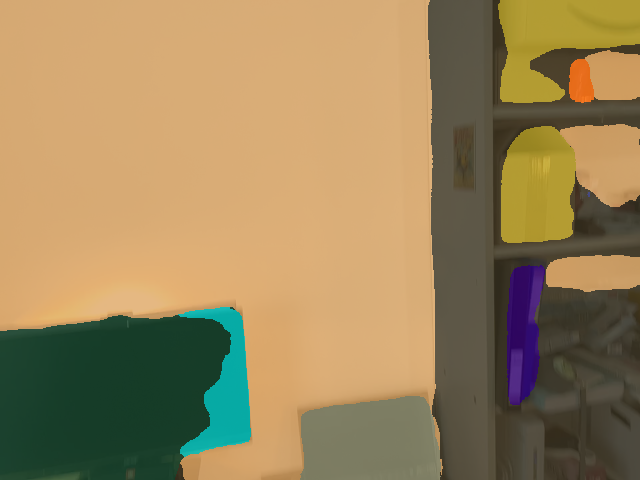} &
            \includegraphics[width=0.134\textwidth]{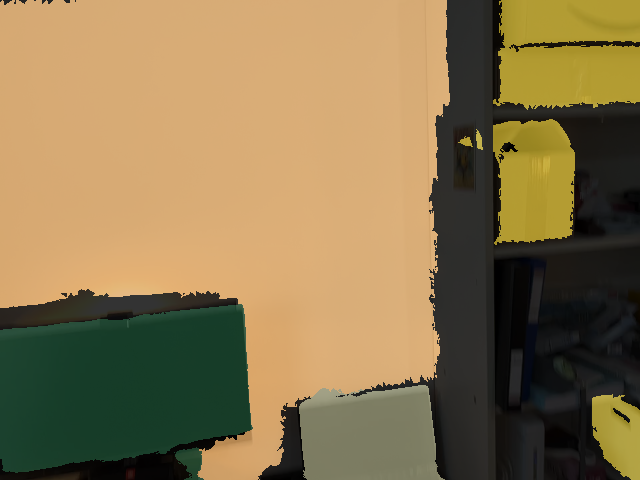} \\
            \includegraphics[width=0.134\textwidth]{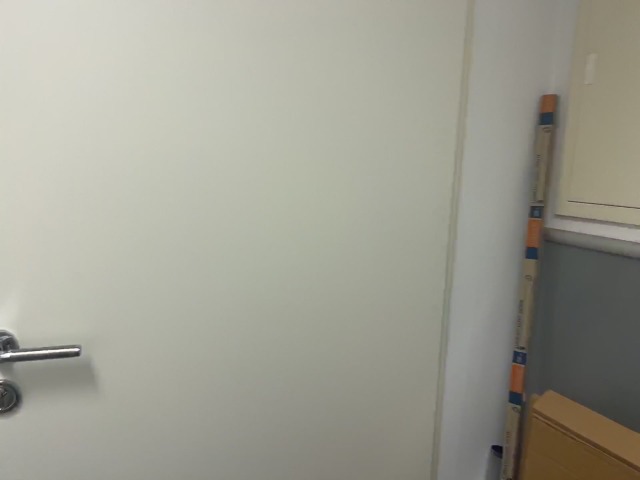} &
            \includegraphics[width=0.134\textwidth]{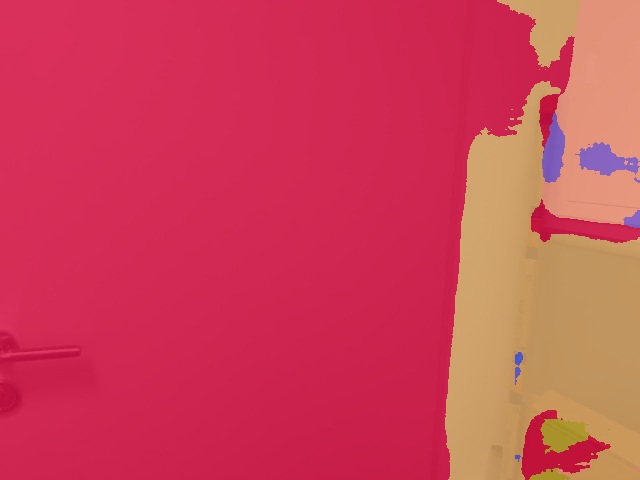} &
            \includegraphics[width=0.134\textwidth]{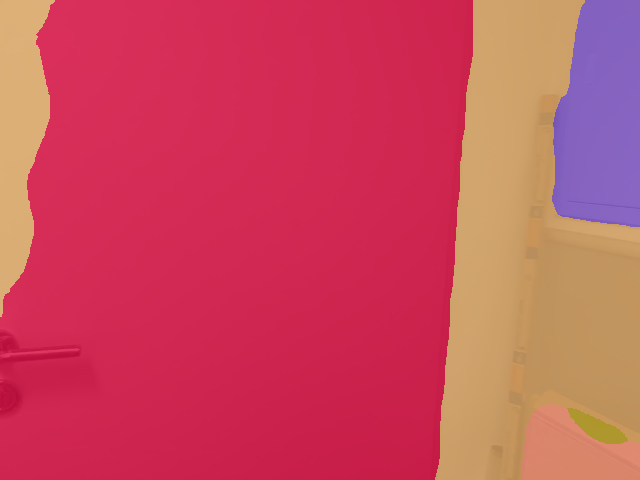} &
            \includegraphics[width=0.134\textwidth]{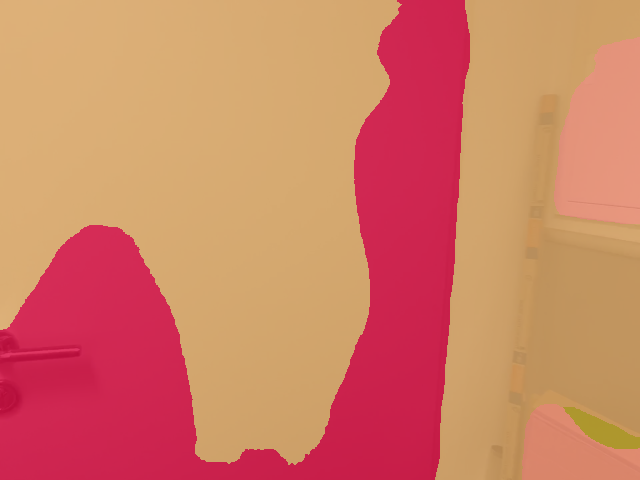} &
            \includegraphics[width=0.134\textwidth]{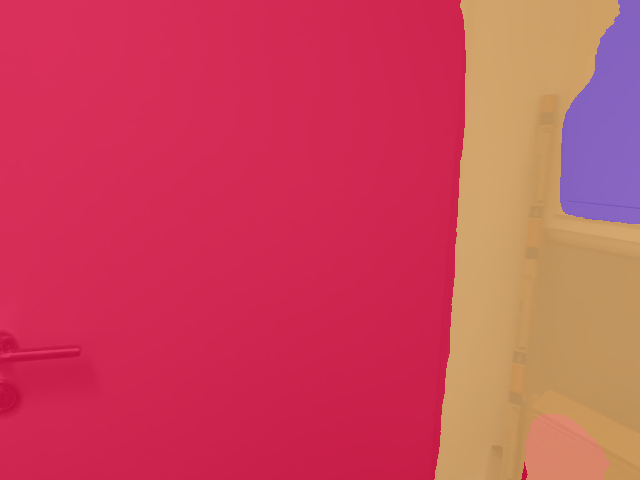} &
            \includegraphics[width=0.134\textwidth]{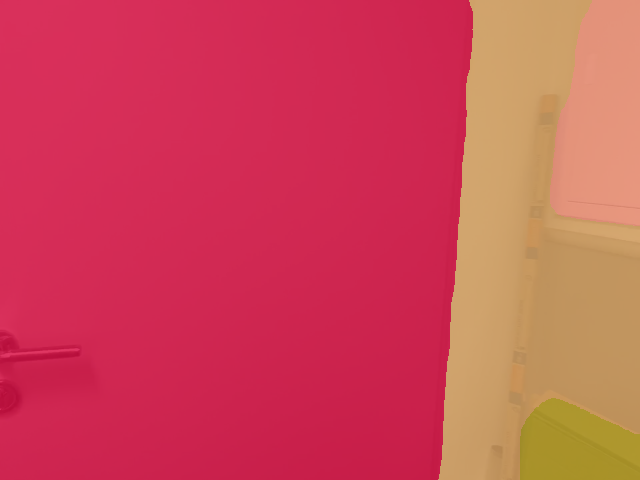} &
            \includegraphics[width=0.134\textwidth]{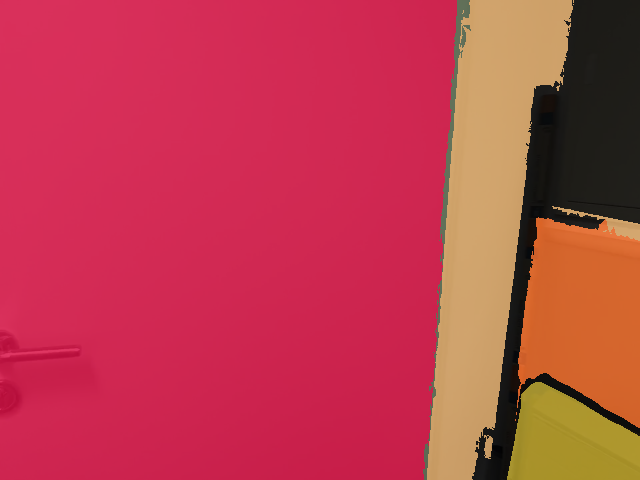} \\
            \includegraphics[width=0.134\textwidth]{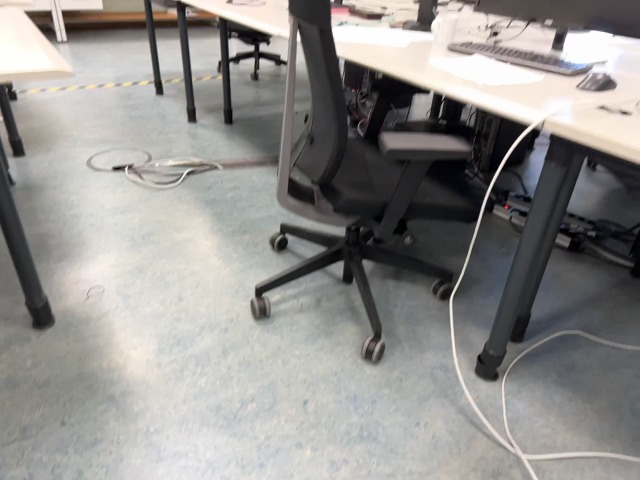} &
            \includegraphics[width=0.134\textwidth]{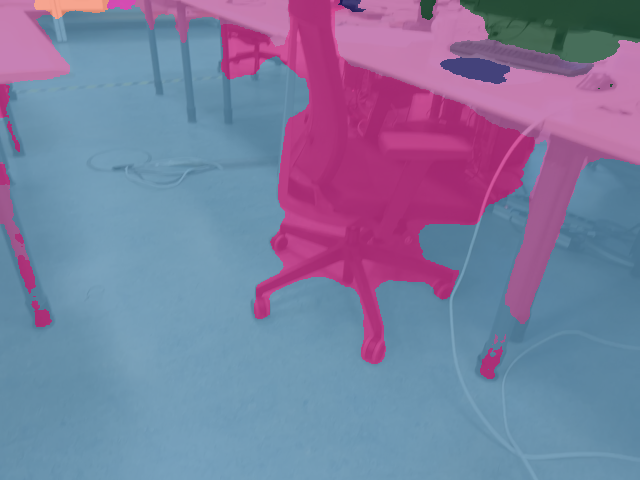} &
            \includegraphics[width=0.134\textwidth]{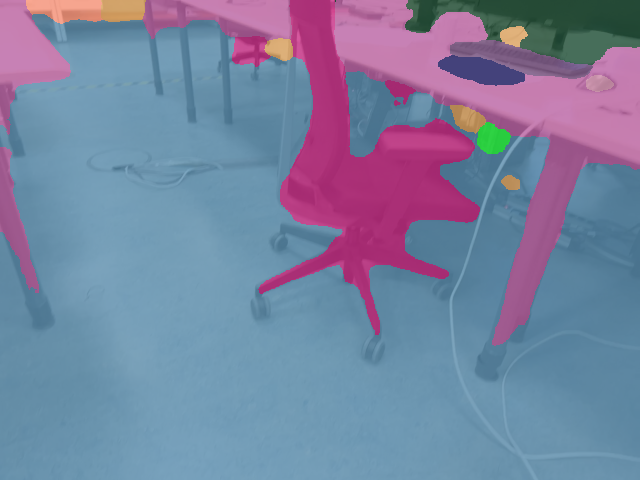} &
            \includegraphics[width=0.134\textwidth]{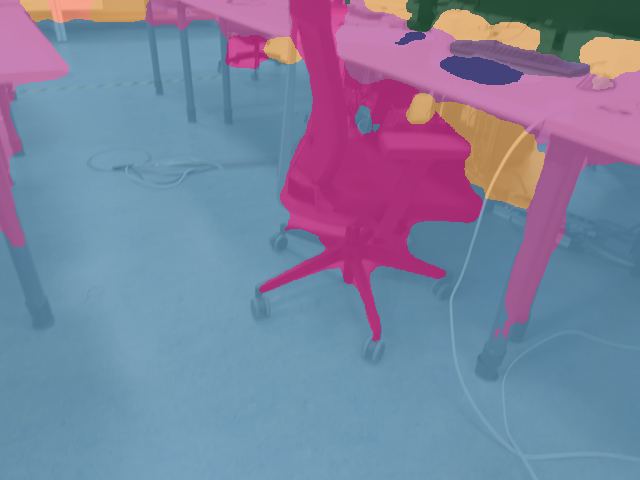} &
            \includegraphics[width=0.134\textwidth]{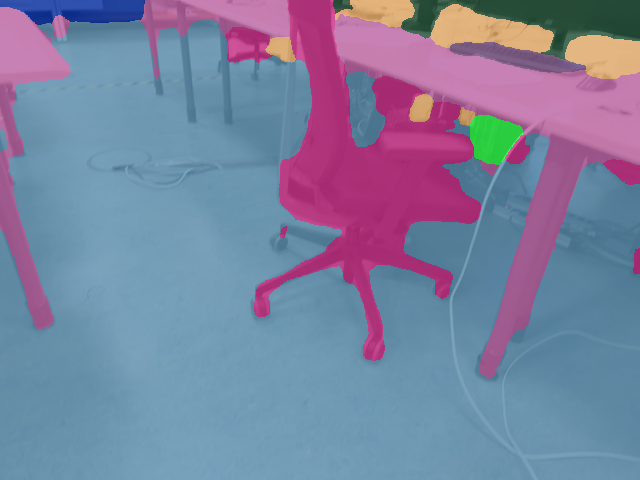} &
            \includegraphics[width=0.134\textwidth]{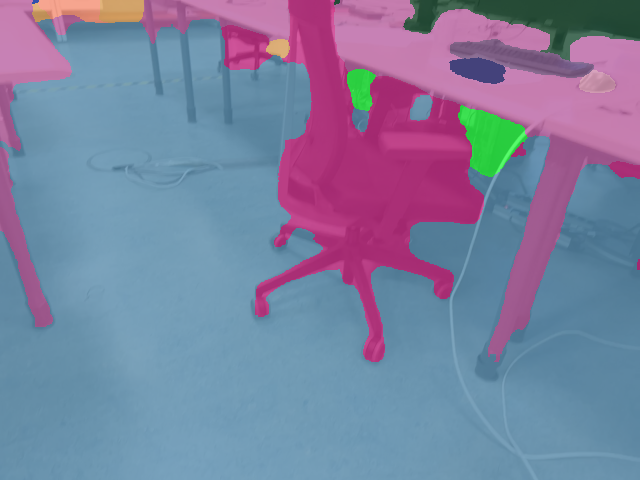} &
            \includegraphics[width=0.134\textwidth]{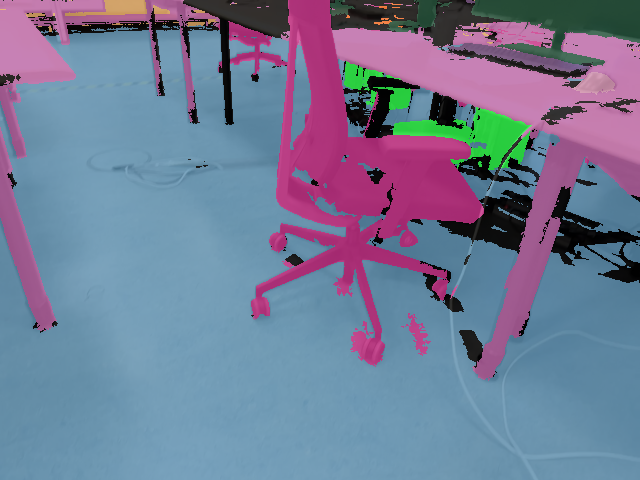} \\
        \end{tabular} \\
    \end{tabular}
    \\[3pt]
    {\scriptsize
    \scannetppclasswall\hspace{4pt}
    \scannetppclassdoor\hspace{4pt}
    \scannetppclassfloor\hspace{4pt}
    \scannetppclassblinds\hspace{4pt}
    \scannetppclassceiling\hspace{4pt}
    \scannetppclasstable\hspace{4pt}
    \scannetppclasscabinet\hspace{4pt}
    \scannetppclassmonitor\hspace{4pt}
    \scannetppclassofficechair\hspace{4pt}
    \scannetppclassstoragecabinet\hspace{4pt}
    \scannetppclassrefrigerator\hspace{4pt}
    \scannetppclassshelf\hspace{4pt}
    \scannetppclassbox\hspace{4pt}
    \scannetppclassbookshelf\hspace{4pt}
    \scannetppclasswhiteboard\hspace{4pt}
    \scannetppclasskeyboard\hspace{4pt}
    \scannetppclasstv\hspace{4pt}
    \scannetppclassdoorframe\hspace{4pt}
    \scannetppclassexhaustfan\hspace{4pt}
    \scannetppclasschair\hspace{4pt}
    \scannetppclassheater\hspace{4pt}
    \scannetppclasstrashcan\hspace{4pt}
    \scannetppclasspaper\hspace{4pt}
    \scannetppclasswindowsill
    }
    \caption{\textbf{Qualitative results.} Predictions of CAT-Seg and SED on ScanNet++ frames from validation scenes using different methods.}
    \label{fig:qualitative_scannetpp}
\end{figure*}

Figures~\ref{fig:qualitative_scannet}~and~\ref{fig:qualitative_scannetpp} report additional qualitative comparisons between NEMO and the baselines on ScanNet and ScanNet++. The baselines exhibit three recurring failures. First, they often assign the wrong class to entire objects, such as the table in the first row of Figure~\ref{fig:qualitative_scannet} or the cabinet in the third row of Figure~\ref{fig:qualitative_scannetpp}. Second, they tend to fragment a single object into multiple classes, as in the table in the fourth row of Figure~\ref{fig:qualitative_scannet} and the door in the second row of Figure~\ref{fig:qualitative_scannetpp}. Third, they miss large, uniform objects by merging them with the wall, as in the case of the blinds in the sixth row and the cabinet next to the fan in the seventh row of Figure~\ref{fig:qualitative_scannetpp}. In all these cases, NEMO predicts the correct class and produces coherent masks that closely match the ground truth. 






\end{document}